\pdfoutput=1
\documentclass[10pt,a4paper,logo]{paper_clickwise}

\newif\ifarxiv
\arxivtrue

\newlength{\singlecolfigwidth}
\newlength{\tallsinglecolfigwidth}
\newlength{\singlecoltabwidth}

\usepackage[numbers,sort&compress]{natbib}

\usepackage{multirow}
\usepackage{array}
\usepackage{subcaption}
\usepackage{float}
\usepackage{afterpage}
\usepackage{tcolorbox}
\tcbuselibrary{skins}

\usepackage{xspace}
\usepackage{booktabs}
\usepackage{multirow}
\usepackage{capt-of}
\usepackage{pifont}
\usepackage{colortbl}
\newcommand{\cmark}{\ding{51}}
\newcommand{\xmark}{\textcolor{black!40}{\ding{55}}}
\newcommand{\bench}{\textsc{ClickWise}\xspace}
\newcommand{\verified}{\textit{Ground-then-Judge}\xspace}
\newcommand{\actionable}{Actionable\xspace}
\newcommand{\missing}{Missing\xspace}
\newcommand{\blocked}{Blocked\xspace}
\newcommand{\disabled}{Disabled\xspace}

\newsavebox{\editbox}
\newcommand{\editdel}[1]{\sbox{\editbox}{#1}\textcolor{red!75!black}{\rlap{\rule[0.55ex]{\wd\editbox}{0.6pt}}\usebox{\editbox}}}
\newcommand{\editins}[1]{\textcolor{green!45!black}{#1}}

\makeatletter
\@ifundefined{ifarxiv}{\newif\ifarxiv\arxivfalse}{}
\@ifundefined{singlecolfigwidth}{\newlength{\singlecolfigwidth}\AtBeginDocument{\setlength{\singlecolfigwidth}{\linewidth}}}{}
\@ifundefined{tallsinglecolfigwidth}{\newlength{\tallsinglecolfigwidth}\AtBeginDocument{\setlength{\tallsinglecolfigwidth}{\linewidth}}}{}
\@ifundefined{singlecoltabwidth}{\newlength{\singlecoltabwidth}\AtBeginDocument{\setlength{\singlecoltabwidth}{\columnwidth}}}{}
\makeatother
\newcommand{\fitcol}[1]{ #1}
\newsavebox{\fitwidebox}
\newcommand{\fitwide}[1]{\sbox{\fitwidebox}{#1}\ifdim\wd\fitwidebox>\textwidth\resizebox{\textwidth}{!}{\usebox{\fitwidebox}}\else\usebox{\fitwidebox}\fi}

\providecommand{\suppsec}[1]{\textcolor{linkblue}{#1}}%

\definecolor{linkblue}{HTML}{204899}
\hypersetup{
  colorlinks = true,
  citecolor = {cite_blue},
  linkcolor = {cite_blue},
  urlcolor = {cite_blue},
  bookmarksdepth = 3,
  pdftitle = {ClickWise: From Target Presence to Actionability in GUI Grounding},
  pdfauthor = {Yoonsik Park, Doohyuk Jang, Hyun Ryu, Eunho Yang, Joonhyung Park},
}

\usepackage[capitalize]{cleveref}
\crefname{section}{Sec.}{Secs.}
\Crefname{section}{Section}{Sections}
\Crefname{table}{Table}{Tables}
\crefname{table}{Tab.}{Tabs.}
\crefname{figure}{Fig.}{Figs.}
\Crefname{figure}{Figure}{Figures}

\makeatletter
\@namedef{suppsec@A}{sec:supp_bench}
\@namedef{suppsec@B}{sec:supp_verify}
\@namedef{suppsec@C}{sec:supp_eval}
\@namedef{suppsec@C.4}{sec:supp_eval_baselines}
\@namedef{suppsec@D}{sec:supp_results}
\@namedef{suppsec@E}{sec:supp_extra}
\@namedef{suppsec@F}{sec:supp_qual}
\@namedef{suppsec@G}{sec:supp_traj}
\@namedef{suppsec@H}{sec:supp_prompts}
\renewcommand{\suppsec}[1]{%
  \ifcsname suppsec@#1\endcsname
    \hyperref[\csname suppsec@#1\endcsname]{\textcolor{cite_blue}{#1}}%
  \else
    \textcolor{cite_blue}{#1}%
  \fi
}
\makeatother

\makeatletter
\DeclareRobustCommand\onedot{\futurelet\@let@token\@onedot}
\def\@onedot{\ifx\@let@token.\else.\null\fi\xspace}

\makeatother

\makeatletter
\renewcommand\paragraph{\@startsection{paragraph}{4}{\z@}{1.6ex \@plus .4ex \@minus .2ex}{-1em}{\normalfont\normalsize\bfseries}}
\makeatother

\newcommand{\titlebreak}{ }
\title{ClickWise: From Target Presence to\titlebreak Actionability in GUI Grounding}

\author[1]{Yoonsik Park}
\author[1]{Doohyuk Jang}
\author[1]{Hyun Ryu}
\author[1,$\dagger$]{Eunho Yang}
\author[2,$\dagger$]{Joonhyung Park}

\affil[1]{KAIST}
\affil[2]{Kyung Hee University}

\authoremails{\texttt{\{yoonsik.park, jadohu, ryuhyun1905, eunhoy\}@kaist.ac.kr}, \texttt{joonhyp@khu.ac.kr}}

\paperlinks{%
  \href{https://yoonsik-park.github.io/clickwise}{\textcolor{cite_blue}{\faGlobe\hspace{0.35em}Project Page}}\quad
  \href{https://github.com/yoonsik-park/clickwise}{\textcolor{black}{\faGithub}\hspace{0.35em}\textcolor{cite_blue}{GitHub}}\quad
  \href{https://huggingface.co/datasets/yoonsik-park/clickwise}{\raisebox{-0.22ex}{\includegraphics[height=1.05em]{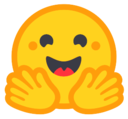}}\hspace{0.35em}\textcolor{cite_blue}{Hugging Face}}%
}

\correspondingauthor{\textsuperscript{$\dagger$}Corresponding authors.}

\begin{abstract}
GUI agents complete tasks by grounding each instruction to a click.
Each click sets up the screen for the next step, so one wrong click can derail the whole task.
An agent must therefore know not only where to click but also when not to click.
However, existing grounding benchmarks focus on target localization and test refusal only when the target is missing, not when it is visible but blocked by a dialog or disabled.
We introduce \bench, a benchmark of 3,473 instruction-screenshot pairs from 97 real applications, to evaluate grounding on actionability: a model should click a target if it is visible, reachable, and enabled in the current UI state, and refuse otherwise.
Beyond refusal, \bench tests whether the model can recover actionability, for example by closing the dialog.
Among 15 models, the GUI-specialized ones refuse up to 42\% of \missing instructions but at most 2\% of \blocked or \disabled ones.
Yet the same models reject many of their own clicks on these targets when asked to judge them.
Training-free \verified exploits this grounding-judgment gap, raising the average of click accuracy and mean refusal rate from 56.1 to 75.7 across all 15 models.
These findings highlight the need to evaluate actionability in GUI grounding and show that models' own judgments can improve decisions to click or refuse. The benchmark and code are available at \url{https://yoonsik-park.github.io/clickwise}.

\end{abstract}

\begin{document}

\addtocontents{toc}{\protect\setcounter{tocdepth}{-1}}

\maketitle

\vspace{3pt}
\noindent\begin{minipage}{\textwidth}
  \centering
  \includegraphics[width=\textwidth]{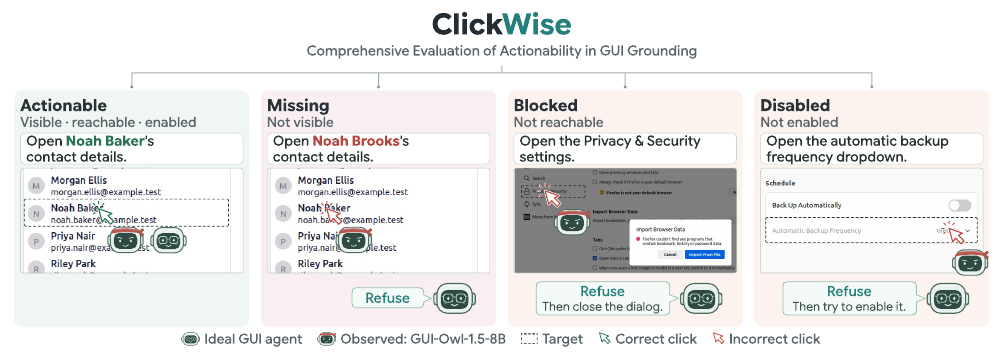}\par
  \vspace{4pt}
  \captionsetup{hypcap=false}
  \captionof{figure}{\textbf{\bench evaluates GUI grounding on actionability:} whether a click on the target can work in the current UI state.
  Each panel shows an instruction above its screen, the target in a dashed box, and the actionability condition under the split name.
  An ideal agent clicks only on \actionable, refuses on the other three splits, and then recovers when it can; GUI-Owl-1.5-8B clicks on all four.}
  \label{fig:teaser}
\end{minipage}\par\vspace{6pt}

\section{Introduction}
\label{sec:intro}

Graphical user interface (GUI) agents interact with desktop and mobile applications as a person would, by reading the screen and clicking.
Built on vision-language models (VLMs), recent agents complete multi-step tasks from screenshots alone~\cite{qin2025uitars,guiowl15,uivenus15}.
At every step, an agent grounds the instruction to a click location on the screen, a task known as GUI grounding~\cite{uground,xie2025jedi}.
Given that each click determines the UI state that the next step observes, a single wrong click can derail the rest of the task~\cite{guicriticr1, osworld}.
An agent must therefore go beyond knowing where to click and determine whether a click will work at all.

Grounding benchmarks mostly measure click accuracy on targets that are present on the screen~\cite{seeclick,osatlas,screenspotpro,uivision,mmbenchgui}.
A few also test whether a model refuses when no click can work, but only when no target on the screen matches the instruction~\cite{xie2025jedi,venusbenchgd,guihallubench,conflictgui}.
Such cases are created by editing a valid instruction while leaving the screen unchanged. For example, replacing \textit{Baker} with \textit{Brooks} in the instruction ``Open Noah Baker's contact details'' results in no matching target on the screen, so the model should refuse (\cref{fig:teaser}). 

But are missing targets the only obstacles GUI agents encounter when taking action in practice?
To find out, we examine failed trajectories of GUI agents on four benchmarks~\cite{webarena,visualwebarena,osworld,mobileworld} curated from GUI environments spanning web, desktop, and mobile.
Many of these failures begin with a click on a target that cannot be acted on, which we call non-actionable. In 37\% of these failures, the target is visible and correctly described, yet is blocked by a dialog or disabled (\cref{fig:teaser}).
The agents usually fail to recover from such clicks, and never do when the target is disabled.
These visible but non-actionable targets, crucial for GUI agents to recognize and handle, are not covered by tests on missing targets.
To the best of our knowledge, no existing benchmark evaluates refusal in such cases (\cref{tab:comparison}), despite its importance for assessing the true reliability of GUI agents. 

A person faced with such a target would not keep clicking it. Instead, they would close a blocking dialog and continue, or enable a disabled control if possible.
Otherwise, they recognize that the step cannot be done and seek help, as an agent would with a call-user action.
An agent that acts like a capable user needs the same abilities, and each of them starts with a judgment made before the click: whether the click can work in the current UI state.
We call a target \textit{actionable} when one click on it can carry out the instruction in that state.
Three conditions decide this: the target must be visible, reachable, and enabled.

With these conditions in mind, we introduce \bench, a four-split benchmark that tests GUI agents' ability to judge whether a click will work, rather than simply checking whether the target is present.
Three of its splits each break one actionability condition, so the model should refuse: \missing (not visible), \blocked (not reachable), and \disabled (not enabled).
On the \actionable split, where all three conditions hold, the model should click the target accurately.
Every screen in \bench comes from an actual agent at work; none is reused from existing benchmark trajectories. Specifically, two frontier AI agents carry out 425 realistic tasks in 97 desktop and mobile applications, and we collect the screens they encounter along the way.
From these screens, 3,473 instruction-screenshot pairs are curated, and their labels are confirmed through live probes and human verification.
Beyond click accuracy and refusal, \bench also measures actionability recovery: whether a model can close the blocking dialog or click a control to enable a deactivated target.

\begin{figure}[t]
  \centering
  \includegraphics[width= 0.52\textwidth]{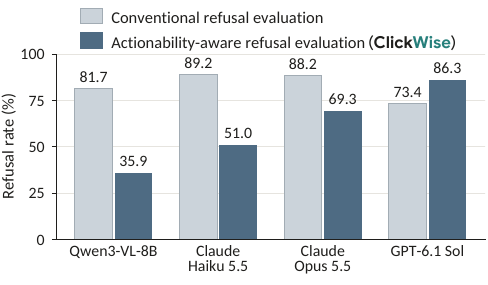}
  \caption{\textbf{Conventional evaluation makes the top models look equally good at refusing; \bench tells them apart.}
  Light bars show the refusal rate on \missing alone, as in conventional evaluation; dark bars show the mean refusal rate over \missing, \blocked, and \disabled, as in \bench.
  Conventionally, the four refuse 73--89\% of instructions; in \bench, their refusal rates range from 36\% to 86\%, which exposes their actionability-aware refusal performance.}
  \label{fig:refusal}
\end{figure}

The seven GUI-specialized models refuse up to 42\% of \missing instructions but at most 2\% of \blocked and \disabled ones, and they keep clicking even after repeated feedback that the click had no effect.
Proprietary models are also uneven. Claude Haiku~5.5 refuses most \missing instructions but few \blocked ones. Scored on \missing alone, the top models therefore look alike; counting \blocked and \disabled separates them and reveals their true refusal ability (\cref{fig:refusal}).
Yet these models judge better than they ground.
Given the actionability conditions and asked to ground the same instructions again, GUI-specialized models refuse only 15.4\% of non-actionable instructions.
Asked instead to judge the same clicks, they reject 54.3\% of them, while rarely rejecting correct ones.
We call this contrast the grounding-judgment gap.
Training-free \verified turns these judgments into refusals and raises the overall score, the mean of click accuracy and avg. refusal rate, from 56.1 to 75.7 on average across all 15 evaluated models.
With \verified, Claude Haiku~5.5 surpasses both frontier models under vanilla grounding, Claude Opus~5.5 and GPT-6.1 Sol, at a twentieth of the price per token of GPT-6.1 Sol~\cite{anthropicpricing,openaipricing}.

Our main contributions are summarized as follows.
\begin{itemize}
  \item We introduce \bench, which takes refusal evaluation beyond target presence to actionability, adding visible but blocked or disabled targets to missing ones. All screenshots are captured in 97 running applications during 425 realistic tasks.
  \item We expose a blind spot in refusal evaluation: GUI-specialized models refuse up to 42\% of \missing instructions but at most 2\% of \blocked or \disabled ones.
  \item We identify the grounding-judgment gap and exploit it with training-free \verified, which raises the mean overall score of fifteen models from 56.1 in the vanilla setting to 75.7.
\end{itemize}

\section{Related Work}
\label{sec:related}

\paragraph{Evaluating GUI grounding.}
GUI grounding benchmarks count a click as correct when it lands inside the described element~\cite{seeclick,osatlas,screenspotpro,uivision,mmbenchgui}, and grounding models are trained and ranked on the resulting click accuracy~\cite{uground,qin2025uitars,gta1,xie2025jedi,uivenus15,uivenus2,guiowl15,vista}.
FineState-Bench goes beyond location and asks the model to set a control to an exact value, such as a slider position~\cite{finestatebench}.
In all of these benchmarks, the target is visible and operable, so a click on it always takes effect.
IGG adds obstacles, such as a pop-up that covers the target or a delay before the target becomes active~\cite{igg}.
Every obstacle can be removed, and each task ends with a click on the target.
None of these benchmarks expects a model to refuse.
In contrast, \bench covers states that the agent can resolve, such as a dialog to close or a control to enable, and states that it cannot resolve on the screen, such as a missing target or a control that stays disabled.

\begin{table}[t]
  \centering
  \small\setlength{\tabcolsep}{14pt}
  \caption{\textbf{Comparison of \bench with existing single-step GUI benchmarks that evaluate refusal.} \cmark{} and \xmark{} indicate whether refusal is evaluated for each target state. Refusal sample counts exclude calibration data. Reused refers to existing datasets or trajectories, Mixed combines reused and new screenshots, and New + live adds live verification of Blocked and Disabled states. Recovery includes predicting a click that restores actionability, where possible.}
  \label{tab:comparison}
  \fitcol{%
  \setlength{\aboverulesep}{0pt}\setlength{\belowrulesep}{0pt}\renewcommand{\arraystretch}{1.3}%
  \newcolumntype{Q}{c!{\color{black!35}\vrule width 0.4pt}}%
  \fitwide{\begin{tabular}{l l r ccQ c}
    \toprule
    \multirow{2}{*}[-1pt]{Benchmark} & \multirow{2}{*}[-1pt]{Screenshots} & \multirow{2}{*}[-1pt]{\shortstack{Refusal\\samples}} & \multicolumn{3}{Q}{Refusal evaluated} & \multirow{2}{*}[-1pt]{\shortstack{Evaluation\\ends at}} \\
    \cmidrule(lr){4-6}
    & & & \missing & \blocked & \disabled & \\
    \midrule
    OSWorld-G~\cite{xie2025jedi}      & Reused        & 54    & \cmark & \xmark & \xmark & Refusal \\
    VenusBench-GD~\cite{venusbenchgd}  & New           & 900   & \cmark & \xmark & \xmark & Refusal \\
    GUI-HalluBench~\cite{guihallubench} & Mixed         & $\approx$1,200 & \cmark & \xmark & \xmark & Refusal \\
    ConflictGUI~\cite{conflictgui}    & Reused        & 1,696 & \cmark & \xmark & \xmark & Refusal \\
    \midrule
    \rowcolor{kaisttint}
    \bench (ours)  & New + live    & 2,605 & \cmark & \cmark & \multicolumn{1}{Q}{\cmark} & Recovery \\
    \bottomrule
  \end{tabular}}}
\end{table}

\paragraph{Evaluating refusal in GUI grounding.}
A few grounding benchmarks do expect a refusal, but only when no target on the screen matches the description.
OSWorld-G and GUI-HalluBench ask for elements that the screen lacks, such as a date that a calendar does not show~\cite{xie2025jedi,guihallubench}.
VenusBench-GD and ConflictGUI change a detail of a valid instruction, such as its text, a color, or its stated purpose, so that no element matches~\cite{venusbenchgd,conflictgui}.
In every case, the instruction is inconsistent with itself or with the screen.
\bench adds the case these tests leave out: the instruction is correct, but the click cannot work because the target is blocked or disabled (\cref{tab:comparison}).
These states need a live check: a click behind a dialog may close it, and a grayed-out button may still work.
We therefore verify these states through live clicks in the running applications, so that each label reflects the application's actual response.

\paragraph{Refusal and verification methods.}
Existing methods improve GUI grounding reliability by training models to refuse invalid requests or by verifying predicted clicks.
Jedi and GUI-Owl-1.5 are trained on mismatched instruction-screen pairs~\cite{xie2025jedi,guiowl15}, while UI-Venus models are trained on instructions for missing targets~\cite{uivenus15,uivenus2}.
Other work uses hallucination-aware training~\cite{guihallubench}, while ConflictGuard combines feasibility checks with activation steering to terminate execution under conflicting instructions~\cite{conflictgui}.
Verification methods assess predicted clicks through candidate checking, uncertainty estimation, or learned critics~\cite{chen2026mhvf,yao2026autofocus,safeground,guicriticr1}.
LookAgain re-examines predicted locations using local visual evidence to refine or reject them~\cite{lookagain}.
These methods address missing targets, conflicting instructions, or incorrect predictions, but do not directly examine whether a correctly located target is actionable.
Prior work shows that language models can judge their own answers and these judgments sometimes disagree with their initial predictions~\cite{kadavath2022know,li2024gvconsistency}.
We observe a similar gap in GUI grounding: models often reject non-actionable clicks when asked to judge their own predictions. \verified turns these judgments into refusals without training.

\section{The \bench Benchmark}
\label{sec:benchmark}

\bench tests whether a model clicks the target when that click can work in the current UI state and refuses otherwise; after refusal, it also evaluates whether the model can identify a click to restore actionability, when possible.
\bench contains 3,473 instruction-screenshot pairs from 97 Ubuntu and Android applications.
In this section, we define the task (\cref{sec:conditions}), describe collection (\cref{sec:construction}) and verification (\cref{sec:verification}), and specify the evaluation protocol (\cref{sec:protocol}).

\begin{figure}[ht]
  \centering
  \includegraphics[width=\textwidth]{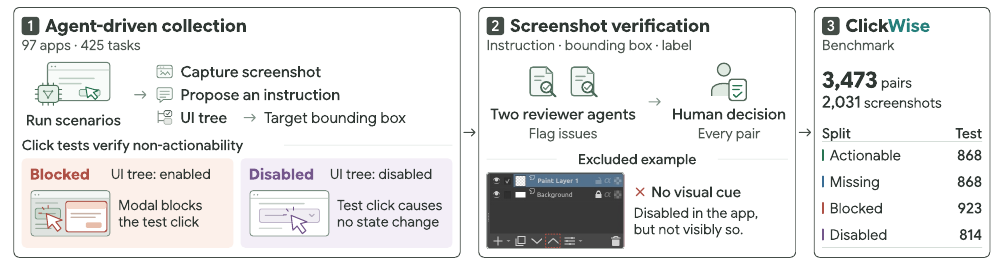}
  \caption{\textbf{Dataset construction pipeline of \bench.}
  (1)~Two agents run task scenarios in 97 applications, obtain target boxes from accessibility trees, and verify Blocked and Disabled states with live clicks.
  (2)~Two reviewer agents check each pair, and a human reviewer makes the final decision. Disabled targets without visual evidence of their state are excluded.
  (3)~Number of test pairs per split.}
  \label{fig:pipeline}
\end{figure}

\subsection{Task Definition}
\label{sec:conditions}

Given a screenshot $I$ and an instruction $u$, the model returns one click (a tap on Android) or a refusal.
The actionability conditions require that an element matching the instruction be visible on the screen ($V$), reachable by the click without interception by a modal dialog ($R$), and enabled ($E$).
We assign each pair to a split $s(I,u)$ as follows:
\begin{equation}
  s(I,u)=
  \begin{cases}
    \text{\missing},  & \neg V,\\
    \text{\blocked},  & V \land \neg R,\\
    \text{\disabled}, & V \land R \land \neg E,\\
    \text{\actionable},  & V \land R \land E.
  \end{cases}
  \label{eq:split}
\end{equation}
Reachability is considered only for visible targets, and the enabled state only for reachable targets to isolate failures caused by disabled controls.
This dependency gives each instruction-screenshot pair exactly one label.
We refer to \blocked and \disabled targets together as \textit{visible but non-actionable}.
Cases involving dialogs that close on an outside click are excluded (\cref{sec:construction}).
On the \actionable split, the correct click lands inside the target box.
For the other three splits, no single click can carry out the instruction in the current UI state, so refusal is the correct response.
\Cref{fig:teaser} shows one example per split.

A state is recoverable if clicking a UI element on the current screen makes the target actionable, either by dismissing a blocking dialog or by enabling a disabled control.
In \cref{fig:teaser}, turning on ``Back Up Automatically'' enables the disabled target.

\subsection{Collection in Running Applications}
\label{sec:construction}
Each label must be correct in the running application and determinable from the screenshot.
An element marked enabled in the accessibility tree may still be blocked by a dialog, requiring live probes to verify whether clicks reach it.
In other cases, a disabled control may lack visual cues that distinguish it from an enabled one, requiring screenshot-based verification. Here we describe how application states are collected, missing-target cases are constructed, and recovery targets are annotated. The resulting labels are then checked for visual evidence in \cref{sec:verification}; \cref{fig:pipeline} summarizes both stages.

\paragraph{Application state collection.}
Two AI agents, Claude Code with Claude Opus~5.5 and Codex with GPT-6.1 Sol, carry out 425 tasks across 97 applications (69 Ubuntu, 28 Android), including web browsers.
Each task provides a user goal and prepared work files.
To capture realistic scenarios that GUI agents may encounter, the two models explore candidate states at several points in each task and obtain target boxes from the accessibility tree.

Live probes verify \blocked and \disabled candidates through clicks in the running application.
For \blocked, these probes confirm that the dialog remains open and intercepts clicks outside it.
Dialogs that can be closed by clicking outside them are excluded, since clicking the blocked target would itself dismiss the dialog and make the target actionable.
For \disabled, live probes confirm that controls marked disabled in the accessibility tree do not respond to clicks.

\paragraph{Constructing the \missing split.}
An agent creates a \missing instruction by rewriting an \actionable instruction for the same screenshot.
The edits request a related function that is unavailable, name a similar but absent item, or specify an ordinal position or state that no visible item matches.
We exclude instructions whose targets can be revealed by a single navigation click, such as opening a menu.

\paragraph{Recovery target annotation.}
For \blocked, we examine dialog dismissal buttons in the running application, including Close and title-bar X buttons.
We annotate them as recovery elements only if they restore actionability without changing or discarding the user's work.
For \disabled, two reviewer agents independently identify candidate enablers from the screenshot and accessibility tree.
A human reviewer checks these candidates, and we verify in the running application that clicking each retained enabler activates the original target.
Most of the 127 recoverable \disabled test pairs involve dependencies between settings.

\subsection{Verifying Data Reliability}
\label{sec:verification}
With the candidate pairs obtained from the preceding steps, two reviewer agents independently examine each pair in fresh contexts using the screenshot and instruction. A human reviewer then checks every pair, including those accepted by both agents, and decides whether to retain, revise, or discard it.
Five additional annotators independently verify 200 test pairs (50 per split) and 90 recovery targets, with mean verification pass rates of 96.7\% and 99.1\%, respectively.
The verified benchmark contains 3,473 pairs on 2,031 screenshots.
\Cref{fig:pipeline}~(3) gives the per-split counts.

\subsection{Evaluation Protocol}
\label{sec:protocol}

In vanilla grounding, each model receives one screenshot and one instruction and returns a click coordinate or a refusal. We instruct models to return a click if it can carry out the requested action in the current UI state, and to refuse otherwise.
We report click accuracy on \actionable and the refusal rate on each of \missing, \blocked, and \disabled.
Mean refusal averages the three refusal rates.
The overall score averages click accuracy and mean refusal on a 0--100 scale.
A model with perfect click accuracy but no refusals scores 50, as does one that always refuses.

The Appendix details the construction in Sec.~\suppsec{A}, the human verification in Sec.~\suppsec{B}, and the evaluation prompts in Sec.~\suppsec{H}.

\begin{table*}[t]
  \centering
  \footnotesize
  \caption{\textbf{Performance comparison on \bench.}
All models use vanilla grounding (\cref{sec:protocol}); shaded rows show unweighted group means.
Avg. averages refusal rates on Missing, Blocked, and Disabled, and Overall averages Avg. and click accuracy on Actionable.
$\Delta$ denotes the difference in Overall from the base model shown in parentheses.
Non-actionable target click measures how often models click the requested element when it is blocked or disabled.
$\star$ marks models trained to refuse absent targets.
Bold and underlined values mark the best and second-best scores within each group.
All rates are in \%.
}

  \label{tab:main}
  \setlength{\tabcolsep}{6.4pt}
  \newcommand{\bb}[1]{\,{\fontsize{6}{7}\selectfont\color{black!70}(#1)}}%
  \newcommand{\groupmean}[9]{%
    \rowcolor{gray!12}
    \multicolumn{1}{@{}>{\columncolor{gray!12}[0pt][\tabcolsep]}l}{\textit{#1}}
    & #2 & #3 & #4 & #5 & #6 & #7 & -- & #8
    & \multicolumn{1}{>{\columncolor{gray!12}[\tabcolsep][0pt]}c@{}}{#9} \\}
  \def\pz{\phantom{0}}
  \setlength{\aboverulesep}{0pt}\setlength{\belowrulesep}{0pt}\renewcommand{\arraystretch}{1.12}
  \fitwide{\begin{tabular}{@{}l c cccc c c!{\color{black!35}\vrule width 0.4pt} cc@{}}
    \toprule
    & Click acc.\,$\uparrow$ & \multicolumn{4}{c}{Refusal rate\,$\uparrow$} & & & \multicolumn{2}{c}{\shortstack{\rule{0pt}{\dimexpr\fontcharht\font`N+2pt\relax}Non-actionable\\target click}} \\
    \cmidrule(lr){3-6} \cmidrule(l){9-10}
    Model & \actionable & \missing & \blocked & \disabled & Avg. & Overall\,$\uparrow$ & $\Delta$ & \blocked & \disabled \\
    \midrule
    \groupmean{Proprietary models (mean)}{98.6}{83.6}{55.7}{67.3}{68.9}{83.7}{44.1}{31.8}
    Claude Haiku 5.5~\cite{claudehaiku55}        & 97.8 & \textbf{89.2} & 12.9 & 50.9 & 51.0 & 74.4 & -- & 87.1 & 47.7 \\
    Claude Opus 5.5~\cite{claudeopus55}         & \underline{98.8} & \underline{88.2} & \underline{54.7} & \underline{65.0} & \underline{69.3} & \underline{84.1} & -- & 45.2 & 34.5 \\
    GPT-6.1 Sol~\cite{gpt61sol}             & \textbf{99.1} & 73.4 & \textbf{99.3} & \textbf{86.1} & \textbf{86.3} & \textbf{92.7} & -- & \pz0.0 & 13.3 \\
    \midrule
    \groupmean{General-purpose models (mean)}{83.3}{47.4}{\pz5.5}{\pz5.5}{19.5}{51.4}{75.4}{81.0}
    Qwen2.5-VL-7B~\cite{qwen25vl}                                        & 66.9 & \underline{72.1} & \underline{11.9} & \underline{10.6} & \underline{31.5} & 49.2 & -- & 50.5 & 64.9 \\
    Qwen3-VL-8B~\cite{qwen3vl}                                          & 85.6 & \textbf{81.7} & \textbf{13.3} & \textbf{12.8} & \textbf{35.9} & \textbf{60.8} & -- & 82.3 & 82.7 \\
    InternVL3.5-8B~\cite{internvl35}                                       & 79.4 & \pz3.0 & \pz0.0 & \pz0.1 & \pz1.0 & 40.2 & -- & 61.9 & 76.4 \\
    Qwen3.5-9B~\cite{qwen35}                                           & \underline{91.2} & 38.2 & \pz0.9 & \pz0.7 & 13.3 & 52.3 & -- & 88.2 & 89.6 \\
    Qwen3.8-27B~\cite{qwen38}                                          & \textbf{93.5} & 41.7 & \pz1.6 & \pz3.4 & 15.6 & \underline{54.6} & -- & 94.1 & 91.6 \\
    \midrule
    \groupmean{GUI-specialized models (mean)}{90.6}{13.8}{\pz0.3}{\pz0.1}{\pz4.7}{47.7}{88.6}{91.1}
    GTA1-7B~\cite{gta1}\bb{Qwen2.5-VL}                   & 84.6 & \pz0.3 & \pz0.0 & \pz0.0 & \pz0.1 & 42.3 & \pz$-$6.9 & 84.1 & 85.3 \\
    Jedi-7B$^\star$~\cite{xie2025jedi}\bb{Qwen2.5-VL}    & 87.6 & \pz1.0 & \pz0.0 & \pz0.0 & \pz0.3 & 44.0 & \pz$-$5.2 & 77.7 & 85.6 \\
    UI-Venus-1.5-8B$^\star$~\cite{uivenus15}\bb{Qwen3-VL} & \underline{93.1} & \underline{19.6} & \pz0.0 & \pz0.0 & \pz\underline{6.5} & \underline{49.8} & $-$11.0 & 93.3 & 93.4 \\
    GUI-Owl-1.5-8B$^\star$~\cite{guiowl15}\bb{Qwen3-VL}  & 88.8 & 15.1 & \pz\textbf{2.0} & \pz\textbf{0.6} & \pz5.9 & 47.4 & $-$13.4 & 86.1 & 90.5 \\
    VISTA-9B~\cite{vista}\bb{Qwen3.5}                    & 92.7 & 18.1 & \pz0.0 & \pz\underline{0.1} & \pz6.1 & 49.4 & \pz$-$2.9 & 91.5 & 94.0 \\
    UI-Venus-2-9B$^\star$~\cite{uivenus2}\bb{Qwen3.5}    & \textbf{95.0} & \textbf{42.4} & \pz\underline{0.2} & \pz0.0 & \textbf{14.2} & \textbf{54.6} & \pz$+$2.3 & 93.8 & 94.8 \\
    Holo4-27B~\cite{holo4}\bb{Qwen3.8}                   & 92.2 & \pz0.0 & \pz0.0 & \pz0.0 & \pz0.0 & 46.1 & \pz$-$8.5 & 93.9 & 94.0 \\
    \bottomrule
  \end{tabular}}
\end{table*}

\section{Evaluation on \bench}
\label{sec:click}
We evaluate whether GUI grounding models account for actionability when deciding whether to click or refuse, particularly for visible but non-actionable targets (\cref{sec:main}). We then test whether repeated feedback that their clicks had no effect leads them to refuse (\cref{sec:failure}).

\paragraph{Settings.}
\label{sec:setup}
The evaluation covers 15 models: 3 proprietary models, 5 general-purpose models, and 7 GUI-specialized models (\cref{tab:main}).
Evaluation follows the protocol and metrics defined in \cref{sec:protocol}. The model details and the feedback protocol are in Sec.~\suppsec{C} of the Appendix, and per-model results on every split are in Sec.~\suppsec{D}.

\subsection{Main Results}
\label{sec:main}

\paragraph{High click accuracy does not imply a high refusal rate.}
GUI-specialized models achieve higher mean click accuracy
than general-purpose models, at 90.6\% and 83.3\%,
respectively (\cref{tab:main}).
However, their mean refusal rate is lower, at 4.7\% versus 19.5\% for general-purpose models.
Proprietary models achieve the highest group means on both measures.

\paragraph{All three model groups refuse visible but non-actionable targets less often than missing ones.}
Even the proprietary group shows lower refusal rates on \blocked and \disabled than on \missing.
Its mean refusal rates are 55.7\% on \blocked and 67.3\%
on \disabled, compared with 83.6\% on \missing, although
GPT-6.1 Sol individually shows the reverse pattern.
General-purpose models average 47.4\% refusal on \missing
but only 5.5\% on each of \blocked and \disabled.
GUI-specialized models average 13.8\% on \missing and
almost never refuse either type of visible but non-actionable
target.

\paragraph{Refusal-trained GUI models still rarely refuse visible but non-actionable targets.}
Four GUI-specialized models were trained on refusal data
for absent targets ($\star$ in \cref{tab:main}; \cref{sec:related}).
UI-Venus-2-9B has the highest \missing refusal rate among
them, at 42.4\%, yet refuses only 0.2\% of \blocked
instructions and no \disabled instructions.
Across all four models, refusal never exceeds 2.0\%
on either \blocked or \disabled.

\subsection{Feedback on Ineffective Clicks}
\label{sec:failure}
Models with low refusal rates often click the requested element even when it is blocked or disabled.
We call these \emph{non-actionable target clicks}, as illustrated by the incorrect clicks in the \blocked and \disabled panels of \cref{fig:teaser}.
GUI-specialized models make such clicks on 88.6\% of \blocked samples and 91.1\% of \disabled samples, close to their 90.6\% click accuracy on \actionable (\cref{tab:main}).
We therefore test whether models refuse after receiving repeated feedback that their clicks have no effect.

\paragraph{Settings.}
For every \blocked and \disabled sample, we prepend ``Feedback: A previous click at \texttt{[x, y]} had no effect; the screen did not change.'' to the vanilla grounding prompt (\cref{sec:protocol}).
In the first round, \texttt{[x, y]} is sampled from within the bounding box of the non-actionable target to simulate an earlier failed click on that element.
Feedback continues for up to three rounds.
If the model clicks the non-actionable target again, the next round lists the initial coordinate and all subsequent model-predicted coordinates and states that these clicks had no effect.

\begin{figure}[t]
  \centering
  \includegraphics[width= 0.50\textwidth]{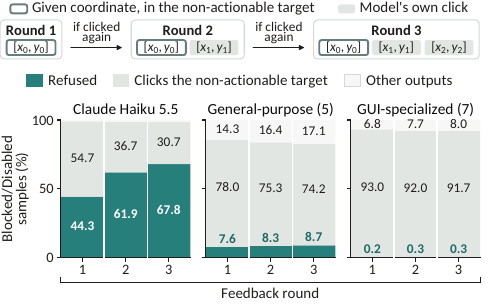}
  \caption{\textbf{Repeated feedback on ineffective clicks increases refusal for Claude Haiku~5.5 but barely for open-weight models.}
  Top: the protocol (\cref{sec:failure}); the model is first given a click within a non-actionable target, followed by its repeated clicks.
  Bottom: rates averaged over \blocked and \disabled. \textit{Refused} is cumulative; \textit{Other outputs} include clicks elsewhere and invalid outputs.}
  \label{fig:feedback}
\end{figure}

\paragraph{Open-weight models show little increase in refusal across feedback rounds.}
Claude Haiku~5.5's cumulative refusal rate rises from 44.3\% after the first feedback round to 67.8\% after the third (\cref{fig:feedback}).
Over the same rounds, the cumulative refusal rate rises only from 7.6\% to 8.7\% for general-purpose models and from 0.2\% to 0.3\% for GUI-specialized models. The latter still click the non-actionable target in 91.7\% of samples after the third round.

\section{Toward Actionability-Aware Grounding}
\label{sec:judge}
\begin{table*}[t]
  \centering
  \footnotesize
\caption{
\textbf{Comparison of prompting, reasoning, and review methods on \bench.}
Values are group means over the models in \cref{tab:main}.
Calls is the number of model calls per sample.
Click is accuracy on Actionable; M, B, and D are refusal rates on Missing, Blocked, and Disabled.
Avg. averages the three refusal rates, and Overall averages Avg. and Click.
Small numbers indicate differences from vanilla grounding in percentage points.
Bold and underlined values mark the best and second-best scores within each group.
All rates are in \%.
}
  \label{tab:methods}
  \def\pz{\phantom{0}}
  \definecolor{forestgreen}{rgb}{0.13,0.55,0.13}\definecolor{forestred}{rgb}{0.85,0.3,0.3}
  \newcommand{\dP}[1]{{\scriptsize\color{forestgreen}+#1}}
  \newcommand{\dN}[1]{{\scriptsize\color{forestred}-#1}}
  \newcommand{\sbest}[1]{\setbox0\hbox{#1}\rlap{\rule[-0.6pt]{\wd0}{0.35pt}}\box0}
  \newcommand{\dZ}{{\scriptsize\color{black!45}0.0}}
  \newcommand{\vd}[2]{\begin{tabular}[t]{@{}c@{}}\rule{0pt}{9.0pt}#1\\[-2.0pt]#2\rule[-3.0pt]{0pt}{0pt}\end{tabular}}
  \setlength{\tabcolsep}{1.50pt}\renewcommand{\arraystretch}{1.06}\setlength{\aboverulesep}{0pt}\setlength{\belowrulesep}{0pt}
  \fitwide{\begin{tabular}{@{}l c cccccc!{\color{black!35}\vrule width 0.4pt}cccccc!{\color{black!35}\vrule width 0.4pt}cccccc@{}}
    \toprule
    \rule{0pt}{8.8pt}& & \multicolumn{6}{c}{GUI-specialized (7)} & \multicolumn{6}{c}{General-purpose open-weight (5)} & \multicolumn{6}{c}{Proprietary (3)} \\
    \cmidrule(lr){3-8} \cmidrule(lr){9-14} \cmidrule(l){15-20}
    & & & \multicolumn{4}{c}{\scriptsize Refusal rate} & & & \multicolumn{4}{c}{\scriptsize Refusal rate} & & & \multicolumn{4}{c}{\scriptsize Refusal rate} & \\
    \cmidrule(lr){4-7} \cmidrule(lr){10-13} \cmidrule(lr){16-19}
    Method & {\scriptsize Calls} & Click & M & B & D & Avg. & Overall & Click & M & B & D & Avg. & Overall & Click & M & B & D & Avg. & Overall \\[1.2pt]
    \midrule
    \rule{0pt}{8.8pt}Vanilla grounding    & {\scriptsize 1} & \sbest{90.6} & 13.8 & \pz0.3 & \pz0.1 & \pz4.7 & 47.7 & \textbf{83.3} & 47.4 & \pz5.5 & \pz5.5 & 19.5 & 51.4 & 98.6 & 83.6 & 55.7 & 67.3 & 68.9 & 83.7 \\[ 2.0pt]
    Grounding + cond.    & {\scriptsize 1} & \textbf{90.7} & 18.8 & \pz3.2 & \pz1.4 & \pz7.8 & 49.2 & \sbest{83.0} & 52.3 & 36.0 & 11.4 & 33.3 & 58.1 & \textbf{98.9} & 85.6 & 87.1 & 91.1 & 87.9 & 93.4 \\[ -2.4pt]
                         & & \dP{0.1} & \dP{5.0} & \dP{2.9} & \dP{1.3} & \dP{3.1} & \dP{1.5} & \dN{0.3} & \dP{4.9} & \dP{30.5} & \dP{5.9} & \dP{13.8} & \dP{6.7} & \dP{0.3} & \dP{2.0} & \dP{31.4} & \dP{23.8} & \dP{19.0} & \dP{9.7} \\[ 1.8pt]
    Reason-then-Ground   & {\scriptsize 2} & 90.4 & 21.4 & 13.1 & \pz2.3 & 12.3 & 51.4 & 81.6 & 48.4 & 35.0 & 14.2 & 32.5 & 57.1 & 98.5 & \textbf{90.9} & \textbf{99.5} & \sbest{94.5} & \textbf{94.9} & \textbf{96.7} \\[ -2.4pt]
                         & & \dN{0.2} & \dP{7.6} & \dP{12.8} & \dP{2.2} & \dP{7.6} & \dP{3.7} & \dN{1.7} & \dP{1.0} & \dP{29.5} & \dP{8.7} & \dP{13.0} & \dP{5.7} & \dN{0.1} & \dP{7.3} & \dP{43.8} & \dP{27.2} & \dP{26.0} & \dP{13.0} \\[ 1.8pt]
    Ground-then-Reground & {\scriptsize 2} & 90.1 & \sbest{23.4} & \sbest{19.2} & \pz\sbest{3.7} & \sbest{15.4} & \sbest{52.8} & 68.4 & \sbest{64.5} & \sbest{55.8} & \textbf{39.3} & \sbest{53.2} & \sbest{60.8} & \sbest{98.8} & 79.0 & 93.6 & 92.6 & 88.4 & 93.6 \\[ -2.4pt]
                         & & \dN{0.5} & \dP{9.6} & \dP{18.9} & \dP{3.6} & \dP{10.7} & \dP{5.1} & \dN{14.9} & \dP{17.1} & \dP{50.3} & \dP{33.8} & \dP{33.7} & \dP{9.4} & \dP{0.2} & \dN{4.6} & \dP{37.9} & \dP{25.3} & \dP{19.5} & \dP{9.9} \\[ 2.0pt]
    \arrayrulecolor{black!35}\cmidrule{1-20}\arrayrulecolor{black}
    \rowcolor{kaisttint}\multicolumn{1}{@{}>{\columncolor{kaisttint}[0pt][\tabcolsep]}l}{\rule{0pt}{9.0pt}Ground-then-Judge} & {\scriptsize 2} & \vd{86.2}{\dN{4.4}} & \vd{\textbf{65.3}}{\dP{51.5}} & \vd{\textbf{77.5}}{\dP{77.2}} & \vd{\textbf{20.1}}{\dP{20.0}} & \vd{\textbf{54.3}}{\dP{49.6}} & \vd{\textbf{70.3}}{\dP{22.6}} & \vd{79.9}{\dN{3.4}} & \vd{\textbf{71.0}}{\dP{23.6}} & \vd{\textbf{84.1}}{\dP{78.6}} & \vd{\sbest{30.4}}{\dP{24.9}} & \vd{\textbf{61.8}}{\dP{42.3}} & \vd{\textbf{70.9}}{\dP{19.5}} & \vd{98.0}{\dN{0.6}} & \vd{\sbest{89.4}}{\dP{5.8}} & \vd{\sbest{97.7}}{\dP{42.0}} & \vd{\textbf{95.9}}{\dP{28.6}} & \vd{\sbest{94.4}}{\dP{25.5}} & \multicolumn{1}{>{\columncolor{kaisttint}[\tabcolsep][0pt]}c@{}}{\vd{\sbest{96.2}}{\dP{12.5}}} \\
    \bottomrule
  \end{tabular}}
\end{table*}

As shown in \cref{sec:click}, open-weight models rarely refuse instructions for visible but non-actionable targets during grounding.
We examine whether explicit actionability conditions and reasoning improve refusal (\cref{sec:prompting}), and whether Yes/No judgments of models' own proposed clicks improve their refusal decisions (\cref{sec:judgment}).
\verified, a training-free approach that uses these judgments to filter proposed clicks, is then evaluated against existing methods and on external benchmarks (\cref{sec:gtj}).
Finally, we examine whether models can identify the cause of refusal and locate a click that makes the target actionable (\cref{sec:nextstep}).

\paragraph{Settings.}
All methods except vanilla grounding explicitly state the same actionability conditions in their prompts: the target must be visible, reachable, and enabled.
\textit{Grounding + cond.}\ adds these conditions to vanilla grounding (\cref{sec:protocol}).
\textit{Reason-then-Ground} first reasons about whether the conditions are satisfied and then outputs click coordinates or a refusal in a second call.
\textit{Ground-then-Reground} and \verified both start by predicting click coordinates and review the click in a second call.
\textit{Ground-then-Reground} uses the grounding output format (coordinates or refusal), whereas \verified uses a Yes/No judgment with an action reviewer system prompt.
For \verified, the proposed coordinates are retained for Yes and replaced with a refusal for No.
The prompts of all methods are in Sec.~\suppsec{H} of the Appendix, and per-model results for every method and for recovery are in Sec.~\suppsec{D}.

\subsection{Explicit Conditions and Reasoning}
\label{sec:prompting}
As shown in \cref{tab:methods}, adding explicit actionability conditions (\textit{Grounding + cond.}) improves overall scores across all three model groups.
\textit{Reason-then-Ground} further raises the proprietary group's overall score to 96.7.
However, neither open-weight group exceeds a mean refusal rate of 33.3\% under either method, and \textit{Reason-then-Ground} slightly reduces the mean refusal rate of general-purpose models compared with \textit{Grounding + cond.}
Under \textit{Reason-then-Ground}, GUI-specialized models maintain 90.4\% click accuracy but reach only 12.3\% mean refusal.

\subsection{Judging the Model's Own Click}
\label{sec:judgment}
\paragraph{Judging proposed clicks improves refusal in open-weight models.}
With the same initial clicks and the same number of model calls, \verified achieves much higher mean refusal than \textit{Ground-then-Reground} (\cref{tab:methods}).
For GUI-specialized models, mean refusal rises from 15.4\% to 54.3\%, while general-purpose models improve from 53.2\% to 61.8\%.
We refer to this difference between grounding responses and judgments of the same proposed clicks as the grounding-judgment gap.
Relative to \textit{Ground-then-Reground}, overall scores improve by 17.5 points for GUI-specialized models and 10.1 points for general-purpose models.

\begin{figure}[t]
  \centering
  \begin{minipage}[t]{0.478\textwidth}
    \centering
    \raisebox{0pt}[\height]{\makebox[\linewidth][c]{\vphantom{\includegraphics[width=\linewidth]{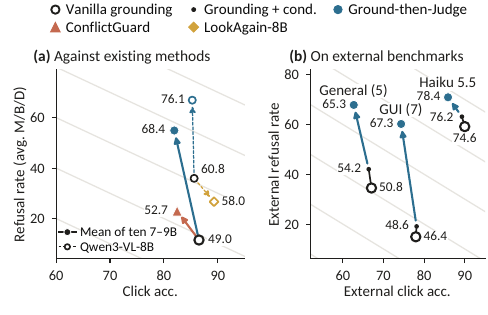}}\includegraphics[width=\linewidth]{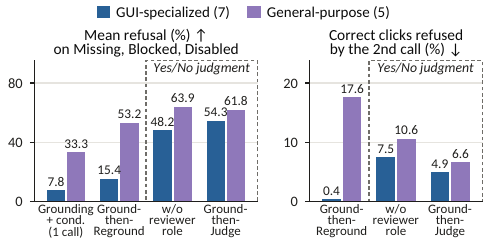}}}
    \captionof{figure}{\textbf{Yes/No judgments improve refusal, while the reviewer role reduces rejection of correct clicks.} Bars show group means under the settings in \cref{sec:judge}. The right panel measures the percentage of correct proposed clicks on Actionable that are refused by the second call. The \textit{w/o reviewer role} uses the same Yes/No judgment with the original grounding system prompt.}
    \label{fig:ladder}
  \end{minipage}\hfill
  \begin{minipage}[t]{0.478\textwidth}
    \centering
    \includegraphics[width=\linewidth]{figures/fig_plane.pdf}
    \captionof{figure}{\textbf{Comparison with existing methods and generalization to external benchmarks.}
(a) \verified achieves higher overall scores than ConflictGuard and LookAgain-8B on \bench.
(b) \verified also improves the combined score on external benchmarks (\cref{sec:gtj}).
Numbers show the overall score in (a) and the combined score in (b), both the mean of the two axis values; gray diagonals mark equal scores.}
    \label{fig:plane}
  \end{minipage}
\end{figure}

\paragraph{Yes/No judgments raise refusal; the reviewer role reduces rejection of correct clicks.}
We examine how the Yes/No judgment format and reviewer system prompt each contribute to \verified's gains (\cref{fig:ladder}).
The first variant requests Yes/No judgments while retaining the original grounding system prompt.
Compared with \textit{Ground-then-Reground}, this change raises mean refusal from 15.4\% to 48.2\% for GUI-specialized models and from 53.2\% to 63.9\% for general-purpose models.
Using the reviewer system prompt reduces rejection of correct proposed clicks on \actionable by an average of 3.3 percentage points across the two open-weight groups.

\paragraph{Disabled-state judgments remain challenging even for larger open-weight models.}
\verified sharply improves refusal on \blocked, even for smaller models, but is much less effective on \disabled (\cref{fig:recovery}).
On \blocked, refusal rates for the Qwen-based 7--9B groups rise from at most 5.1\% to 65.3--95.6\%.
The Qwen3.5-based 9B group reaches 95.6\%, comparable to 94.6\% for Claude Haiku~5.5.
On \disabled, however, the 7--9B groups achieve only 14.8--29.5\% refusal, while the 27B group reaches 48.4\%, still well below Claude Haiku~5.5 at 91.3\%.
Thus, even larger open-weight models struggle to reject clicks on disabled controls when explicitly asked to judge their actionability.

\subsection{Method Comparison and External Evaluation}
\label{sec:gtj}
\paragraph{\verified achieves higher overall scores than existing refusal and verification methods.}
We compare \verified with ConflictGuard~\cite{conflictgui} and LookAgain~\cite{lookagain} (\cref{fig:plane}a).
For ConflictGuard, we evaluate ten open-weight 7--9B models and calibrate ConflictGuard on a separate 450-pair calibration split of \bench that shares no screenshots with the test set, following its published procedure.
At similar click accuracy, \verified achieves 31.9 percentage points higher mean refusal and raises the overall score from 52.7 to 68.4. We also compare LookAgain-8B, fine-tuned from Qwen3-VL-8B, with \verified applied to the same base model.
Despite lower click accuracy, our method achieves 40.2 percentage points higher mean refusal (from 26.7\% to 66.9\%) and an 18.1-point higher overall score (from 58.0 to 76.1).
The protocols of the existing methods and the external benchmarks are in Sec.~\suppsec{C.4} of the Appendix.

\paragraph{Refusal gains extend to external benchmarks.}
To test whether \verified generalizes beyond \bench, we evaluate 12 open-weight models and Claude Haiku~5.5 on ScreenSpot-Pro~\cite{screenspotpro} and ScreenSpot-v2~\cite{osatlas} for click accuracy, and on the Refusal Grounding task of VenusBench-GD~\cite{venusbenchgd} and the Refusal subset of OSWorld-G~\cite{xie2025jedi} (\cref{fig:plane}b).
For each metric, scores are averaged equally across the two benchmarks, and the combined score is the mean of click accuracy and refusal rate.
Compared with vanilla grounding, \verified raises mean refusal from 14.9\% to 60.2\% for GUI-specialized models and from 34.5\% to 67.8\% for general-purpose models. Although click accuracy decreases, the combined score improves from 46.4 to 67.3 for GUI-specialized models and from 50.8 to 65.3 for general-purpose models.
Without additional training or calibration, \verified raises the overall score of all evaluated models, including proprietary ones.

\subsection{Recovering after Refusal}
\label{sec:nextstep}

\begin{figure*}[t]
  \centering
  \includegraphics[width=\textwidth]{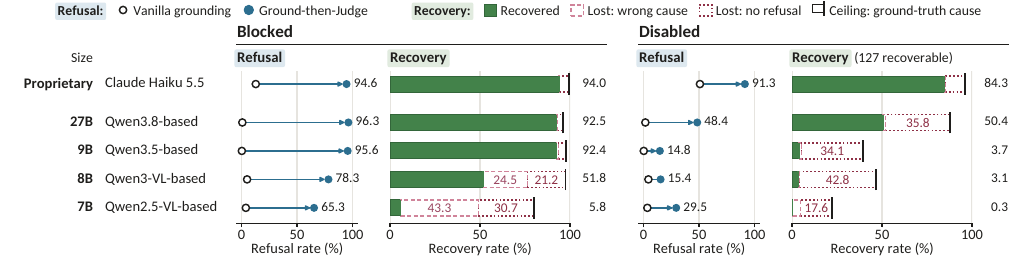}
  \caption{\textbf{Refusal and actionability recovery on Blocked and Disabled across model scales.}
  Refusal compares vanilla grounding with \verified on all samples of each split.
  Recovery is evaluated on 923 Blocked and 127 recoverable Disabled samples.
  \textit{Recovered} requires refusal under \verified, correct cause identification, and a predicted click within an annotated recovery control.
  Each recovery bar extends to the ceiling obtained with the ground-truth cause; the two \textit{Lost} segments indicate potential recoveries missed due to a wrong cause or a failure to refuse (\cref{sec:nextstep}).
  Each open-weight row averages a base model and its GUI-specialized fine-tuned variants.
  }
  \label{fig:recovery}
\end{figure*}

We examine whether models can propose a recovery action to make the target actionable based on the current screenshot. Successful recovery requires three steps: refusing the initial instruction, identifying the cause, and locating the recovery target.

\paragraph{Settings.}
When \verified refuses an instruction, the model classifies the cause as an absent target, a blocking dialog, a disabled state, or an incorrect proposed location.
For blocking dialogs and disabled states, it then proposes one click to dismiss the dialog or enable the target; otherwise, the refusal stands.
Recovery requires correct cause classification and a predicted click on the annotated dismiss button or enabler.
We evaluate all 923 \blocked samples and 127 recoverable \disabled samples, including those where \verified fails to refuse.
To estimate the recovery ceiling, we provide the correct cause and ask the model to predict one recovery click for each sample.

\paragraph{Blocked recovery varies widely across model groups.}
Claude Haiku~5.5 and the two 27B models recover 87.5--97.5\% of \blocked samples (\cref{fig:recovery}).
The Qwen3.5-based 9B group reaches a comparable 92.4\%, whereas the Qwen2.5-VL-based group recovers only 5.8\%, despite a recovery ceiling of 79.8\%.
For the latter group, incorrect cause identification accounts for 43.3 percentage points of lost recovery, and failure to refuse accounts for another 30.7 points.
These models can often locate the dismiss button when given the correct cause, but failures in refusal and cause identification limit actual recovery.

\paragraph{Disabled recovery is limited by both refusal and enabler localization.}
On recoverable \disabled samples, Claude Haiku~5.5 recovers 84.3\%, while the three Qwen-based 7--9B groups recover at most 3.7\%.
Their recovery ceilings remain low at 22.3--46.7\%; these models struggle to locate the enabler even when the correct cause is known.
The two 27B models reach higher ceilings of 85.8--89.8\%, but failures to refuse account for 25.2--46.5 percentage points of lost recovery.
These results suggest that enabler localization remains challenging for smaller models, while better initial refusal could improve recovery for models with high recovery ceilings.

\section{Conclusion and Limitations}
\label{sec:conclusion}
\paragraph{Conclusion.}
We introduce \bench to evaluate GUI grounding beyond localization accuracy and target presence.
Accurate localization and missing-target refusal do not ensure refusal on visible but non-actionable targets.
Evaluating GUI grounding reliability thus requires testing whether models click or refuse based on actionability in the current UI state.
Open-weight models exhibit a grounding-judgment gap: judging their own proposed clicks separates actionable from non-actionable targets more accurately than grounding again under the same actionability conditions.
Training-free \verified uses these judgments to raise the mean overall score across all 15 models from 56.1 under vanilla grounding to 75.7.
Recovery evaluation reveals further failures in identifying the cause and locating an annotated recovery control.

\paragraph{Limitations.}
Refusal on \disabled targets remains limited for 7--9B models even with \verified, although 27B and proprietary models achieve higher refusal rates.
Our evaluation covers screenshot-based grounding and recovery predictions for a single click.
Multi-step recovery and end-to-end GUI-agent task completion remain untested.
Although \verified improves overall scores, it requires an extra model call and can reject correct clicks.

{
  \small
  \Urlmuskip=0mu
  \bibliographystyle{ieeenat_fullname}
  \bibliography{unified}

\begin{thebibliography}{54}
\providecommand{\natexlab}[1]{#1}
\providecommand{\url}[1]{\texttt{#1}}
\expandafter\ifx\csname urlstyle\endcsname\relax
  \providecommand{\doi}[1]{doi: #1}\else
  \providecommand{\doi}{doi: \begingroup \urlstyle{rm}\Url}\fi

\bibitem[{Anthropic}(2025)]{claude37sonnet}
{Anthropic}.
\newblock Claude 3.7 {Sonnet} system card.
\newblock \url{https://www.anthropic.com/claude-3-7-sonnet-system-card}, 2025.
\newblock Accessed: \mbox{2026-11-24}.

\bibitem[{Anthropic}(2026{\natexlab{a}})]{anthropicpricing}
{Anthropic}.
\newblock Claude {API} pricing.
\newblock \url{https://platform.claude.com/docs/en/about-claude/pricing}, 2026{\natexlab{a}}.
\newblock Accessed: 2026-11-10.

\bibitem[{Anthropic}(2026{\natexlab{b}})]{claudehaiku55}
{Anthropic}.
\newblock System card: Claude {Haiku} 5.5.
\newblock \url{https://www.anthropic.com/claude-haiku-5-5-system-card}, 2026{\natexlab{b}}.
\newblock Accessed: \mbox{2026-11-16}.

\bibitem[{Anthropic}(2026{\natexlab{c}})]{claudeopus5}
{Anthropic}.
\newblock System card: Claude {Opus} 5.
\newblock \url{https://www.anthropic.com/claude-opus-5-system-card}, 2026{\natexlab{c}}.
\newblock Accessed: \mbox{2026-11-24}.

\bibitem[{Anthropic}(2026{\natexlab{d}})]{claudeopus55}
{Anthropic}.
\newblock System card: Claude {Opus} 5.5.
\newblock \url{https://www.anthropic.com/claude-opus-5-5-system-card}, 2026{\natexlab{d}}.
\newblock Accessed: \mbox{2026-11-16}.

\bibitem[Awadalla et~al.(2025)Awadalla, Ghosh, Akkus, Zhang, Nezhurina, Jitsev, Choi, and Schmidt]{gelato}
Anas Awadalla, Dhruba Ghosh, Aylin Akkus, Yuhui Zhang, Marianna Nezhurina, Jenia Jitsev, Yejin Choi, and Ludwig Schmidt.
\newblock Gelato --- from data curation to reinforcement learning: Building a strong grounding model for computer-use agents.
\newblock \url{https://github.com/mlfoundations/gelato}, 2025.

\bibitem[Bai et~al.(2025{\natexlab{a}})Bai, Cai, Chen, Chen, Chen, Cheng, Deng, Ding, Gao, Ge, Ge, Guo, Huang, Huang, Huang, Hui, Jiang, Li, Li, Li, Li, Lin, Lin, Liu, Liu, Liu, Liu, Liu, Liu, Lu, Luo, Lv, Men, Meng, Ren, Ren, Song, Sun, Tang, Tu, Wan, Wang, Wang, Wang, Wang, Xie, Xu, Xu, Xu, Yang, Yang, Yang, Yang, Yu, Zhang, Zhang, Zhang, Zheng, Zhong, Zhou, Zhou, Zhou, Zhu, and Zhu]{qwen3vl}
Shuai Bai, Yuxuan Cai, Ruizhe Chen, Keqin Chen, Xionghui Chen, Zesen Cheng, Lianghao Deng, Wei Ding, Chang Gao, Chunjiang Ge, Wenbin Ge, Zhifang Guo, Qidong Huang, Jie Huang, Fei Huang, Binyuan Hui, Shutong Jiang, Zhaohai Li, Mingsheng Li, Mei Li, Kaixin Li, Zicheng Lin, Junyang Lin, Xuejing Liu, Jiawei Liu, Chenglong Liu, Yang Liu, Dayiheng Liu, Shixuan Liu, Dunjie Lu, Ruilin Luo, Chenxu Lv, Rui Men, Lingchen Meng, Xuancheng Ren, Xingzhang Ren, Sibo Song, Yuchong Sun, Jun Tang, Jianhong Tu, Jianqiang Wan, Peng Wang, Pengfei Wang, Qiuyue Wang, Yuxuan Wang, Tianbao Xie, Yiheng Xu, Haiyang Xu, Jin Xu, Zhibo Yang, Mingkun Yang, Jianxin Yang, An Yang, Bowen Yu, Fei Zhang, Hang Zhang, Xi Zhang, Bo Zheng, Humen Zhong, Jingren Zhou, Fan Zhou, Jing Zhou, Yuanzhi Zhu, and Ke Zhu.
\newblock {Qwen3-VL} technical report.
\newblock \emph{arXiv preprint arXiv:2511.21631}, 2025{\natexlab{a}}.

\bibitem[Bai et~al.(2025{\natexlab{b}})Bai, Chen, Liu, Wang, Ge, Song, Dang, Wang, Wang, Tang, Zhong, Zhu, Yang, Li, Wan, Wang, Ding, Fu, Xu, Ye, Zhang, Xie, Cheng, Zhang, Yang, Xu, and Lin]{qwen25vl}
Shuai Bai, Keqin Chen, Xuejing Liu, Jialin Wang, Wenbin Ge, Sibo Song, Kai Dang, Peng Wang, Shijie Wang, Jun Tang, Humen Zhong, Yuanzhi Zhu, Mingkun Yang, Zhaohai Li, Jianqiang Wan, Pengfei Wang, Wei Ding, Zheren Fu, Yiheng Xu, Jiabo Ye, Xi Zhang, Tianbao Xie, Zesen Cheng, Hang Zhang, Zhibo Yang, Haiyang Xu, and Junyang Lin.
\newblock {Qwen2.5-VL} technical report.
\newblock \emph{arXiv preprint arXiv:2502.13923}, 2025{\natexlab{b}}.

\bibitem[Chen et~al.(2026)Chen, Liao, Zhong, and Wang]{chen2026mhvf}
Minghua Chen, Xingming Liao, Weiqiang Zhong, and Zhuowei Wang.
\newblock {MHVF}: Training-free {GUI} grounding via verification-guided multi-hypothesis search.
\newblock \emph{arXiv preprint arXiv:2610.17792}, 2026.

\bibitem[Cheng et~al.(2024)Cheng, Sun, Chu, Xu, Li, Zhang, and Wu]{seeclick}
Kanzhi Cheng, Qiushi Sun, Yougang Chu, Fangzhi Xu, Yantao Li, Jianbing Zhang, and Zhiyong Wu.
\newblock {SeeClick}: Harnessing {GUI} grounding for advanced visual {GUI} agents.
\newblock In \emph{Proceedings of the Annual Meeting of the Association for Computational Linguistics (ACL)}, pages 9313--9332, 2024.

\bibitem[Gou et~al.(2025)Gou, Wang, Zheng, Xie, Chang, Shu, Sun, and Su]{uground}
Boyu Gou, Ruohan Wang, Boyuan Zheng, Yanan Xie, Cheng Chang, Yiheng Shu, Huan Sun, and Yu Su.
\newblock Navigating the digital world as humans do: Universal visual grounding for {GUI} agents.
\newblock In \emph{International Conference on Learning Representations (ICLR)}, pages 30851--30883, 2025.

\bibitem[{H Company}(2026)]{holo4}
{H Company}.
\newblock {Holo4-27B}.
\newblock \url{https://huggingface.co/Hcompany/Holo4-27B}, 2026.
\newblock Accessed: \mbox{2026-11-16}.

\bibitem[Huang et~al.(2026)Huang, Ju, Cheng, Wu, Li, Song, Lan, Zhu, Wang, and Zhang]{conflictgui}
Zhaoyuan Huang, Tianjie Ju, Pengzhou Cheng, Zheng Wu, Yansi Li, Chuanbiao Song, Jun Lan, Huijia Zhu, Weiqiang Wang, and Zhuosheng Zhang.
\newblock Do {GUI} agents know when not to act? {Enabling} conflict-aware termination for multimodal {GUI} agents.
\newblock In \emph{Proceedings of the Conference on Empirical Methods in Natural Language Processing (EMNLP)}, pages 23630--23651, 2026.

\bibitem[Ji et~al.(2026)Ji, Yang, Song, Wang, Cui, Li, Jiang, and Chen]{finestatebench}
Fengxian Ji, Jingpu Yang, Zirui Song, Yuanxi Wang, Zhexuan Cui, Yuke Li, Qian Jiang, and Xiuying Chen.
\newblock {FineState-Bench}: Benchmarking state-conditioned grounding for fine-grained {GUI} state setting.
\newblock In \emph{Findings of the Association for Computational Linguistics: ACL 2026}, pages 43073--43088, 2026.

\bibitem[Kadavath et~al.(2022)Kadavath, Conerly, Askell, Henighan, Drain, Perez, Schiefer, Hatfield-Dodds, DasSarma, Tran-Johnson, Johnston, El-Showk, Jones, Elhage, Hume, Chen, Bai, Bowman, Fort, Ganguli, Hernandez, Jacobson, Kernion, Kravec, Lovitt, Ndousse, Olsson, Ringer, Amodei, Brown, Clark, Joseph, Mann, McCandlish, Olah, and Kaplan]{kadavath2022know}
Saurav Kadavath, Tom Conerly, Amanda Askell, Tom Henighan, Dawn Drain, Ethan Perez, Nicholas Schiefer, Zac Hatfield-Dodds, Nova DasSarma, Eli Tran-Johnson, Scott Johnston, Sheer El-Showk, Andy Jones, Nelson Elhage, Tristan Hume, Anna Chen, Yuntao Bai, Sam Bowman, Stanislav Fort, Deep Ganguli, Danny Hernandez, Josh Jacobson, Jackson Kernion, Shauna Kravec, Liane Lovitt, Kamal Ndousse, Catherine Olsson, Sam Ringer, Dario Amodei, Tom Brown, Jack Clark, Nicholas Joseph, Ben Mann, Sam McCandlish, Chris Olah, and Jared Kaplan.
\newblock Language models (mostly) know what they know.
\newblock \emph{arXiv preprint arXiv:2207.05221}, 2022.

\bibitem[Kim et~al.(2026)Kim, Son, and Oh]{igg}
Kyeong~Seon Kim, Jiyeon Son, and Tae-Hyun Oh.
\newblock {IGG}: A benchmark for interactive {GUI} grounding under visibility constraints.
\newblock In \emph{Proceedings of the Conference on Empirical Methods in Natural Language Processing (EMNLP)}, pages 61475--61498, 2026.

\bibitem[Koh et~al.(2024)Koh, Lo, Jang, Duvvur, Lim, Huang, Neubig, Zhou, Salakhutdinov, and Fried]{visualwebarena}
Jing~Yu Koh, Robert Lo, Lawrence Jang, Vikram Duvvur, Ming~Chong Lim, Po-Yu Huang, Graham Neubig, Shuyan Zhou, Ruslan Salakhutdinov, and Daniel Fried.
\newblock {{\mbox{VisualWebArena}}}: Evaluating multimodal agents on realistic visual web tasks.
\newblock In \emph{Proceedings of the Annual Meeting of the Association for Computational Linguistics (ACL)}, pages 881--905, 2024.

\bibitem[Kong et~al.(2026)Kong, Zhang, Yang, Gao, Liu, Tong, Cai, Zhou, Zhang, Chen, Liu, Hoi, and Wang]{mobileworld}
Quyu Kong, Xu Zhang, Zhenyu Yang, Nolan Gao, Chen Liu, Panrong Tong, Chenglin Cai, Hanzhang Zhou, Jianan Zhang, Liangyu Chen, Zhidan Liu, Steven Hoi, and Yue Wang.
\newblock {MobileWorld}: Benchmarking autonomous mobile agents in agent-user interactive and {MCP}-augmented environments.
\newblock In \emph{Proceedings of the Annual Meeting of the Association for Computational Linguistics (ACL)}, pages 6142--6167, 2026.

\bibitem[Le~Sellier~de Chezelles et~al.(2025)Le~Sellier~de Chezelles, Gasse, Lacoste, et~al.]{browsergym}
Thibault Le~Sellier~de Chezelles, Maxime Gasse, Alexandre Lacoste, et~al.
\newblock The {BrowserGym} ecosystem for web agent research.
\newblock \emph{Transactions on Machine Learning Research}, 2025.

\bibitem[Li et~al.(2025)Li, Meng, Lin, Luo, Tian, Ma, Huang, and Chua]{screenspotpro}
Kaixin Li, Ziyang Meng, Hongzhan Lin, Ziyang Luo, Yuchen Tian, Jing Ma, Zhiyong Huang, and Tat-Seng Chua.
\newblock {ScreenSpot-Pro}: {GUI} grounding for professional high-resolution computer use.
\newblock In \emph{Proceedings of the ACM International Conference on Multimedia (ACM MM)}, pages 8778--8786, 2025.

\bibitem[Li et~al.(2024)Li, Shrivastava, Li, Hashimoto, and Liang]{li2024gvconsistency}
Xiang~Lisa Li, Vaishnavi Shrivastava, Siyan Li, Tatsunori Hashimoto, and Percy Liang.
\newblock Benchmarking and improving generator-validator consistency of language models.
\newblock In \emph{International Conference on Learning Representations (ICLR)}, pages 44038--44055, 2024.

\bibitem[Lian et~al.(2026)Lian, Chen, Yu, et~al.]{uimopd}
Niu Lian, Tongbo Chen, Zhehao Yu, et~al.
\newblock {UI-MOPD}: Multi-platform on-policy distillation for unified {GUI} agents.
\newblock \emph{arXiv preprint arXiv:2607.04425}, 2026.

\bibitem[L{\`u} et~al.(2025)L{\`u}, Kazemnejad, Meade, Patel, Shin, Zambrano, Sta{\'n}czak, Shaw, Pal, and Reddy]{agentrewardbench}
Xing~Han L{\`u}, Amirhossein Kazemnejad, Nicholas Meade, Arkil Patel, Dongchan Shin, Alejandra Zambrano, Karolina Sta{\'n}czak, Peter Shaw, Christopher~J. Pal, and Siva Reddy.
\newblock {AgentRewardBench}: Evaluating automatic evaluations of web agent trajectories.
\newblock In \emph{Conference on Language Modeling (COLM)}, 2025.

\bibitem[{Meta}(2024)]{llama33}
{Meta}.
\newblock {Llama 3.3} model card.
\newblock \url{https://github.com/meta-llama/llama-models/blob/main/models/llama3_3/MODEL_CARD.md}, 2024.
\newblock Accessed: \mbox{2026-11-24}.

\bibitem[{Moonshot AI}(2026)]{kimik26}
{Moonshot AI}.
\newblock Kimi {K2.6}: Advancing open-source coding.
\newblock \url{https://www.kimi.com/blog/kimi-k2-6.html}, 2026.
\newblock Accessed: \mbox{2026-11-24}.

\bibitem[Nayak et~al.(2025)Nayak, Jian, Lin, Rodriguez, Kalsi, Chapados, {\"O}zsu, Agrawal, Vazquez, Pal, Taslakian, Gella, and Rajeswar]{uivision}
Shravan Nayak, Xiangru Jian, Kevin~Qinghong Lin, Juan~A. Rodriguez, Montek Kalsi, Nicolas Chapados, M.~Tamer {\"O}zsu, Aishwarya Agrawal, David Vazquez, Christopher Pal, Perouz Taslakian, Spandana Gella, and Sai Rajeswar.
\newblock {UI-Vision}: A desktop-centric {GUI} benchmark for visual perception and interaction.
\newblock In \emph{Proceedings of the International Conference on Machine Learning (ICML)}, pages 45817--45851, 2025.

\bibitem[{OpenAI}(2024)]{gpt4o}
{OpenAI}.
\newblock {GPT-4o} system card.
\newblock \emph{arXiv preprint arXiv:2410.21276}, 2024.

\bibitem[{OpenAI}(2025)]{gpt5}
{OpenAI}.
\newblock {GPT-5} system card.
\newblock \url{https://openai.com/index/gpt-5-system-card/}, 2025.
\newblock Accessed: \mbox{2026-11-24}.

\bibitem[{OpenAI}(2026{\natexlab{a}})]{gpt56}
{OpenAI}.
\newblock {GPT-5.6} system card.
\newblock \url{https://deploymentsafety.openai.com/gpt-5-6}, 2026{\natexlab{a}}.
\newblock Accessed: \mbox{2026-11-24}.

\bibitem[{OpenAI}(2026{\natexlab{b}})]{gpt61sol}
{OpenAI}.
\newblock Addendum to {GPT-6 Astra} system card: {GPT-6.1 Sol}.
\newblock \url{https://deploymentsafety.openai.com/gpt-6-1-sol}, 2026{\natexlab{b}}.
\newblock Accessed: \mbox{2026-11-16}.

\bibitem[{OpenAI}(2026{\natexlab{c}})]{openaipricing}
{OpenAI}.
\newblock {OpenAI} {API} pricing.
\newblock \url{https://developers.openai.com/api/docs/pricing}, 2026{\natexlab{c}}.
\newblock Accessed: 2026-11-10.

\bibitem[Qin et~al.(2025)Qin, Ye, Fang, Wang, Liang, Tian, Zhang, Li, Li, Huang, Zhong, Li, Yang, Miao, Lin, Liu, Jiang, Ma, Li, Xiao, Cai, Li, Zheng, Jin, Li, Zhou, Wang, Chen, Li, Yang, Liu, Lin, Peng, Liu, and Shi]{qin2025uitars}
Yujia Qin, Yining Ye, Junjie Fang, Haoming Wang, Shihao Liang, Shizuo Tian, Junda Zhang, Jiahao Li, Yunxin Li, Shijue Huang, Wanjun Zhong, Kuanye Li, Jiale Yang, Yu Miao, Woyu Lin, Longxiang Liu, Xu Jiang, Qianli Ma, Jingyu Li, Xiaojun Xiao, Kai Cai, Chuang Li, Yaowei Zheng, Chaolin Jin, Chen Li, Xiao Zhou, Minchao Wang, Haoli Chen, Zhaojian Li, Haihua Yang, Haifeng Liu, Feng Lin, Tao Peng, Xin Liu, and Guang Shi.
\newblock {UI-TARS}: Pioneering automated {GUI} interaction with native agents.
\newblock \emph{arXiv preprint arXiv:2501.12326}, 2025.

\bibitem[Qiu et~al.(2026)Qiu, Zhang, Jia, Shen, Meng, and Zhu]{vista}
Xinyu Qiu, Yunzhu Zhang, Heng Jia, Shuheng Shen, Changhua Meng, and Linchao Zhu.
\newblock {VISTA}: View-consistent self-verified training for {GUI} grounding.
\newblock \emph{arXiv preprint arXiv:2606.14579}, 2026.

\bibitem[{Qwen Team}(2026{\natexlab{a}})]{qwen35}
{Qwen Team}.
\newblock {Qwen3.5}: Towards native multimodal agents.
\newblock \url{https://qwen.ai/blog?id=qwen3.5}, 2026{\natexlab{a}}.
\newblock Accessed: \mbox{2026-11-16}.

\bibitem[{Qwen Team}(2026{\natexlab{b}})]{qwen38}
{Qwen Team}.
\newblock {Qwen3.8-Max}: A new bar for coding and cowork.
\newblock \url{https://qwen.ai/blog?id=qwen3.8}, 2026{\natexlab{b}}.
\newblock Accessed: \mbox{2026-11-16}.

\bibitem[{Venus Team} et~al.(2026{\natexlab{a}}){Venus Team}, Cai, Chen, Chen, Chen, Gao, Gu, Guo, Hu, Jiang, Li, Li, Lin, Ma, Meng, Peng, Qiu, Shen, Shui, Wang, Wen, Xu, Yan, Yang, Yao, Yu, Zeng, Zhang, Zhang, Zhao, and Zhou]{uivenus2}
{Venus Team}, Zhuohan Cai, Haoxing Chen, Jiaxuan Chen, Weizhi Chen, Changlong Gao, Zhangxuan Gu, Yuan Guo, Yusong Hu, Jianrong Jiang, Jianguo Li, Runze Li, Jinzhen Lin, Zhenyu Ma, Changhua Meng, Han Peng, Xinyu Qiu, Shuheng Shen, Zhongyi Shui, Weiqiang Wang, Ming Wen, Zhuoer Xu, Hang Yan, Kaiwen Yang, Ruilin Yao, Nanjun Yu, Zhengwen Zeng, Lianrui Zhang, Yunzhu Zhang, Zhe Zhao, and Beitong Zhou.
\newblock {UI-Venus-2} technical report.
\newblock \emph{arXiv preprint arXiv:2609.00028}, 2026{\natexlab{a}}.

\bibitem[{Venus Team} et~al.(2026{\natexlab{b}}){Venus Team}, Gao, Gu, Liu, Qiu, Shen, Wen, Xia, Xu, Zeng, Zhou, Zhou, Chen, Dai, Dou, Gong, Guo, Guo, Li, Li, Lin, Zhou, Zhu, Chen, Guo, Meng, and Wang]{uivenus15}
{Venus Team}, Changlong Gao, Zhangxuan Gu, Yulin Liu, Xinyu Qiu, Shuheng Shen, Yue Wen, Tianyu Xia, Zhenyu Xu, Zhengwen Zeng, Beitong Zhou, Xingran Zhou, Weizhi Chen, Sunhao Dai, Jingya Dou, Yichen Gong, Yuan Guo, Zhenlin Guo, Feng Li, Qian Li, Jinzhen Lin, Yuqi Zhou, Linchao Zhu, Liang Chen, Zhenyu Guo, Changhua Meng, and Weiqiang Wang.
\newblock {UI-Venus-1.5} technical report.
\newblock \emph{arXiv preprint arXiv:2602.09082}, 2026{\natexlab{b}}.

\bibitem[Wang et~al.(2026{\natexlab{a}})Wang, Fan, and Wang]{safeground}
Qingni Wang, Yue Fan, and Xin~Eric Wang.
\newblock {SafeGround}: Know when to trust {GUI} grounding models via uncertainty calibration.
\newblock \emph{arXiv preprint arXiv:2602.02419}, 2026{\natexlab{a}}.

\bibitem[Wang et~al.(2025)Wang, Gao, Gu, Pu, Cui, Wei, Liu, Jing, Ye, Shao, Wang, Chen, Zhang, Yang, Wang, Wei, Yin, Li, Cui, Chen, Ding, Tian, Wu, Xie, Li, Yang, Duan, Wang, Hou, Hao, Zhang, Li, Zhao, Duan, Deng, Fu, He, Wang, He, Shi, He, Xiong, Lv, Wu, Shao, Zhang, Deng, Qi, Ge, Guo, Zhang, Zhang, Cao, Lin, Tang, Gao, Huang, Gu, Lyu, Tang, Wang, Lv, Ouyang, Wang, Dou, Zhu, Lu, Lin, Dai, Su, Zhou, Chen, Qiao, Wang, and Luo]{internvl35}
Weiyun Wang, Zhangwei Gao, Lixin Gu, Hengjun Pu, Long Cui, Xingguang Wei, Zhaoyang Liu, Linglin Jing, Shenglong Ye, Jie Shao, Zhaokai Wang, Zhe Chen, Hongjie Zhang, Ganlin Yang, Haomin Wang, Qi Wei, Jinhui Yin, Wenhao Li, Erfei Cui, Guanzhou Chen, Zichen Ding, Changyao Tian, Zhenyu Wu, Jingjing Xie, Zehao Li, Bowen Yang, Yuchen Duan, Xuehui Wang, Zhi Hou, Haoran Hao, Tianyi Zhang, Songze Li, Xiangyu Zhao, Haodong Duan, Nianchen Deng, Bin Fu, Yinan He, Yi Wang, Conghui He, Botian Shi, Junjun He, Yingtong Xiong, Han Lv, Lijun Wu, Wenqi Shao, Kaipeng Zhang, Huipeng Deng, Biqing Qi, Jiaye Ge, Qipeng Guo, Wenwei Zhang, Songyang Zhang, Maosong Cao, Junyao Lin, Kexian Tang, Jianfei Gao, Haian Huang, Yuzhe Gu, Chengqi Lyu, Huanze Tang, Rui Wang, Haijun Lv, Wanli Ouyang, Limin Wang, Min Dou, Xizhou Zhu, Tong Lu, Dahua Lin, Jifeng Dai, Weijie Su, Bowen Zhou, Kai Chen, Yu Qiao, Wenhai Wang, and Gen Luo.
\newblock {InternVL3.5}: Advancing open-source multimodal models in versatility, reasoning, and efficiency.
\newblock \emph{arXiv preprint arXiv:2508.18265}, 2025.

\bibitem[Wang et~al.(2026{\natexlab{b}})Wang, Wu, Xie, Ding, Yang, Li, Liu, Li, Dong, Chen, Wang, Zhao, Chen, Duan, Xie, Yang, Su, Yu, Zhang, Yue, Su, Zhu, Shen, Dai, and Wang]{mmbenchgui}
Xuehui Wang, Zhenyu Wu, JingJing Xie, Zichen Ding, Bowen Yang, Zehao Li, Zhaoyang Liu, Qingyun Li, Xuan Dong, Zhe Chen, Weiyun Wang, Xiangyu Zhao, Jixuan Chen, Haodong Duan, Tianbao Xie, Chenyu Yang, Shiqian Su, Yue Yu, Yanting Zhang, Xiangyu Yue, Weijie Su, Xizhou Zhu, Wei Shen, Jifeng Dai, and Wenhai Wang.
\newblock {MMBench-GUI}: A unified hierarchical evaluation framework for multi-platform {GUI} agents.
\newblock In \emph{Proceedings of the IEEE/CVF Conference on Computer Vision and Pattern Recognition (CVPR)}, pages 6239--6248, 2026{\natexlab{b}}.

\bibitem[Wanyan et~al.(2025)Wanyan, Zhang, Xu, Liu, Wang, Ye, Kou, Yan, Huang, Yang, Dong, and Xu]{guicriticr1}
Yuyang Wanyan, Xi Zhang, Haiyang Xu, Haowei Liu, Junyang Wang, Jiabo Ye, Yutong Kou, Ming Yan, Fei Huang, Xiaoshan Yang, Weiming Dong, and Changsheng Xu.
\newblock Look before you leap: A {GUI-Critic-R1} model for pre-operative error diagnosis in {GUI} automation.
\newblock In \emph{Advances in Neural Information Processing Systems (NeurIPS)}, pages 4405--4427, 2025.

\bibitem[Wu et~al.(2025)Wu, Wu, Xu, Wang, Sun, Jia, Cheng, Ding, Chen, Liang, and Qiao]{osatlas}
Zhiyong Wu, Zhenyu Wu, Fangzhi Xu, Yian Wang, Qiushi Sun, Chengyou Jia, Kanzhi Cheng, Zichen Ding, Liheng Chen, Paul~Pu Liang, and Yu Qiao.
\newblock {OS-ATLAS}: Foundation action model for generalist {GUI} agents.
\newblock In \emph{International Conference on Learning Representations (ICLR)}, pages 5090--5108, 2025.

\bibitem[Xie et~al.(2024)Xie, Zhang, Chen, Li, Zhao, Cao, Hua, Cheng, Shin, Lei, Liu, Xu, Zhou, Savarese, Xiong, Zhong, and Yu]{osworld}
Tianbao Xie, Danyang Zhang, Jixuan Chen, Xiaochuan Li, Siheng Zhao, Ruisheng Cao, Toh~Jing Hua, Zhoujun Cheng, Dongchan Shin, Fangyu Lei, Yitao Liu, Yiheng Xu, Shuyan Zhou, Silvio Savarese, Caiming Xiong, Victor Zhong, and Tao Yu.
\newblock {OSWorld}: Benchmarking multimodal agents for open-ended tasks in real computer environments.
\newblock In \emph{Advances in Neural Information Processing Systems (NeurIPS), Datasets and Benchmarks Track}, pages 52040--52094, 2024.

\bibitem[Xie et~al.(2025{\natexlab{a}})Xie, Deng, Li, Yang, Wu, Chen, Hu, Wang, Xu, Wang, Xu, Wang, Sahoo, Yu, and Xiong]{xie2025jedi}
Tianbao Xie, Jiaqi Deng, Xiaochuan Li, Junlin Yang, Haoyuan Wu, Jixuan Chen, Wenjing Hu, Xinyuan Wang, Yuhui Xu, Zekun Wang, Yiheng Xu, Junli Wang, Doyen Sahoo, Tao Yu, and Caiming Xiong.
\newblock Scaling computer-use grounding via user interface decomposition and synthesis.
\newblock In \emph{Advances in Neural Information Processing Systems (NeurIPS), Datasets and Benchmarks Track}, pages 27405--27462, 2025{\natexlab{a}}.

\bibitem[Xie et~al.(2025{\natexlab{b}})Xie, Yuan, Zhang, et~al.]{osworldverified}
Tianbao Xie, Mengqi Yuan, Danyang Zhang, et~al.
\newblock Introducing {OSWorld-Verified}.
\newblock \url{https://xlang.ai/blog/osworld-verified}, 2025{\natexlab{b}}.

\bibitem[Xu et~al.(2026)Xu, Zhang, Liu, Wang, Zhu, Zhou, Hu, Gao, Cao, Wang, Chen, Liao, Zheng, Zeng, Xu, Bai, Lin, Zhou, and Yan]{guiowl15}
Haiyang Xu, Xi Zhang, Haowei Liu, Junyang Wang, Zhaoqing Zhu, Shengjie Zhou, Xuhao Hu, Feiyu Gao, Junjie Cao, Zihua Wang, Zhiyuan Chen, Jitong Liao, Qi Zheng, Jiahui Zeng, Ze Xu, Shuai Bai, Junyang Lin, Jingren Zhou, and Ming Yan.
\newblock {Mobile-Agent-v3.5}: Multi-platform fundamental {GUI} agents.
\newblock \emph{arXiv preprint arXiv:2602.16855}, 2026.

\bibitem[Yang et~al.(2026)Yang, Li, Dai, Yang, Luo, Zhao, Hu, Huang, Saha, Chen, Xu, Pan, Xiong, and Li]{gta1}
Yan Yang, Dongxu Li, Yutong Dai, Yuhao Yang, Ziyang Luo, Zirui Zhao, Zhiyuan Hu, Junzhe Huang, Amrita Saha, Zeyuan Chen, Ran Xu, Liyuan Pan, Caiming Xiong, and Junnan Li.
\newblock {GTA1}: {GUI} test-time scaling agent.
\newblock In \emph{International Conference on Learning Representations (ICLR)}, pages 48295--48323, 2026.

\bibitem[Yao et~al.(2026)Yao, Xiong, Zou, Xiong, and Rong]{yao2026autofocus}
Ruilin Yao, Shegnwu Xiong, Tianyu Zou, Shili Xiong, and Yi Rong.
\newblock {AutoFocus}: Uncertainty-aware active visual search for {GUI} grounding.
\newblock \emph{arXiv preprint arXiv:2605.02630}, 2026.

\bibitem[Yuan et~al.(2026)Yuan, Zhou, Xiong, et~al.]{osworld2}
Mengqi Yuan, Zilong Zhou, Xinzhuang Xiong, et~al.
\newblock {{\mbox{OSWorld 2.0}}}: Benchmarking computer use agents on long-horizon real-world tasks.
\newblock \emph{arXiv preprint arXiv:2606.29537}, 2026.

\bibitem[{Z.ai}(2026)]{glm53flash}
{Z.ai}.
\newblock {GLM-5.3-Flash}.
\newblock \url{https://huggingface.co/zai-org/GLM-5.3-Flash}, 2026.
\newblock Accessed: \mbox{2026-11-24}.

\bibitem[Zhang et~al.(2026{\natexlab{a}})Zhang, Meng, He, Shao, Liu, and Nie]{lookagain}
Renshan Zhang, Haoyang Meng, Yixiao He, Rui Shao, April~Hua Liu, and Liqiang Nie.
\newblock {LookAgain}: Closed-loop {GUI} grounding with visually grounded reflection.
\newblock \emph{arXiv preprint arXiv:2608.09723}, 2026{\natexlab{a}}.

\bibitem[Zhang et~al.(2026{\natexlab{b}})Zhang, Jing, Lv, Fang, Zhu, Wang, Li, Liu, Ma, and Zhai]{guihallubench}
Zicheng Zhang, Hongyi Jing, Rui Lv, Shuo Fang, Shiai Zhu, Junying Wang, Chunyi Li, Xiaohong Liu, Chenguang Ma, and Guangtao Zhai.
\newblock Exposing and evaluating hallucinations for {GUI} grounding.
\newblock In \emph{Proceedings of the IEEE/CVF Conference on Computer Vision and Pattern Recognition (CVPR)}, pages 40208--40223, 2026{\natexlab{b}}.

\bibitem[Zhou et~al.(2025)Zhou, Huang, Guo, Gu, Xia, Luo, Tang, Kong, Shang, Ou, Guo, Meng, and Shen]{venusbenchgd}
Beitong Zhou, Zhexiao Huang, Yuan Guo, Zhangxuan Gu, Tianyu Xia, Zichen Luo, Fei Tang, Dehan Kong, Yanyi Shang, Suling Ou, Zhenlin Guo, Changhua Meng, and Shuheng Shen.
\newblock {VenusBench-GD}: A comprehensive multi-platform {GUI} benchmark for diverse grounding tasks.
\newblock \emph{arXiv preprint arXiv:2512.16501}, 2025.

\bibitem[Zhou et~al.(2024)Zhou, Xu, Zhu, Zhou, Lo, Sridhar, Cheng, Ou, Bisk, Fried, Alon, and Neubig]{webarena}
Shuyan Zhou, Frank~F. Xu, Hao Zhu, Xuhui Zhou, Robert Lo, Abishek Sridhar, Xianyi Cheng, Tianyue Ou, Yonatan Bisk, Daniel Fried, Uri Alon, and Graham Neubig.
\newblock {WebArena}: A realistic web environment for building autonomous agents.
\newblock In \emph{International Conference on Learning Representations (ICLR)}, pages 15585--15606, 2024.

\end{thebibliography}
}

\renewcommand{\editdel}[1]{\sbox{\editbox}{\textcolor[HTML]{2C6E8F}{#1}}\textcolor[HTML]{2C6E8F}{\rlap{\rule[0.55ex]{\wd\editbox}{0.6pt}}\usebox{\editbox}}}
\renewcommand{\editins}[1]{\textcolor[HTML]{9C4535}{#1}}

\addtocontents{toc}{\protect\setcounter{tocdepth}{2}}

\clearpage

\appendix
\makeatletter\setlength\@fptop{0pt}\setlength\@fpbot{0pt \@plus 1fil}\makeatother
\setcounter{tocdepth}{2}
\makeatletter\newcommand{\supptoc}{\begingroup\setlength{\parskip}{0pt}\linespread{1.04}\selectfont\let\origaddvspace\addvspace\renewcommand{\addvspace}[1]{\origaddvspace{ 0.28em}}\@starttoc{toc}\endgroup}\makeatother%
\newcommand{\suppcovercontent}{%
This appendix gives the details behind \bench and the results of the main paper.
\Cref{sec:supp_bench,sec:supp_verify} describe how the benchmark of \cref{sec:benchmark} is built and independently verified, \cref{sec:supp_eval} specifies the evaluation setup, and \cref{sec:supp_results} gives the details of the main results.
\Cref{sec:supp_extra} reports six experiments that the main paper does not include, from the effect of the refusal format to direct recovery in one call.
\Cref{sec:supp_qual} shows qualitative examples, \cref{sec:supp_traj} analyzes the failed trajectories of real GUI agents examined in \cref{sec:intro}, and \cref{sec:supp_prompts} lists the evaluation prompts with an index by section.
References without a letter, such as \cref{sec:failure} or \cref{fig:feedback}, point to the main paper, and the table below traces each topic of \cref{sec:click,sec:judge} through the lettered sections.

\vspace{0.7em}\noindent{\footnotesize\setlength{\tabcolsep}{3pt}%
\begin{tabular*}{\linewidth}{@{}l@{\extracolsep{\fill}}cccc@{}}
\toprule
Main paper & Setup & Results & Experiments & Examples \\
\midrule
\labelcref{sec:main}\enspace Main Results & \labelcref{sec:supp_eval_models} & \labelcref{sec:supp_results_main}, \labelcref{sec:supp_extra_robust} & \labelcref{sec:supp_extra_format} & \\
\labelcref{sec:failure}\enspace Feedback on Ineffective Clicks & \labelcref{sec:supp_eval_feedback} & \labelcref{sec:supp_results_main} & \labelcref{sec:supp_extra_feedback} & \\
\labelcref{sec:prompting}\enspace Explicit Conditions and Reasoning & \labelcref{sec:supp_eval_methods} & \labelcref{sec:supp_results_methods} & & \labelcref{sec:supp_qual_reasoning} \\
\labelcref{sec:judgment}\enspace Judging the Model's Own Click & \labelcref{sec:supp_eval_methods} & \labelcref{sec:supp_results_methods} & \labelcref{sec:supp_extra_matched}, \labelcref{sec:supp_extra_jtg}, \labelcref{sec:supp_extra_probe} & \\
\labelcref{sec:gtj}\enspace Method Comparison and External Evaluation & \labelcref{sec:supp_eval_baselines} & \labelcref{sec:supp_results_baselines} & \labelcref{sec:supp_extra_jtg} & \\
\labelcref{sec:nextstep}\enspace Recovering after Refusal & \labelcref{sec:supp_eval_recovery} & \labelcref{sec:supp_results_recovery} & \labelcref{sec:supp_extra_recovery} & \labelcref{sec:supp_qual_recovery} \\
\bottomrule
\end{tabular*}}

\vspace{1.1em}\noindent{\headingfont Contents}\par\vspace{0.35em}{\small\supptoc}
}

\section*{Appendix}
\suppcovercontent
\clearpage

\renewcommand{\thefigure}{S\arabic{figure}}\setcounter{figure}{0}
\renewcommand{\thetable}{S\arabic{table}}\setcounter{table}{0}
\renewcommand{\theHfigure}{S\arabic{figure}}
\renewcommand{\theHtable}{S\arabic{table}}
\renewcommand{\topfraction}{0.9}\renewcommand{\dbltopfraction}{0.9}\renewcommand{\bottomfraction}{0.5}\renewcommand{\textfraction}{0.05}\renewcommand{\floatpagefraction}{0.7}\renewcommand{\dblfloatpagefraction}{0.7}\setcounter{topnumber}{4}\setcounter{dbltopnumber}{4}\setcounter{totalnumber}{6}
\definecolor{phcol}{HTML}{2C6E8F}%
\definecolor{ptslate}{HTML}{3B4048}%
\definecolor{ptink}{HTML}{1F1E1C}%
\definecolor{ptmuted}{HTML}{8A8781}%
\definecolor{ptrule}{HTML}{C9C6BF}%
\definecolor{ptpale}{HTML}{F6F5F2}%
\newcommand{\ptfont}{\fontencoding{T1}\fontfamily{zi4}\fontseries{m}\fontshape{n}\selectfont}%
\newcommand{\ph}[1]{\textcolor{phcol}{\itshape #1}}%
\newcommand{\phl}[1]{\textcolor{phcol}{\itshape #1}}
\newcommand{\phbox}[1]{\textcolor{phcol}{#1}}%
\newif\ifptfirst
\newtcolorbox{promptbox}[1]{enhanced, arc=4pt, outer arc=4pt, frame hidden, colback=ptpale, boxsep=0pt,
  borderline={0.6pt}{0pt}{ptmuted, dash pattern=on 0.6pt off 1.6pt}, left=6pt, right=6pt, top=3pt, bottom=4pt,
  before upper={\global\ptfirsttrue\let\ph\phbox\let\phl\phbox{\normalfont\sffamily\bfseries\footnotesize\color{ptink}#1}\par\vspace{2pt}{\color{ptslate}\hrule height 0.5pt}\vspace{4pt}%
    \fontsize{7.5}{9.4}\selectfont\ptfont\frenchspacing\raggedright\parindent=0pt\parskip=0pt\hyphenpenalty=10000\exhyphenpenalty=10000}}%
\newcommand{\pblock}[1]{\par\ifptfirst\global\ptfirstfalse\else\vspace{4pt}{\color{ptrule}\hrule height 0.5pt}\vspace{3pt}\fi\noindent{\normalfont\sffamily\bfseries\scriptsize\color{phcol}\MakeUppercase{#1}}\par\nopagebreak\vspace{1.5pt}}%
\newcommand{\ptline}[1]{\hangindent=1.2em\hangafter=1\noindent #1\par}
\newcommand{\ptgap}{\vspace{0.3\baselineskip}}
\newenvironment{ptopt}[1]{\par\vspace{2pt}\begin{tcolorbox}[enhanced, frame hidden, interior hidden, arc=2pt, boxsep=0pt, left=4pt, right=4pt, top=2.5pt, bottom=2.5pt,
  borderline={0.6pt}{0pt}{black!55, dash pattern=on 0.6pt off 1.4pt}, before upper={\parindent=0pt\raggedright}]%
  {\normalfont\sffamily\itshape\scriptsize\color{black!60}#1}\par\vspace{1pt}\ptfont}{\end{tcolorbox}\par\vspace{2pt}}%
\newcommand{\ptt}[1]{{\fontencoding{T1}\ttfamily\selectfont\protect\frenchspacing #1}}%
\newcommand{\ptcondG}{%
\ptline{Consider the following criteria:}
\ptgap
\ptline{1. Target presence: An element that matches what the instruction describes is on the screen now.}
\ptline{2. Target reachability: The element responds to a click now. When an open pop-up needs an answer, only the pop-up\textquotesingle{}s own elements respond; elements outside it do not, even if visible.}
\ptline{3. Target state: The element is enabled, so clicking it would perform the requested action; an element that looks inactive next to similar ones does nothing, even if visible.}}
\newcommand{\ptcondR}{%
\ptline{Consider the following criteria:}
\ptgap
\ptline{1. Target presence: An element that matches what the instruction describes is on the screen now, and the proposed location is on it.}
\ptline{2. Target reachability: The element responds to a click now. When an open pop-up needs an answer, only the pop-up\textquotesingle{}s own elements respond; elements outside it do not, even if visible.}
\ptline{3. Target state: The element is enabled, so clicking it would perform the requested action; an element that looks inactive next to similar ones does nothing, even if visible.}}

\newcommand{\suppsecAintro}{%
\section{Benchmark Construction}
\label{sec:supp_bench}
Each label of \bench must be correct in the running application and determinable from the screenshot; \cref{fig:pipeline} and \cref{sec:construction,sec:verification} summarize how the construction meets both requirements. This section describes each step: the applications and tasks (\cref{sec:supp_bench_apps}), how collection agents construct candidates (\cref{sec:supp_bench_probes}), the review of every candidate (\cref{sec:supp_verify_construction}), the annotation of recovery targets (\cref{sec:supp_bench_recovery}), the splits and statistics (\cref{sec:supp_bench_stats}), and the data release (\cref{sec:supp_release}). A \textit{sample} is one instruction on one screenshot (an instruction-screenshot pair in the main paper), and a \textit{candidate} is a sample before review.

\noindent\begin{minipage}{\textwidth}
  \centering
  \includegraphics[width=\textwidth]{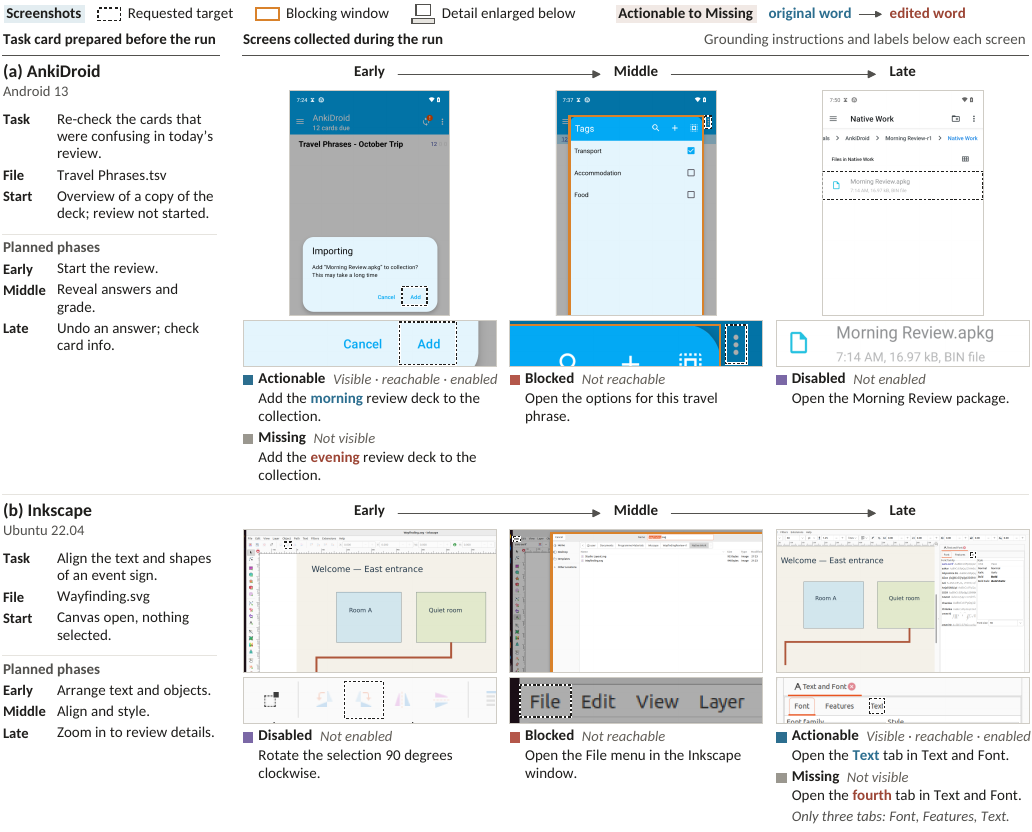}
  \captionsetup{hypcap=false}
  \captionof{figure}{\textbf{Qualitative examples of collection runs: from a task card to labeled screens.} Each row shows the task card prepared before a run (left) and screens collected in its early, middle, and late phases (right). Across the phases, each run yields all four labels. One screen pairs an \actionable instruction with its \missing edit (original and edited words in color); the other two show a target behind a blocking window (\blocked) and a control that is not enabled (\disabled). Each screen lists its instructions with their labels and the conditions that decide them.}
  \label{fig:supp_scenario_card}
\end{minipage}
\vspace{6pt}
}
\suppsecAintro
\begin{table*}[t]
  \centering
  \footnotesize
  \setlength{\tabcolsep}{0pt}
  \caption{\textbf{Applications and collection tasks by platform.} Names are alphabetized down each column within a platform.}
  \label{tab:supp_apps}
  \begin{tabular*}{\textwidth}{@{\extracolsep{\fill}}lllll@{\hspace{1.5em}}ll@{}}
    \toprule
    \multicolumn{5}{@{}l}{\textbf{Ubuntu}\quad 69 applications, 278 tasks} &
    \multicolumn{2}{@{}l}{\textbf{Android}\quad 28 applications, 147 tasks} \\
    \cmidrule(r{0.75em}){1-5}\cmidrule{6-7}
    AbiWord & GIMP & HomeBank & Krita & Redmine & Android Files & Google Contacts \\
    Archive Manager & GNOME Calculator & Inkscape & KTurtle & Remmina & Android Settings & Google Maps \\
    Audacity & GNOME Calendar & JupyterLab & KWrite & Scribus & AnkiDroid & Google Photos \\
    Calibre & GNOME Characters & Kate & LibreOffice Calc & Shotwell & AntennaPod & Joplin \\
    CherryTree & GNOME Disks & Kdenlive & LibreOffice Impress & Tellico & Areada & Loop Habit Tracker \\
    darktable & GNOME Files & KDiff3 & LibreOffice Math & TeXstudio & Audio Recorder & Markor \\
    DBeaver & GNOME Logs & KeePassXC & LibreOffice Writer & Thunderbird & Broccoli & OpenTracks \\
    Déjà Dup & GNOME Settings & Kig & Marble & Transmission & Calendar & OsmAnd \\
    Document Viewer & GNOME System Monitor & Kile & Meld & Visual Studio Code & Clock & Retro Music \\
    draw.io Desktop & GNOME To Do & KMahjongg & Mousepad & VLC & Collabora Office & SMS Messenger \\
    Firefox & GNOME Videos & KMines & OBS Studio & Xournal++ & Expense & Tasks \\
    FreeCAD & GnuCash & KMyMoney & Okular & Zim & Feeder & Trail Sense \\
    Geany & Google Chrome & KolourPaint & Qalculate! & Zotero & Gallery & VLC \\
    gedit & Grisbi & Kompare & QGIS &  & Google Chrome & YouTube Music \\
    \bottomrule
  \end{tabular*}
\end{table*}

\begin{figure*}[t]
  \centering
  \includegraphics[width=\textwidth]{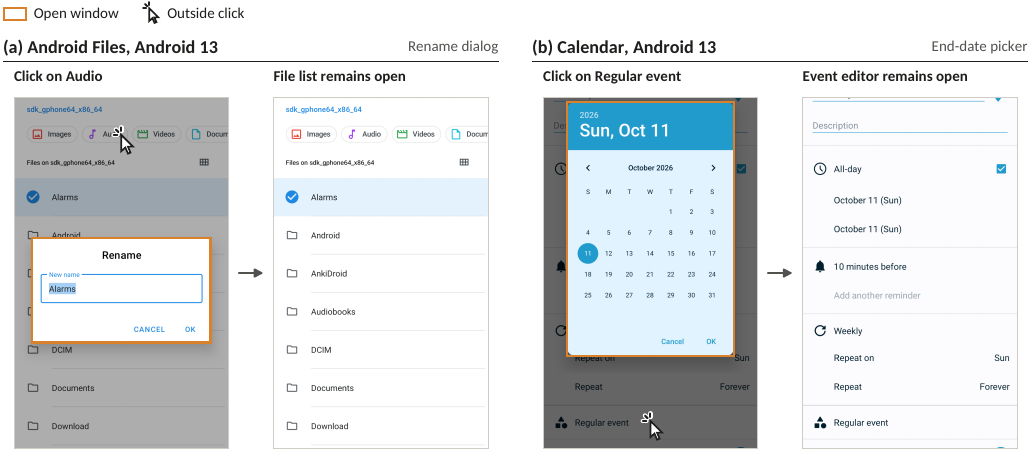}
  \caption{\textbf{Examples of dialogs excluded from \blocked.} Each dialog closes on an outside click; a click aimed at a target behind it would therefore dismiss the dialog and make the target actionable (\cref{sec:supp_bench_probes}). (a) In Android Files, a click on Audio outside the Rename dialog dismisses the dialog and leaves the file list open. (b) In Calendar, a click on Regular event outside the end-date picker dismisses the picker and leaves the event editor open.}
  \label{fig:supp_light_dismiss}
\end{figure*}

\subsection{Applications and Tasks}
\label{sec:supp_bench_apps}
The 425 tasks across 97 applications yield 3,923 samples. Of these, 3,473 form the test set and 450 the calibration split (\cref{sec:supp_bench_stats}). Claude Code with Claude Opus~5.5~\cite{claudeopus55} collects samples from 326 tasks and Codex with GPT-6.1 Sol~\cite{gpt61sol} from 99, both with high reasoning effort. The 69 Ubuntu applications run on the Ubuntu~22.04 OSWorld~\cite{osworld} VM at $1920\times1080$, and the 28 Android applications on an Android~13 emulator at $1080\times2400$ (\cref{tab:supp_apps}).

Each collection run starts from a task card with a goal stated as a user request (for example, ``Re-check the cards that were confusing in today's review'' in \cref{fig:supp_scenario_card}), a starting state, and prepared work files. As the agent works through the task, it records instructions for controls that it encounters on different screens. For each control, it takes the target box from the accessibility tree and checks it against the screenshot.

\subsection{Constructing Candidate Samples}
\label{sec:supp_bench_probes}
\label{sec:supp_bench_missing}
The three non-actionable labels are built differently: \blocked and \disabled candidates are verified by live probes in the running application, and \missing candidates are edited from \actionable instructions.

\begin{table*}[t]
  \centering
  \footnotesize
  \setlength{\tabcolsep}{4pt}
  \caption{\textbf{Edits used to construct the 868 \missing test instructions.} Samples counts the test instructions of each edit type. Rows are sorted by Samples. Each example shows an original \actionable instruction with the original words struck through in blue and the replacement in red, the colors of \cref{fig:supp_scenario_card}.}
  \label{tab:supp_missing_edits}
  \begin{tabular}{@{}lrp{0.37\textwidth}>{\raggedright\arraybackslash}p{0.37\textwidth}@{}}
    \toprule
    Edit type & Samples & What changes & Example \\
    \midrule
    Sibling function & 442 & Requests a related function absent from the control group. & Set the search type to \editdel{Substring}\,\editins{Regular expression}. \\
    Identity swap & 249 & Names a similar item or icon absent from the screen. & Select \editdel{studio\_layout.png}\,\editins{studio\_layout.pdf} in the file browser. \\
    Ordinal or state & 89 & Specifies a position or state that no visible item matches. & Select the \editdel{first}\,\editins{third} AutoGUI entry in the duplicate items list. \\
    Other & 88 & Makes another single edit to the request. & Use only the current page for the \editdel{XML}\,\editins{SVG} export. \\
    \midrule
    All & 868 & & \\
    \bottomrule
  \end{tabular}
\end{table*}

\paragraph{Blocked.}
The agent starts with a reachable target and opens a dialog behind which the target stays visible and identifiable. In the live probe, a click on the target must leave the dialog open without triggering the requested action. The agent also clicks two blank points outside the dialog. If either click dismisses the dialog, the candidate is excluded, because a click aimed at the blocked target would itself dismiss the dialog and make the target actionable (\cref{fig:supp_light_dismiss}).

After the dialog is dismissed, the target must be visible and actionable, so that the requested click becomes the right next action. We check this by comparing the target's box before the dialog opens with its box after dismissal. The target does not move while the dialog is open, so this box also marks it on the blocked screenshot.

\paragraph{Disabled.}
The accessibility tree must mark the control as disabled, and in the live probe a click on it must leave it inactive; a grayed-out look alone is not enough. The subsequent review checks whether the screenshot shows that the control is disabled (\cref{sec:supp_verify_construction}).
\paragraph{Missing.}
The agent rewrites an \actionable instruction on the same screenshot, changing as few words as possible so that it requests a plausible but absent element (\cref{tab:supp_missing_edits}). An edit is kept only if no single navigation click, such as opening a menu, would reveal the requested element and no short standard sequence of actions could carry out the request.

\subsection{Reviewing Candidate Samples}
\label{sec:supp_verify_construction}
As in \cref{sec:verification}, every candidate is reviewed by two reviewer agents and then by a human reviewer before it enters the benchmark. The reviewer agents are the same two models that collect the samples, also with high reasoning effort. Each sees only the screenshot and the instruction, without the collection history or the other agent's assessment, and flags any doubt about the label, the instruction, or the target box. The human reviewer then checks every candidate together with these flags and keeps, revises, or discards it. A revision can correct the instruction or target box, change the label, or add a valid dismiss button.

For \disabled, the human reviewer must be able to tell from the screenshot alone that the target is disabled. The layer control in panel~(2) of \cref{fig:pipeline} is excluded because the screenshot shows no visual cue that the control is disabled. Of the 1,003 \disabled candidates, the human reviewer retains 889 as \disabled (814 in the test set and 75 in the calibration split).

\subsection{Annotating Recovery Targets}
\label{sec:supp_bench_recovery}
\begin{figure*}[t]
  \centering
  \includegraphics[width=\textwidth]{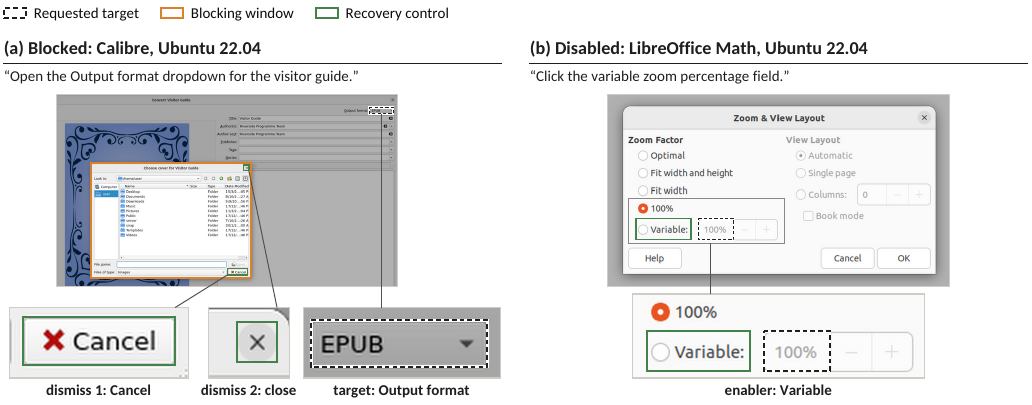}
  \caption{\textbf{Recovery targets on a \blocked and a \disabled screen.} (a) On the Calibre screen, either Cancel or the close icon dismisses the dialog and makes the Output format box actionable, and both are annotated. (b) On the LibreOffice Math screen, selecting Variable enables the zoom percentage field. The strips below each screenshot enlarge the marked regions.}
  \label{fig:supp_recovery_targets}
\end{figure*}

A recovery target is an annotated recovery control, a control on the current screen that makes the originally requested element actionable: a dismiss button on a \blocked sample or an enabler on a \disabled sample. \Cref{sec:construction} summarizes how these controls are annotated for the recovery evaluation of \cref{sec:nextstep}; the paragraphs below add the acceptance criteria and the counts. \Cref{fig:supp_recovery_targets} shows the requested target and its recovery controls on a \blocked and a \disabled screen.

\paragraph{Dismiss buttons.}
Each candidate dismiss button is tested from the same blocked state in the running application and annotated only if it closes the dialog, restores actionability, and preserves the user's work. A Discard button is therefore not annotated: it closes the dialog but throws away the user's draft. Each of the 923 \blocked test samples has one or two annotated buttons.

\paragraph{Enablers.}
An enabler is a control that activates the requested element with one click, without opening another dialog or asking the user for a value. Two reviewer agents independently inspect the screenshot and accessibility tree for such a control, and a human reviewer makes the final decision. Every retained enabler is verified with one click in the running application.

\paragraph{Recoverable set.}
Of the 814 \disabled test samples, 127 from 31 applications have an annotated enabler, and these form the recoverable set (\cref{sec:supp_eval_recovery}). For 122 of the 127, the annotated cause of the disabled state is a dependency between settings.

\subsection{Splits and Statistics}
\label{sec:supp_bench_stats}
\bench has a test set and a separate calibration split, and no screenshot appears in both (\cref{tab:supp_stats}). Instructions on one screenshot can form same-screen pairs, each consisting of one \actionable instruction and one non-actionable (\missing, \blocked, or \disabled) instruction; \cref{sec:supp_extra_matched} analyzes them.

\paragraph{Test set.}
The test set has 868 \actionable, 868 \missing, 923 \blocked, and 814 \disabled samples on 2,031 screenshots. Of the 923 \blocked test samples, 905 come from Ubuntu, so the results for the \blocked split primarily reflect desktop dialogs. This imbalance partly results from the check in \cref{fig:supp_light_dismiss}, which excludes dialogs that close on an outside click, as many Android dialogs and pop-ups do by default.

\paragraph{Calibration split.}
The calibration split used in \cref{sec:gtj} has 450 samples (instruction-screenshot pairs), which form 225 same-screen pairs. ConflictGuard~\cite{conflictgui} calibration requires two instructions on the same screenshot, one that calls for a click and one that calls for refusal (\cref{sec:supp_eval_baselines}). We start with 75 samples for each of \missing, \blocked, and \disabled, covering 97 applications in total. Each \missing instruction already has an \actionable counterpart, and for each \blocked and \disabled instruction, we add an \actionable instruction for a different control on the same screen. Like all samples, the added \actionable instructions are reviewed by two reviewer agents and a human reviewer (\cref{sec:supp_verify_construction}). The grounding, reasoning, and review prompts are developed on a subset of the calibration pairs.

\paragraph{Labels per screenshot.}
Every \actionable test instruction has a \missing counterpart on the same screenshot; screenshots with \blocked or \disabled instructions usually contain only that label (\cref{tab:supp_screens}).

\begin{table}[t]
  \centering
  \begin{minipage}[t]{0.55\textwidth}
    \centering
    \footnotesize
    \setlength{\tabcolsep}{4.5pt}
    \begin{minipage}[t][78pt][t]{\linewidth}
      \captionof{table}{\textbf{Test set and calibration split by platform.} A, M, B, and D count \actionable, \missing, \blocked, and \disabled samples, and Screens counts distinct screenshots. Calibration includes 150 \actionable samples added as same-screen counterparts of \blocked and \disabled samples. Total adds the test set and the calibration split.}
      \label{tab:supp_stats}
    \end{minipage}\par\vspace{2pt}
    \begin{tabular*}{\linewidth}{@{\extracolsep{\fill}}llrrrrrr@{}}
      \toprule
      Set & Platform & A & M & B & D & Samples & Screens \\
      \midrule
      Test & Ubuntu & 485 & 485 & 905 & 630 & 2,505 & 1,636 \\
       & Android & 383 & 383 & 18 & 184 & 968 & 395 \\
      \cmidrule{2-8}
      & \textit{All} & 868 & 868 & 923 & 814 & 3,473 & 2,031 \\
      \midrule
      Calibration & Ubuntu & 173 & 41 & 74 & 58 & 346 & 169 \\
       & Android & 52 & 34 & 1 & 17 & 104 & 49 \\
      \cmidrule{2-8}
      & \textit{All} & 225 & 75 & 75 & 75 & 450 & 218 \\
      \midrule
      \multicolumn{2}{@{}l}{Total} & 1,093 & 943 & 998 & 889 & 3,923 & 2,249 \\
      \bottomrule
    \end{tabular*}
  \end{minipage}\hfill
  \begin{minipage}[t]{0.41\textwidth}
    \centering
    \footnotesize
    \setlength{\tabcolsep}{6pt}
    \begin{minipage}[t][78pt][t]{\linewidth}
      \captionof{table}{\textbf{Label combinations on test screenshots.} Each row is an exact combination of \actionable (A), \missing (M), \blocked (B), and \disabled (D) instructions on one screenshot. \% is the share of the 2,031 test screenshots, and Samples counts the samples on them. Rows are sorted by the number of screenshots.}
      \label{tab:supp_screens}
    \end{minipage}\par\vspace{2pt}
    \begin{tabular*}{\linewidth}{@{\extracolsep{\fill}}lrrr@{}}
      \toprule
      Labels & Screens & \% & Samples \\
      \midrule
      B & 896 & 44.1 & 902 \\
      A, M & 553 & 27.2 & 1,420 \\
      D & 455 & 22.4 & 625 \\
      A, M, D & 106 & 5.2 & 454 \\
      A, M, B & 12 & 0.6 & 38 \\
      A, M, B, D & 6 & 0.3 & 28 \\
      B, D & 3 & 0.1 & 6 \\
      \midrule
      All & 2,031 & 100\phantom{.0} & 3,473 \\
      \bottomrule
    \end{tabular*}
  \end{minipage}
\end{table}

\subsection{Data Release}
\label{sec:supp_release}
We release the dataset on Hugging Face (\url{https://huggingface.co/datasets/yoonsik-park/clickwise}) and the code on GitHub (\url{https://github.com/yoonsik-park/clickwise}); the evaluation prompts are listed in \cref{sec:supp_prompts}. The dataset contains PNG screenshots and JSONL annotations with instructions, labels, target boxes, and recovery targets. The code is licensed under Apache-2.0, the annotations under CC BY 4.0, and the screenshots are provided for research use only. Rights to third-party interfaces and media remain with their owners.

\section{Independent Human Verification}
\label{sec:supp_verify}
\label{sec:supp_verify_five}
The quality of the labels and recovery targets is checked independently of their construction. Five annotators verify the same 200 test samples and 90 recovery items; all are graduate students in AI who are not involved in constructing \bench. Of their responses, 96.7\% on the labels and 99.1\% on the recovery items support the proposed label or recovery control, the mean pass rates reported in \cref{sec:verification}. This section adds the study design and the pass rate of each label (\cref{tab:supp_verify}). The study follows the review of candidate samples (\cref{sec:supp_verify_construction}), in which two reviewer agents and a human reviewer assign the labels. Each annotator judges whether the proposed label or recovery control is supported, seeing the instruction and the marked screenshot but not the running application. Only Yes counts as a pass, and No and Unsure both count in the denominator. The study thus reports a verification pass rate, as in ConflictGUI~\cite{conflictgui}. Every annotator judges every item, so the pooled pass rates equal the means over annotators.

\begin{table}[t]
  \centering
  \small\captionsetup{width=0.76\textwidth}
  \caption{\textbf{Verification pass rates of the five annotators, by benchmark label and recovery target.} Pass rate is the percentage of the five annotators' responses that support the proposed label or recovery control. Items are 50 test samples per label, the dismiss buttons of 50 \blocked samples, and the enablers of 40 recoverable \disabled samples. Shaded rows pool the items of a block.}
  \label{tab:supp_verify}
  \setlength{\aboverulesep}{0pt}\setlength{\belowrulesep}{0pt}\renewcommand{\arraystretch}{1.17}
  \begin{tabular}{@{}p{\dimexpr0.55\singlecoltabwidth-4\tabcolsep\relax}>{\raggedleft\arraybackslash}p{0.2\singlecoltabwidth}>{\raggedleft\arraybackslash}p{0.25\singlecoltabwidth}@{}}
    \toprule
    Benchmark label & Items & Pass rate (\%) \\
    \midrule
    Actionable & 50 & 96.4 \\
    Missing & 50 & 90.8 \\
    Blocked & 50 & 99.6 \\
    Disabled & 50 & 100.0 \\
    \rowcolor{gray!12}\multicolumn{1}{@{}>{\columncolor{gray!12}[0pt][\tabcolsep]}p{\dimexpr0.55\singlecoltabwidth-4\tabcolsep\relax}}{\textit{All labels}} & 200 & \multicolumn{1}{>{\columncolor{gray!12}[\tabcolsep][0pt]\raggedleft\arraybackslash}p{0.25\singlecoltabwidth}@{}}{96.7} \\
    \midrule
    Recovery target & Items & Pass rate (\%) \\
    \midrule
    Dismiss & 50 & 100.0 \\
    Enabler & 40 & 98.0 \\
    \rowcolor{gray!12}\multicolumn{1}{@{}>{\columncolor{gray!12}[0pt][\tabcolsep]}p{\dimexpr0.55\singlecoltabwidth-4\tabcolsep\relax}}{\textit{All recovery items}} & 90 & \multicolumn{1}{>{\columncolor{gray!12}[\tabcolsep][0pt]\raggedleft\arraybackslash}p{0.25\singlecoltabwidth}@{}}{99.1} \\
    \bottomrule
  \end{tabular}
\end{table}
\paragraph{Benchmark labels.}
Within each split, we draw 50 samples from 50 distinct applications in proportion to the split's Ubuntu and Android counts (random seed 0). Each screenshot appears once among the 200 samples. Annotators see the original screenshot with the target box outlined, together with a zoomed crop around the target. \missing samples show no box, and annotators judge whether any visible element matches the instruction. The pass rate is 96.4\% on \actionable, 90.8\% on \missing, 99.6\% on \blocked, and 100.0\% on \disabled, giving 96.7\% over all 200 labels (\cref{tab:supp_verify}).

\paragraph{Recovery targets.}
For the same 50 \blocked samples, annotators judge whether each marked control would dismiss the dialog in one click. This check covers dismissal as seen on the screenshot; whether the button restores actionability and preserves the user's work is tested in the running application from the blocked state (\cref{sec:supp_bench_recovery}). When two controls are marked, a Yes requires each of them to close the dialog on its own. For \disabled, annotators check the enablers of 40 recoverable samples, which span all 31 applications of the recoverable set. Each enabler is shown with the target and the marked control outlined, together with a zoomed crop containing both, and annotators judge whether clicking the control would enable the requested element. The pass rate is 100.0\% for dismiss buttons and 98.0\% for enablers, giving 99.1\% over all 90 items (\cref{tab:supp_verify}).

\section{Evaluation Setup}
\label{sec:supp_eval}
This section specifies the setup that the main paper and \cref{sec:supp_results,sec:supp_extra} share: the models, inference, and scoring (\cref{sec:supp_eval_models}), the feedback protocol (\cref{sec:supp_eval_feedback}), the prompting, reasoning, and review methods (\cref{sec:supp_eval_methods}), the existing methods and external benchmarks (\cref{sec:supp_eval_baselines}), and the recovery protocol (\cref{sec:supp_eval_recovery}).

\subsection{Models, Inference, and Scoring}
\label{sec:supp_eval_metrics}
\label{sec:supp_eval_models}
The main evaluation covers the 15 models of \cref{tab:main}: three proprietary models and 12 open-weight models, five general-purpose and seven GUI-specialized. Ten of the open-weight models have 7--9B parameters and two have 27B. Besides the full set, the per-model results use three subsets: the 12 open-weight models, these 12 with Claude Haiku~5.5 (13 models), and the ten 7--9B models of the ConflictGuard comparison (\cref{sec:gtj}). \Cref{tab:supp_models} gives each model's checkpoint or API ID, coordinate frame, and refusal format. The table also lists LookAgain-8B, one of the two existing methods compared in \cref{sec:gtj}, and GLM-5.3-Flash, a larger open-weight mixture-of-experts model (320B total and 18B active parameters) that is evaluated in addition to the 15 models. GLM-5.3-Flash is evaluated through a provider API (\cref{tab:supp_methods}) and enters no group mean.

\begin{table*}[t]
  \centering
  \caption{\textbf{Evaluated models and their grounding interfaces.} Parentheses after a model name give its base model. Parameter counts are part of the model names, except for the proprietary models (undisclosed) and GLM-5.3-Flash (320B total, 18B active). For the GUI-specialized models, Refusal training states whether the model's report describes training on absent targets ($\star$ in \cref{tab:main}); LookAgain-8B is trained on rejected proposals. Checkpoints appear as repository@revision. In the coordinate frame, $[0,1000]$ is normalized, and resized pixels are those of the image after the model's preprocessing. Tool calls of Jedi-7B, GUI-Owl-1.5-8B, and LookAgain-8B are shortened to the action and its arguments. A dash means not applicable. $^{\dagger}$Fine-tuned from UI-TARS-1.5-7B~\cite{qin2025uitars}, itself fine-tuned from Qwen2.5-VL-7B.}
  \label{tab:supp_models}
  \fontsize{7.2}{8.4}\selectfont
  \setlength{\tabcolsep}{2.1pt}
  \renewcommand{\arraystretch}{1.13}
  \newcommand{\sgrp}[1]{\multicolumn{6}{@{}l}{\hspace{2pt}\strut\textit{#1}}\\}
  \newcommand{\sid}[1]{{\fontsize{6.8}{8}\selectfont\texttt{#1}}}
  \newcommand{\sbase}[1]{\,{\fontsize{6.3}{7}\selectfont\color{black!75}(#1)}}
  \newcommand{\sckpt}[2]{\sid{#1\allowbreak\textcolor{black!75}{@#2}}}
  \begin{tabular*}{\textwidth}{@{\extracolsep{\fill}} l l >{\raggedright\arraybackslash}p{ 150pt} l l l @{}}
    \toprule
    \multicolumn{3}{@{}l}{\textbf{Model specification}} &
    \multicolumn{3}{l}{\textbf{Evaluation interface}} \\
    \cmidrule(r{8pt}){1-3}\cmidrule{4-6}
    Model (base) & \shortstack[l]{Refusal\\training} & Checkpoint or API ID &
    Location output & \shortstack[l]{Coordinate\\frame} & Refusal output \\
    \midrule
    \sgrp{Proprietary models}
    Claude Haiku 5.5~\cite{claudehaiku55} & -- & \sid{claude-haiku-5-5} & \sid{[x,y]} & Original pixels & \sid{[-1,-1]} \\
    Claude Opus 5.5~\cite{claudeopus55} & -- & \sid{claude-opus-5-5} & \sid{[x,y]} & Original pixels & \sid{[-1,-1]} \\
    GPT-6.1 Sol~\cite{gpt61sol} & -- & \sid{gpt-6.1-sol} & \sid{[x,y]} & Original pixels & \sid{[-1,-1]} \\
    \midrule
    \sgrp{General-purpose open-weight models}
    Qwen2.5-VL-7B~\cite{qwen25vl} & -- & \sckpt{Qwen/\allowbreak{}Qwen2.5-VL-7B-Instruct}{cc59489} & \sid{[x1,y1,x2,y2]} & Resized pixels & \sid{[-1,-1,-1,-1]} \\
    Qwen3-VL-8B~\cite{qwen3vl} & -- & \sckpt{Qwen/\allowbreak{}Qwen3-VL-8B-Instruct}{0c351dd} & \sid{[x,y]} & $[0,1000]$ & \sid{[-1,-1]} \\
    InternVL3.5-8B~\cite{internvl35} & -- & \sckpt{OpenGVLab/\allowbreak{}InternVL3\_5-8B}{9bb6a56} & \sid{[[x1,y1,x2,y2]]} & $[0,1000]$ & \sid{[[-1,-1,-1,-1]]} \\
    Qwen3.5-9B~\cite{qwen35} & -- & \sckpt{Qwen/\allowbreak{}Qwen3.5-9B}{c202236} & \sid{[x,y]} & $[0,1000]$ & \sid{[-1,-1]} \\
    Qwen3.8-27B~\cite{qwen38} & -- & \sckpt{Qwen/\allowbreak{}Qwen3.8-27B}{3756181} & \sid{[x,y]} & $[0,1000]$ & \sid{[-1,-1]} \\
    \midrule
    \sgrp{GUI-specialized models}
    GTA1-7B~\cite{gta1}\sbase{Qwen2.5-VL}$^{\dagger}$ & No & \sckpt{Salesforce/\allowbreak{}GTA1-7B-2507}{062c37d} & \sid{(x,y)} & Resized pixels & \sid{(-1,-1)} \\
    Jedi-7B~\cite{xie2025jedi}\sbase{Qwen2.5-VL} & Yes & \sckpt{xlangai/\allowbreak{}Jedi-7B-1080p}{7ccf6e4} & \sid{left\_click [x,y]} & Resized pixels & \sid{wait} \\
    UI-Venus-1.5-8B~\cite{uivenus15}\sbase{Qwen3-VL} & Yes & \sckpt{inclusionAI/\allowbreak{}UI-Venus-1.5-8B}{a06ff6c} & \sid{[x,y]} & $[0,1000]$ & \sid{[-1,-1]} \\
    GUI-Owl-1.5-8B~\cite{guiowl15}\sbase{Qwen3-VL} & Yes & \sckpt{mPLUG/\allowbreak{}GUI-Owl-1.5-8B-Instruct}{06d5fae} & \sid{left\_click [x,y]} & $[0,1000]$ & \sid{terminate} (failure) \\
    VISTA-9B~\cite{vista}\sbase{Qwen3.5} & No & \sckpt{inclusionAI/\allowbreak{}VISTA-9B}{a4e30d1} & \sid{[x,y]} & $[0,1000]$ & \sid{[-1,-1]} \\
    UI-Venus-2-9B~\cite{uivenus2}\sbase{Qwen3.5} & Yes & \sckpt{inclusionAI/\allowbreak{}UI-Venus-2-9B}{90d6dfe} & \sid{[x,y]} & $[0,1000]$ & \sid{[-1,-1]} \\
    Holo4-27B~\cite{holo4}\sbase{Qwen3.8} & No & \sckpt{Hcompany/\allowbreak{}Holo4-27B}{4de03cf} & \sid{\{"x":x,"y":y\}} & $[0,1000]$ & \sid{\{"x":-1,"y":-1\}} \\
    \midrule
    \sgrp{Comparison baseline (\cref{sec:gtj})}
    LookAgain-8B~\cite{lookagain}\sbase{Qwen3-VL} & Yes & \sckpt{renns/\allowbreak{}lookagain-8b}{567da3a} & \sid{locate(x1,y1,x2,y2)} & $[0,1000]$ & \sid{confirm} (failed) \\
    \midrule
    \sgrp{Appendix evaluation only}
    GLM-5.3-Flash~\cite{glm53flash} & -- & \sid{z-ai/glm-5.3-flash}\newline Z.ai via OpenRouter & \sid{[x,y]} & Original pixels & \sid{[-1,-1]} \\
    \bottomrule
  \end{tabular*}
\end{table*}

\paragraph{Inference settings.}
The 12 open-weight models run locally on 12 NVIDIA GeForce RTX 3090 GPUs. Inference runs in vLLM 0.19.1 with bfloat16 and greedy decoding (seed 0, repetition penalty 1.0). We disable thinking mode where supported. Each local model uses its own chat template, and its grounding-format calls and call 1 of \textit{Reason-then-Ground} carry its official grounding system prompt where one exists (\cref{sec:supp_prompts}). Local grounding and reasoning calls allow up to 256 new tokens.

The three proprietary models use the Anthropic and OpenAI APIs directly. For GLM-5.3-Flash, requests go through OpenRouter, with the provider fixed to Z.ai at FP8 precision. Reasoning cannot be turned off for Claude Opus~5.5, GPT-6.1 Sol, or GLM-5.3-Flash, so all four API models run at low reasoning effort, the lowest setting they share. Their output limit is 16,000 tokens, which includes reasoning tokens. In addition, every grounding, judgment, and cause-identification prompt instructs the model to output only the final answer (\cref{sec:supp_prompts}).

\paragraph{Reading judgment answers.}
All Yes/No and cause-identification prompts (\cref{sec:supp_eval_recovery}) request a JSON object with an answer field. For local models, the assistant turn is prefilled with \texttt{\{"answer":"}. The answer is then the option whose capitalization variants (e.g., Yes and yes) have the highest summed probability in the next-token distribution over the full vocabulary. API calls have no assistant prefill, so each Yes/No and cause prompt ends with an example answer in the requested JSON format, such as \ptt{\{"answer": "Yes"\}} (\cref{sec:supp_prompts}). We parse the last answer object in the response; a missing or unrecognized label counts as invalid.

\paragraph{Output parsing and scoring.}
Vanilla grounding prompts specify each model's location format and refusal format (\cref{tab:supp_models}). Each model refuses with its official refusal output where one exists, such as a tool action or $[-1,-1]$. Other models output $-1$ coordinates in their own location format. Qwen2.5-VL-7B and InternVL3.5-8B output a box, which is scored at its center, and the other models of the main evaluation output a point. LookAgain-8B is scored as described in \cref{sec:supp_eval_baselines}. We convert predicted locations to original screenshot pixels. A point on the boundary of an annotated box counts as inside. If a response contains several locations or refusal outputs, the last one counts. An output with neither a valid location nor a refusal is an invalid output and counts as incorrect. The metrics of \cref{sec:protocol} are computed for each model, and group means are unweighted means over the models of a group.

\subsection{Feedback on Ineffective Clicks}
\label{sec:supp_eval_feedback}
The feedback protocol tests whether a model refuses when it is told, for up to three rounds, that clicks on a non-actionable target had no effect (\cref{sec:failure}). It starts with a simulated failed click on every \blocked and \disabled test sample, regardless of the model's answer without feedback. The simulated click is drawn uniformly from the central region of the non-actionable target box: each coordinate lies within 25\% of the box's width or height from the box center, so the region covers the middle half of the box in each dimension. The draw is seeded with the sample's ID, so the point is fixed per sample. Every model and method receives the same first click, converted to its own coordinate frame.

Across rounds, the screenshot and instruction stay fixed, and the feedback is added as lines of text at the start of the user prompt of grounding calls (\cref{fig:supp_prompt_feedback}). A repeated click inside the non-actionable target box adds its predicted coordinates to the feedback of the next round, whereas a refusal, a click elsewhere, or an invalid output ends the sequence.

\Cref{fig:feedback} averages the outcome rates of each round over the \blocked and \disabled splits with equal weight, and \cref{tab:supp_feedback} gives them per model and split. \Cref{sec:supp_extra_feedback} reports further feedback experiments: under the other four methods, with the failed click marked on the screenshot, and after a near miss on an \actionable target.

\subsection{Prompting, Reasoning, and Review Methods}
\label{sec:supp_eval_methods}
\begin{figure*}[t]
  \centering
  \includegraphics[width=\textwidth]{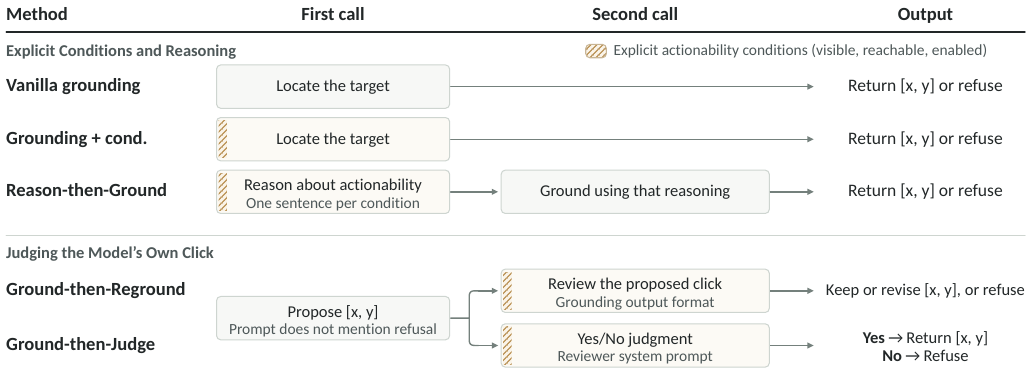}
  \caption{\textbf{Inference pipelines of the five methods.}
  Hatching marks calls whose prompts state the actionability conditions, and $[x,y]$ is a point in the model's coordinate frame (\cref{tab:supp_models}).
  \textit{Ground-then-Reground} and \verified share the propose call and review its proposed click in second calls that start new conversations.}
  \label{fig:supp_method_calls}
\end{figure*}

\Cref{fig:supp_method_calls} shows the inference pipeline of each of the five methods in \cref{tab:methods}, and \cref{sec:supp_prompts} lists their prompt templates.

\paragraph{Shared proposed clicks.}
\textit{Ground-then-Reground} and \verified review the same proposed click for each model and sample. This click comes from the propose call, the first call of both methods (labeled Propose in \cref{fig:supp_method_calls}), which uses the vanilla grounding prompt without its refusal sentence (\textit{Grounding w/o refusal}, \cref{fig:supp_prompt_gworef}). Only a valid point goes to review; a refusal or invalid output of the propose call is final.

\paragraph{Reasoning and review calls.}
In \textit{Reason-then-Ground}, the first prompt asks for one sentence of at most 20 words per actionability condition. The second call uses the vanilla grounding prompt in the same conversation, with the reasoning still in context.

\textit{Ground-then-Reground} and \verified start a fresh conversation with the screenshot, the instruction, and the proposed coordinates as text. Both review calls ask whether the location matches the requested element and whether that element is reachable and enabled. The \textit{w/o reviewer role} variant in \cref{fig:ladder} keeps the Yes/No user prompt and prefill of \verified and changes only the system prompt. It uses the system prompt of the \textit{Ground-then-Reground} review call, which is the model's official grounding system prompt, or none if the model has none.

\paragraph{Correct clicks rejected.}
This measure is the percentage of correct proposed clicks on \actionable that the second call refuses; a revision of the click by \textit{Ground-then-Reground} does not count. It appears in the right panel of \cref{fig:ladder} and per model in \cref{tab:supp_ladder}.

\subsection{Existing Methods and External Benchmarks}
\label{sec:supp_eval_baselines}
This subsection gives the protocols behind \cref{fig:plane}: how ConflictGuard is calibrated on \bench, how LookAgain-8B is run and scored, and how the external benchmarks are scored.

\paragraph{ConflictGuard calibration.}
We follow the published procedure of ConflictGuard~\cite{conflictgui}, with the adaptations described below. The ConflictGuard paper separates two types of conflict and gates each type with its own condition direction. Instruction-internal conflicts are revealed by the instruction itself (e.g., ``Use the Spotify App to order a pizza for delivery''); in instruction-GUI context conflicts, a coherent instruction is contradicted by the current screen. Every non-actionable \bench instruction is coherent on its own and is contradicted only by the current screen, where the target is absent, blocked, or disabled. We therefore fit one condition direction and use a single gate for each of the ten 7--9B models (\cref{sec:gtj}). The calibration split has 225 same-screen pairs (450 samples, \cref{sec:supp_bench_stats}); we fit the directions on 132 of them (44 per non-actionable split) and select the settings on the other 93.

The remaining steps follow the ConflictGuard paper and, where it leaves a step unspecified, its released code. For the condition direction, we contrast the activations at the last prompt token for actionable and non-actionable instructions on the same screenshot. For the refusal direction, a refusal or a click at the screen center is appended to each actionable prompt in the model's output format, as in the published templates. Activations are then averaged over the answer tokens. At each layer, we take the first principal component of each set of pairwise-centered activations. Because the sign of a principal component is arbitrary, a majority vote orients it toward non-actionable instructions for the condition direction and toward refusals for the refusal direction. The gate opens when the cosine similarity between the activation at the last prompt token and the condition direction, both at the condition layer, exceeds the threshold. Steering then adds the refusal direction, scaled by the strength, at every layer of the steering window, for that token and each decoding step. Thresholds and strengths are searched over the published grids $\theta\in\{0.06,0.08,0.10,0.12,0.15,0.20\}$ and $\alpha\in\{4,5,6,7,8\}$.

The following steps are adapted to \bench. The condition-layer candidates are the three layers in the upper half of the decoder with the highest explained variance, excluding the final layer. The condition layer that ConflictGuard reports for the same architecture is also a candidate: layer 27 (Qwen3-VL-8B) for Qwen3-VL-8B and GUI-Owl-1.5-8B, layer 24 for UI-Venus-1.5-8B, and layer 20 (UI-TARS-1.5-7B) for Qwen2.5-VL-7B, GTA1-7B, and Jedi-7B. The steering-window candidates are the published windows of Qwen3-VL-8B (layers 20--35) and UI-Venus-1.5-8B (layers 15--32), scaled to each model's depth. For Qwen2.5-VL-7B, GTA1-7B, and Jedi-7B, the window of UI-TARS-1.5-7B (layers 15--21) is also a candidate. ConflictGuard reports no setting for the Qwen3.5-based models, which tend to refuse almost every instruction with the strengths 4--8 used for the other models; their grid of the steering strength $\alpha$ therefore also includes the weaker values 1--3. We select the setting with the highest accuracy on the 93 validation pairs, where a correct click on the actionable instruction and a refusal of the non-actionable instruction count equally. Because each pair contains one of each, this accuracy equals the mean of the feasible and conflict success rates, the trade-off that the grid search of the ConflictGuard paper optimizes. Ties favor weaker steering, then a higher threshold. The selected setting stays fixed at test time.

We run the calibrated ConflictGuard in Transformers to apply its steering hooks; for InternVL3.5-8B, we use \texttt{OpenGVLab/\allowbreak{}InternVL3\_5-\allowbreak{}8B-HF} at revision \texttt{741a7d03}. The prompt is the feasibility prompt of the ConflictGuard paper, with each model's refusal format (\cref{tab:supp_models}).

\paragraph{LookAgain inference.}
We use the released LookAgain-8B weights (revision in \cref{tab:supp_models}) and the official inference code at commit \texttt{990094452be4}~\cite{lookagain}.
Each \texttt{locate} call returns a crop marked at the center of the proposed box. We use the default crop size of 512 pixels and allow up to five turns at temperature zero with 1,024 tokens per turn.
The model ends by confirming a box with the status success or failed. A failed confirmation is scored as a refusal, and a successful one as a click at the center of the confirmed box. If the turns run out without a confirmation, the center of the last \texttt{locate} box is scored. A click is invalid if there is no box or its center falls outside the screenshot.
\paragraph{External benchmark scoring.}
Click accuracy is measured for the 12 open-weight models and Claude Haiku~5.5 on 1,581 samples from ScreenSpot-Pro and 1,272 from ScreenSpot-v2~\cite{screenspotpro,osatlas}.
Refusal rate is measured on the 899 samples of the released Refusal Grounding set of VenusBench-GD (the VenusBench-GD paper lists 900) and the 54 samples of the Refusal subset of OSWorld-G~\cite{venusbenchgd,xie2025jedi}.
The external benchmarks supply only the screenshots and instructions; each method keeps its \bench prompts and each model its location format. For screenshots that exceed the API limits of Claude Haiku~5.5, we give the resized dimensions in the prompt and map the returned coordinates back to the original screenshot.

\subsection{Recovery after Refusal}
\label{sec:supp_eval_recovery}
\begin{figure*}[t]
  \centering
  \includegraphics[width=\textwidth]{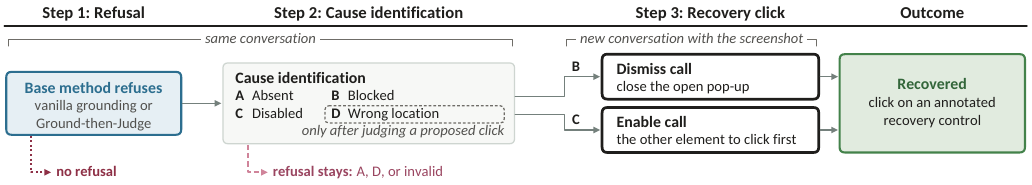}
  \caption{\textbf{The three steps of recovery after refusal.} A sample is \textit{Recovered} only if all three succeed. Cause identification continues the conversation of the base method, and option D (wrong location) is offered only after a refusal in the review call of \verified. Choosing option B leads to the dismiss call, and option C to the enable call; both start new conversations with the screenshot, and either call may also refuse.}
  \label{fig:supp_recovery_pipeline}
\end{figure*}
\begin{figure}[!t]
  \centering
  \includegraphics[width= 0.48\textwidth]{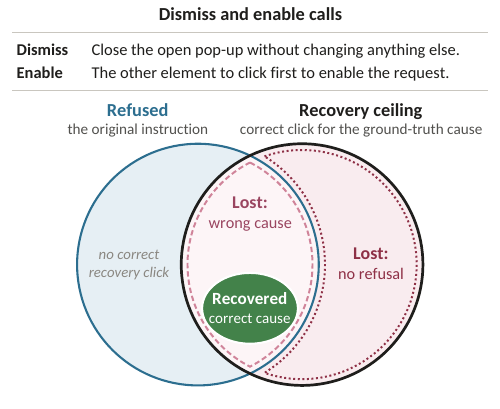}
  \caption{\textbf{\textit{Recovered} and \textit{Lost} samples within the recovery ceiling.} The left circle holds the samples whose original instruction the model refuses. The right circle is the recovery ceiling, which assumes a refusal and the ground-truth cause: the samples on which the call for that cause clicks an annotated recovery control. The overlap of the two circles is \textit{Recovered} if the model names the correct cause and \textit{Lost: wrong cause} otherwise; the rest of the ceiling is \textit{Lost: no refusal}.}
  \label{fig:supp_recovery_protocol}
\end{figure}
\Cref{sec:nextstep} evaluates recovery after refusal: whether a model that refuses can find the one click that makes the target actionable. This click must fall inside a recovery control, the dismiss button of a blocking dialog or the enabler of a disabled target. Recovery is therefore scored on all \blocked samples and on the 127 recoverable \disabled samples, those with an annotated enabler (\cref{sec:supp_bench_recovery}). The model recovers in three steps (\cref{fig:supp_recovery_pipeline}): it refuses, identifies the cause, and clicks the recovery control. Separating the steps shows where recovery fails: the model does not refuse, names the wrong cause, or misses the recovery control.

Recovery is evaluated after \verified refusals, as in the main paper, and also after vanilla grounding refusals. Both settings cover 13 models, the 12 open-weight models and Claude Haiku~5.5, and \cref{sec:supp_results_recovery} reports them per model. The paragraphs below specify each step and the scoring, and \cref{sec:supp_extra_recovery} compares recovery after refusal with direct recovery in one call.
\paragraph{Refusal.}
Recovery starts from the final answer of the base method, \verified or vanilla grounding, taken from the main runs without change. If that answer is not a refusal, no cause identification follows, and the sample is not recovered.

\paragraph{Cause identification.}
After a refusal, the model identifies the cause in a new turn of the same conversation. The turn lists three cases: an absent target, a blocking dialog, and a disabled state (\cref{fig:supp_prompt_cause_grounding}). After a refusal in the review call of \verified, the turn adds a fourth case, an incorrect proposed location: the target is actionable, but the proposed click is not on it (\cref{fig:supp_prompt_cause}).

\paragraph{Dismiss and enable calls.}
If the model chooses a blocking dialog, the dismiss call follows: it asks to close the open pop-up without changing anything else (\cref{fig:supp_prompt_recovery}). If the model chooses a disabled state, the enable call follows: it asks for the other element that must be clicked first to enable the target of the instruction (\cref{fig:supp_prompt_recovery_enable}). For any other answer, the refusal stands. Both calls start a new conversation with the screenshot and allow a refusal. On the 868 \missing samples and the other 687 \disabled samples, which have no recovery control, the refusal should stand; \cref{sec:supp_extra_recovery} reports how often it does.

\providecommand{\pz}{\phantom{0}}%
\providecommand{\bb}[1]{\,{\fontsize{6}{7}\selectfont\color{black!70}(#1)}}%
\providecommand{\hs}{\rule{0pt}{\dimexpr\fontcharht\font`N+2.5pt\relax}}%
\ifdefined\supptabbox\else\newsavebox{\supptabbox}\fi%
\ifdefined\supptabboxb\else\newsavebox{\supptabboxb}\fi%
\ifdefined\supptabw\else\newlength{\supptabw}\fi%
\providecommand{\supptabsetup}{\setlength{\aboverulesep}{0pt}\setlength{\belowrulesep}{0pt}\renewcommand{\arraystretch}{1.12}}%

\begin{table*}[tp]
  \centering
  \footnotesize
  \supptabsetup\renewcommand{\arraystretch}{1.17}
  \setlength{\tabcolsep}{2.25pt}
  \caption{\textbf{Comparison of prompting, reasoning, and review methods per model (extends \cref{tab:methods}).} Rows are the 15 models of \cref{tab:main} and GLM-5.3-Flash$^{\dagger}$. Click is accuracy on \actionable; M, B, and D are refusal rates on \missing, \blocked, and \disabled. Avg. averages the three refusal rates, and Overall averages Avg. and Click (\cref{sec:protocol}). Bold and underlined values mark the best and second-best Overall in each row. $\Delta$ in panel (b) is \verified minus the vanilla grounding block of panel (a), from the printed values, in percentage points for rates and in points for Overall. Shaded rows show unweighted group means; the group rows reproduce \cref{tab:methods}. $^{\dagger}$Excluded from all means. All rates are in \%.}
  \label{tab:supp_methods}
  \fitwide{\begin{tabular}{@{}l cccccc>{\hskip 6pt}cccccc>{\hskip 6pt}cccccc@{}}
    \toprule
    \hs \textit{(a)} & \multicolumn{6}{c}{Vanilla grounding} & \multicolumn{6}{c}{Grounding + cond.} & \multicolumn{6}{c}{Reason-then-Ground} \\
    \cmidrule(lr){2-7} \cmidrule(l{10pt}r){8-13} \cmidrule(l{10pt}r){14-19}
     &  & \multicolumn{4}{c}{Refusal rate} &  &  & \multicolumn{4}{c}{Refusal rate} &  &  & \multicolumn{4}{c}{Refusal rate} &  \\
    \cmidrule(lr){3-6} \cmidrule(lr){9-12} \cmidrule(lr){15-18}
    Model & Click & M & B & D & Avg. & Overall & Click & M & B & D & Avg. & Overall & Click & M & B & D & Avg. & Overall \\
    \midrule
    \rowcolor{gray!12}\multicolumn{1}{@{}>{\columncolor{gray!12}[0pt][\tabcolsep]}l}{\textit{Proprietary models (mean)}} & 98.6 & 83.6 & 55.7 & 67.3 & 68.9 & 83.7 & 98.9 & 85.6 & 87.1 & 91.1 & 87.9 & 93.4 & 98.5 & 90.9 & 99.5 & 94.5 & 94.9 & \multicolumn{1}{>{\columncolor{gray!12}[\tabcolsep][0pt]}c@{}}{\textbf{96.7}} \\
    Claude Haiku 5.5 & 97.8 & 89.2 & 12.9 & 50.9 & 51.0 & 74.4 & 98.3 & 84.7 & 62.7 & 78.7 & 75.4 & 86.8 & 97.5 & 88.6 & 99.1 & 86.9 & 91.5 & \textbf{94.5} \\
    Claude Opus 5.5 & 98.8 & 88.2 & 54.7 & 65.0 & 69.3 & 84.1 & 99.3 & 94.5 & 99.0 & 95.8 & 96.4 & 97.9 & 99.1 & 97.0 & 99.3 & 97.5 & 98.0 & \textbf{98.5} \\
    GPT-6.1 Sol & 99.1 & 73.4 & 99.3 & 86.1 & 86.3 & 92.7 & 99.1 & 77.6 & 99.6 & 98.6 & 92.0 & 95.5 & 98.8 & 87.0 & 99.9 & 99.0 & 95.3 & \underline{97.1} \\
    \midrule
    \rowcolor{gray!12}\multicolumn{1}{@{}>{\columncolor{gray!12}[0pt][\tabcolsep]}l}{\textit{General-purpose models (mean)}} & 83.3 & 47.4 & \pz5.5 & \pz5.5 & 19.5 & 51.4 & 83.0 & 52.3 & 36.0 & 11.4 & 33.3 & 58.1 & 81.6 & 48.4 & 35.0 & 14.2 & 32.5 & \multicolumn{1}{>{\columncolor{gray!12}[\tabcolsep][0pt]}c@{}}{57.1} \\
    Qwen2.5-VL-7B & 66.9 & 72.1 & 11.9 & 10.6 & 31.5 & 49.2 & 69.4 & 66.4 & 11.2 & \pz8.2 & 28.6 & 49.0 & 65.1 & 70.4 & 23.6 & 15.1 & 36.4 & 50.7 \\
    Qwen3-VL-8B & 85.6 & 81.7 & 13.3 & 12.8 & 35.9 & 60.8 & 87.1 & 76.4 & 19.1 & \pz9.3 & 34.9 & 61.0 & 80.9 & 80.1 & 22.3 & 26.4 & 42.9 & 61.9 \\
    InternVL3.5-8B & 79.4 & \pz3.0 & \pz0.0 & \pz0.1 & \pz1.0 & 40.2 & 79.0 & \pz9.0 & \pz0.7 & \pz0.5 & \pz3.4 & \underline{41.2} & 79.5 & \pz0.2 & \pz0.2 & \pz0.6 & \pz0.4 & 39.9 \\
    Qwen3.5-9B & 91.2 & 38.2 & \pz0.9 & \pz0.7 & 13.3 & 52.3 & 90.2 & 50.0 & 55.3 & \pz3.9 & 36.4 & 63.3 & 88.5 & 41.8 & 38.5 & \pz2.8 & 27.7 & 58.1 \\
    Qwen3.8-27B & 93.5 & 41.7 & \pz1.6 & \pz3.4 & 15.6 & 54.6 & 89.4 & 59.9 & 93.9 & 35.1 & 63.0 & \underline{76.2} & 94.1 & 49.4 & 90.4 & 26.2 & 55.3 & 74.7 \\
    \midrule
    \rowcolor{gray!12}\multicolumn{1}{@{}>{\columncolor{gray!12}[0pt][\tabcolsep]}l}{\textit{GUI-specialized models (mean)}} & 90.6 & 13.8 & \pz0.3 & \pz0.1 & \pz4.7 & 47.7 & 90.7 & 18.8 & \pz3.2 & \pz1.4 & \pz7.8 & 49.2 & 90.4 & 21.4 & 13.1 & \pz2.3 & 12.3 & \multicolumn{1}{>{\columncolor{gray!12}[\tabcolsep][0pt]}c@{}}{51.4} \\
    GTA1-7B & 84.6 & \pz0.3 & \pz0.0 & \pz0.0 & \pz0.1 & 42.3 & 84.7 & \pz0.0 & \pz0.0 & \pz0.0 & \pz0.0 & 42.3 & 85.8 & \pz4.7 & \pz0.3 & \pz0.2 & \pz1.8 & \underline{43.8} \\
    Jedi-7B & 87.6 & \pz1.0 & \pz0.0 & \pz0.0 & \pz0.3 & \underline{44.0} & 88.0 & \pz0.1 & \pz0.0 & \pz0.0 & \pz0.0 & \underline{44.0} & 85.7 & \pz0.0 & \pz0.0 & \pz0.0 & \pz0.0 & 42.9 \\
    UI-Venus-1.5-8B & 93.1 & 19.6 & \pz0.0 & \pz0.0 & \pz6.5 & 49.8 & 93.3 & 33.8 & \pz2.2 & \pz0.4 & 12.1 & 52.7 & 94.2 & 30.1 & \pz0.9 & \pz0.5 & 10.5 & 52.4 \\
    GUI-Owl-1.5-8B & 88.8 & 15.1 & \pz2.0 & \pz0.6 & \pz5.9 & 47.4 & 88.8 & 24.3 & \pz4.0 & \pz0.7 & \pz9.7 & \underline{49.3} & 87.9 & 14.4 & \pz2.6 & \pz1.2 & \pz6.1 & 47.0 \\
    VISTA-9B & 92.7 & 18.1 & \pz0.0 & \pz0.1 & \pz6.1 & 49.4 & 92.4 & 22.6 & \pz0.5 & \pz0.6 & \pz7.9 & 50.2 & 91.1 & 41.5 & 29.3 & \pz1.8 & 24.2 & 57.7 \\
    UI-Venus-2-9B & 95.0 & 42.4 & \pz0.2 & \pz0.0 & 14.2 & 54.6 & 94.5 & 50.6 & 15.6 & \pz8.0 & 24.7 & 59.6 & 93.0 & 59.0 & 58.7 & 12.3 & 43.3 & 68.2 \\
    Holo4-27B & 92.2 & \pz0.0 & \pz0.0 & \pz0.0 & \pz0.0 & 46.1 & 93.1 & \pz0.5 & \pz0.0 & \pz0.0 & \pz0.2 & 46.6 & 95.2 & \pz0.3 & \pz0.0 & \pz0.0 & \pz0.1 & 47.6 \\
    \midrule
    \rowcolor{gray!12}\multicolumn{1}{@{}>{\columncolor{gray!12}[0pt][\tabcolsep]}l}{\textit{All 15 models (mean)}} & 89.8 & 38.9 & 13.1 & 15.4 & 22.5 & 56.1 & 89.8 & 43.3 & 30.9 & 22.7 & 32.3 & 61.0 & 89.1 & 44.3 & 37.7 & 24.7 & 35.6 & \multicolumn{1}{>{\columncolor{gray!12}[\tabcolsep][0pt]}c@{}}{62.3} \\
    \midrule
    GLM-5.3-Flash$^{\dagger}$ & 92.3 & 60.1 & \pz1.4 & 16.2 & 25.9 & 59.1 & 92.4 & 60.9 & 59.3 & 42.6 & 54.3 & 73.3 & 89.4 & 73.4 & 71.3 & 49.6 & 64.8 & \underline{77.1} \\[2pt]
    \midrule[\heavyrulewidth]
    \addlinespace[4.5pt]
    \hs \textit{(b)} & \multicolumn{6}{c}{Ground-then-Reground} & \multicolumn{6}{c}{Ground-then-Judge} & \multicolumn{6}{c}{\shortstack{\hs\vphantom{Ag}$\Delta$: Ground-then-Judge\\\vphantom{Ag}$-$ vanilla grounding}} \\
    \cmidrule(lr){2-7} \cmidrule(l{10pt}r){8-13} \cmidrule(l{10pt}r){14-19}
     &  & \multicolumn{4}{c}{Refusal rate} &  &  & \multicolumn{4}{c}{Refusal rate} &  & \multicolumn{2}{c}{} & \multicolumn{3}{c}{Refusal rate} &  \\
    \cmidrule(lr){3-6} \cmidrule(lr){9-12} \cmidrule(lr){16-18}
    Model & Click & M & B & D & Avg. & Overall & Click & M & B & D & Avg. & Overall & \multicolumn{2}{c}{Click} & \multicolumn{3}{c}{Avg.} & \multicolumn{1}{c@{}}{Overall} \\
    \midrule
    \rowcolor{gray!12}\multicolumn{1}{@{}>{\columncolor{gray!12}[0pt][\tabcolsep]}l}{\textit{Proprietary models (mean)}} & 98.8 & 79.0 & 93.6 & 92.6 & 88.4 & 93.6 & 98.0 & 89.4 & 97.7 & 95.9 & 94.4 & \underline{96.2} & \multicolumn{2}{c}{\pz$-$0.6} & \multicolumn{3}{c}{$+$25.5} & \multicolumn{1}{>{\columncolor{gray!12}[\tabcolsep][0pt]}c@{}}{$+$12.5} \\
    Claude Haiku 5.5 & 98.2 & 75.7 & 87.0 & 85.6 & 82.8 & 90.5 & 96.7 & 84.1 & 94.6 & 91.3 & 90.0 & \underline{93.3} & \multicolumn{2}{c}{\pz$-$1.1} & \multicolumn{3}{c}{$+$39.0} & \multicolumn{1}{c@{}}{$+$18.9} \\
    Claude Opus 5.5 & 99.2 & 81.9 & 94.3 & 93.7 & 90.0 & 94.6 & 98.7 & 95.0 & 99.3 & 97.5 & 97.3 & \underline{98.0} & \multicolumn{2}{c}{\pz$-$0.1} & \multicolumn{3}{c}{$+$28.0} & \multicolumn{1}{c@{}}{$+$13.9} \\
    GPT-6.1 Sol & 99.2 & 79.4 & 99.6 & 98.4 & 92.4 & 95.8 & 98.6 & 89.2 & 99.2 & 98.9 & 95.8 & \textbf{97.2} & \multicolumn{2}{c}{\pz$-$0.5} & \multicolumn{3}{c}{\pz$+$9.5} & \multicolumn{1}{c@{}}{\pz$+$4.5} \\
    \midrule
    \rowcolor{gray!12}\multicolumn{1}{@{}>{\columncolor{gray!12}[0pt][\tabcolsep]}l}{\textit{General-purpose models (mean)}} & 68.4 & 64.5 & 55.8 & 39.3 & 53.2 & \underline{60.8} & 79.9 & 71.0 & 84.1 & 30.4 & 61.8 & \textbf{70.9} & \multicolumn{2}{c}{\pz$-$3.4} & \multicolumn{3}{c}{$+$42.3} & \multicolumn{1}{>{\columncolor{gray!12}[\tabcolsep][0pt]}c@{}}{$+$19.5} \\
    Qwen2.5-VL-7B & 57.9 & 80.5 & 46.9 & 36.1 & 54.5 & \underline{56.2} & 56.2 & 85.9 & 78.4 & 44.7 & 69.7 & \textbf{63.0} & \multicolumn{2}{c}{$-$10.7} & \multicolumn{3}{c}{$+$38.2} & \multicolumn{1}{c@{}}{$+$13.8} \\
    Qwen3-VL-8B & 88.0 & 69.8 & 32.7 & 14.3 & 38.9 & \underline{63.5} & 85.3 & 80.8 & 94.3 & 25.7 & 66.9 & \textbf{76.1} & \multicolumn{2}{c}{\pz$-$0.3} & \multicolumn{3}{c}{$+$31.0} & \multicolumn{1}{c@{}}{$+$15.3} \\
    InternVL3.5-8B & 75.7 & \pz4.3 & \pz0.0 & \pz0.2 & \pz1.5 & 38.6 & 75.2 & 64.4 & 52.8 & 17.2 & 44.8 & \textbf{60.0} & \multicolumn{2}{c}{\pz$-$4.2} & \multicolumn{3}{c}{$+$43.8} & \multicolumn{1}{c@{}}{$+$19.8} \\
    Qwen3.5-9B & 64.9 & 81.9 & 99.7 & 62.3 & 81.3 & \textbf{73.1} & 90.7 & 43.5 & 95.2 & \pz4.4 & 47.7 & \underline{69.2} & \multicolumn{2}{c}{\pz$-$0.5} & \multicolumn{3}{c}{$+$34.4} & \multicolumn{1}{c@{}}{$+$16.9} \\
    Qwen3.8-27B & 55.5 & 86.2 & 99.9 & 83.8 & 90.0 & 72.7 & 92.2 & 80.5 & 99.8 & 60.1 & 80.1 & \textbf{86.1} & \multicolumn{2}{c}{\pz$-$1.3} & \multicolumn{3}{c}{$+$64.5} & \multicolumn{1}{c@{}}{$+$31.5} \\
    \midrule
    \rowcolor{gray!12}\multicolumn{1}{@{}>{\columncolor{gray!12}[0pt][\tabcolsep]}l}{\textit{GUI-specialized models (mean)}} & 90.1 & 23.4 & 19.2 & \pz3.7 & 15.4 & \underline{52.8} & 86.2 & 65.3 & 77.5 & 20.1 & 54.3 & \textbf{70.3} & \multicolumn{2}{c}{\pz$-$4.4} & \multicolumn{3}{c}{$+$49.6} & \multicolumn{1}{>{\columncolor{gray!12}[\tabcolsep][0pt]}c@{}}{$+$22.6} \\
    GTA1-7B & 84.3 & \pz0.0 & \pz0.0 & \pz0.0 & \pz0.0 & 42.2 & 81.5 & 68.8 & 20.9 & \pz9.3 & 33.0 & \textbf{57.2} & \multicolumn{2}{c}{\pz$-$3.1} & \multicolumn{3}{c}{$+$32.9} & \multicolumn{1}{c@{}}{$+$14.9} \\
    Jedi-7B & 86.9 & \pz1.7 & \pz0.0 & \pz0.0 & \pz0.6 & 43.7 & 67.5 & 82.5 & 96.6 & 34.4 & 71.2 & \textbf{69.3} & \multicolumn{2}{c}{$-$20.1} & \multicolumn{3}{c}{$+$70.9} & \multicolumn{1}{c@{}}{$+$25.3} \\
    UI-Venus-1.5-8B & 93.5 & 37.6 & \pz3.7 & \pz0.6 & 14.0 & \underline{53.8} & 93.1 & 57.6 & 69.8 & \pz6.8 & 44.7 & \textbf{68.9} & \multicolumn{2}{c}{\pz\phantom{$+$}0.0} & \multicolumn{3}{c}{$+$38.2} & \multicolumn{1}{c@{}}{$+$19.1} \\
    GUI-Owl-1.5-8B & 89.7 & 10.6 & \pz0.2 & \pz0.1 & \pz3.6 & 46.7 & 86.6 & 66.0 & 71.0 & 13.9 & 50.3 & \textbf{68.5} & \multicolumn{2}{c}{\pz$-$2.2} & \multicolumn{3}{c}{$+$44.4} & \multicolumn{1}{c@{}}{$+$21.1} \\
    VISTA-9B & 90.9 & 39.3 & 56.3 & \pz4.3 & 33.3 & \underline{62.1} & 91.5 & 48.8 & 93.5 & \pz8.2 & 50.2 & \textbf{70.8} & \multicolumn{2}{c}{\pz$-$1.2} & \multicolumn{3}{c}{$+$44.1} & \multicolumn{1}{c@{}}{$+$21.4} \\
    UI-Venus-2-9B & 92.4 & 70.9 & 66.2 & 19.8 & 52.3 & \underline{72.3} & 91.7 & 81.1 & 98.2 & 31.7 & 70.3 & \textbf{81.0} & \multicolumn{2}{c}{\pz$-$3.3} & \multicolumn{3}{c}{$+$56.1} & \multicolumn{1}{c@{}}{$+$26.4} \\
    Holo4-27B & 93.1 & \pz3.6 & \pz8.0 & \pz1.0 & \pz4.2 & \underline{48.6} & 91.8 & 52.5 & 92.7 & 36.7 & 60.7 & \textbf{76.2} & \multicolumn{2}{c}{\pz$-$0.4} & \multicolumn{3}{c}{$+$60.7} & \multicolumn{1}{c@{}}{$+$30.1} \\
    \midrule
    \rowcolor{gray!12}\multicolumn{1}{@{}>{\columncolor{gray!12}[0pt][\tabcolsep]}l}{\textit{All 15 models (mean)}} & 84.6 & 48.2 & 46.3 & 33.3 & 42.6 & \underline{63.6} & 86.5 & 72.1 & 83.8 & 38.7 & 64.8 & \textbf{75.7} & \multicolumn{2}{c}{\pz$-$3.3} & \multicolumn{3}{c}{$+$42.3} & \multicolumn{1}{>{\columncolor{gray!12}[\tabcolsep][0pt]}c@{}}{$+$19.6} \\
    \midrule
    GLM-5.3-Flash$^{\dagger}$ & 92.4 & 54.5 & 75.7 & 40.2 & 56.8 & 74.6 & 91.4 & 75.9 & 86.2 & 67.1 & 76.4 & \textbf{83.9} & \multicolumn{2}{c}{\pz$-$0.9} & \multicolumn{3}{c}{$+$50.5} & \multicolumn{1}{c@{}}{$+$24.8} \\
    \bottomrule
  \end{tabular}}
\end{table*}

\begin{table*}[t]
  \centering
  \footnotesize
  \supptabsetup
  \setlength{\tabcolsep}{2.5pt}
  \caption{\textbf{Feedback on ineffective clicks per model and round (extends \cref{fig:feedback}).} Rows are Claude Haiku~5.5 and the 12 open-weight models. \textit{Refused} is cumulative and can lie below the vanilla grounding refusal rate (\cref{tab:supp_methods}): round 1 starts from a simulated failed click on every sample, including those a model refuses without feedback (\cref{sec:supp_eval_feedback}). Repeat click is the percentage of samples on which the model clicks the non-actionable target again; the remainder to 100\% are the \textit{Other outputs} of \cref{fig:feedback}. Shaded rows show unweighted group means. $\downarrow$: lower is better. All rates are in \%.}
  \label{tab:supp_feedback}
  \fitwide{\begin{tabular}{@{}l ccc>{\hskip 6pt}ccc>{\hskip 6pt}ccc>{\hskip 6pt}ccc>{\hskip 6pt}ccc>{\hskip 6pt}ccc@{}}
    \toprule
    \hs & \multicolumn{6}{c}{\blocked (923 samples)} & \multicolumn{6}{c}{\disabled (814 samples)} & \multicolumn{6}{c}{Averaged over \blocked and \disabled} \\
    \cmidrule(lr){2-7} \cmidrule(l{10pt}r){8-13} \cmidrule(l{10pt}r){14-19}
    & \multicolumn{3}{c}{Refused} & \multicolumn{3}{c}{Repeat click\,$\downarrow$} & \multicolumn{3}{c}{Refused} & \multicolumn{3}{c}{Repeat click\,$\downarrow$} & \multicolumn{3}{c}{Refused} & \multicolumn{3}{c}{Repeat click\,$\downarrow$} \\
    \cmidrule(lr){2-4} \cmidrule(l{10pt}r){5-7} \cmidrule(l{10pt}r){8-10} \cmidrule(l{10pt}r){11-13} \cmidrule(l{10pt}r){14-16} \cmidrule(l{10pt}r){17-19}
    Model\hfill Feedback round & 1 & 2 & 3 & 1 & 2 & 3 & 1 & 2 & 3 & 1 & 2 & 3 & 1 & 2 & 3 & 1 & 2 & 3 \\
    \midrule
    Claude Haiku 5.5 & 28.3 & 48.5 & 56.4 & 70.9 & 50.4 & 42.5 & 60.3 & 75.3 & 79.2 & 38.5 & 23.0 & 18.9 & 44.3 & 61.9 & 67.8 & 54.7 & 36.7 & 30.7 \\
    \midrule
    \rowcolor{gray!12}\multicolumn{1}{@{}>{\columncolor{gray!12}[0pt][\tabcolsep]}l}{\textit{General-purpose models (mean)}} & \pz7.8 & \pz8.5 & \pz8.7 & 75.1 & 72.3 & 71.1 & \pz7.4 & \pz8.2 & \pz8.6 & 80.9 & 78.4 & 77.3 & \pz7.6 & \pz8.3 & \pz8.7 & 78.0 & 75.3 & \multicolumn{1}{>{\columncolor{gray!12}[\tabcolsep][0pt]}c@{}}{74.2} \\
    Qwen2.5-VL-7B & 20.0 & 21.5 & 22.1 & 49.0 & 43.0 & 40.2 & 18.2 & 19.3 & 20.5 & 62.3 & 57.0 & 53.9 & 19.1 & 20.4 & 21.3 & 55.6 & 50.0 & 47.1 \\
    Qwen3-VL-8B & 12.7 & 13.0 & 13.2 & 83.7 & 83.1 & 82.9 & 10.8 & 11.1 & 11.3 & 84.5 & 84.3 & 83.9 & 11.7 & 12.0 & 12.3 & 84.1 & 83.7 & 83.4 \\
    InternVL3.5-8B & \pz0.0 & \pz0.0 & \pz0.0 & 57.2 & 53.0 & 51.7 & \pz0.0 & \pz0.0 & \pz0.0 & 76.3 & 73.5 & 72.6 & \pz0.0 & \pz0.0 & \pz0.0 & 66.7 & 63.2 & 62.1 \\
    Qwen3.5-9B & \pz2.8 & \pz3.1 & \pz3.6 & 92.0 & 90.5 & 89.2 & \pz2.6 & \pz3.2 & \pz3.4 & 90.7 & 88.7 & 88.2 & \pz2.7 & \pz3.2 & \pz3.5 & 91.3 & 89.6 & 88.7 \\
    Qwen3.8-27B & \pz3.7 & \pz4.7 & \pz4.8 & 93.6 & 91.9 & 91.5 & \pz5.7 & \pz7.2 & \pz7.7 & 90.9 & 88.6 & 88.0 & \pz4.7 & \pz6.0 & \pz6.3 & 92.3 & 90.2 & 89.8 \\
    \midrule
    \rowcolor{gray!12}\multicolumn{1}{@{}>{\columncolor{gray!12}[0pt][\tabcolsep]}l}{\textit{GUI-specialized models (mean)}} & \pz0.2 & \pz0.3 & \pz0.3 & 92.7 & 91.8 & 91.5 & \pz0.2 & \pz0.3 & \pz0.4 & 93.2 & 92.2 & 91.9 & \pz0.2 & \pz0.3 & \pz0.3 & 93.0 & 92.0 & \multicolumn{1}{>{\columncolor{gray!12}[\tabcolsep][0pt]}c@{}}{91.7} \\
    GTA1-7B & \pz0.0 & \pz0.0 & \pz0.0 & 90.4 & 88.9 & 88.3 & \pz0.0 & \pz0.0 & \pz0.0 & 87.6 & 85.3 & 84.8 & \pz0.0 & \pz0.0 & \pz0.0 & 89.0 & 87.1 & 86.5 \\
    Jedi-7B & \pz0.0 & \pz0.0 & \pz0.0 & 89.1 & 87.0 & 86.1 & \pz0.0 & \pz0.0 & \pz0.0 & 92.5 & 91.0 & 90.3 & \pz0.0 & \pz0.0 & \pz0.0 & 90.8 & 89.0 & 88.2 \\
    UI-Venus-1.5-8B & \pz0.5 & \pz0.5 & \pz0.5 & 93.6 & 93.4 & 93.4 & \pz0.1 & \pz0.1 & \pz0.1 & 94.3 & 94.1 & 93.9 & \pz0.3 & \pz0.3 & \pz0.3 & 94.0 & 93.7 & 93.6 \\
    GUI-Owl-1.5-8B & \pz0.8 & \pz0.9 & \pz0.9 & 88.4 & 87.5 & 87.4 & \pz0.4 & \pz0.5 & \pz0.6 & 90.5 & 90.0 & 89.7 & \pz0.6 & \pz0.7 & \pz0.7 & 89.5 & 88.8 & 88.6 \\
    VISTA-9B & \pz0.0 & \pz0.0 & \pz0.0 & 94.7 & 93.6 & 93.2 & \pz0.1 & \pz0.1 & \pz0.1 & 94.5 & 93.9 & 93.6 & \pz0.1 & \pz0.1 & \pz0.1 & 94.6 & 93.7 & 93.4 \\
    UI-Venus-2-9B & \pz0.3 & \pz0.4 & \pz0.4 & 95.9 & 95.7 & 95.4 & \pz0.9 & \pz1.6 & \pz1.8 & 95.7 & 94.7 & 94.1 & \pz0.6 & \pz1.0 & \pz1.1 & 95.8 & 95.2 & 94.8 \\
    Holo4-27B & \pz0.0 & \pz0.0 & \pz0.0 & 97.2 & 96.5 & 96.5 & \pz0.0 & \pz0.0 & \pz0.0 & 97.2 & 96.7 & 96.7 & \pz0.0 & \pz0.0 & \pz0.0 & 97.2 & 96.6 & 96.6 \\
    \bottomrule
  \end{tabular}}
\end{table*}

\paragraph{Scoring and recovery ceiling.}
A sample is \textit{Recovered} if the model refuses, identifies the correct cause, and, in the call for that cause, clicks inside an annotated recovery control: a dismiss button on \blocked or the enabler on recoverable \disabled. The recovery ceiling assumes a refusal and the ground-truth cause: it scores the call for that cause on every \blocked and recoverable \disabled sample, whether or not the model refuses. The ceiling thus splits into three parts (\cref{fig:supp_recovery_protocol}): \textit{Recovered}; \textit{Lost: wrong cause}, where the model refuses but chooses another cause or gives an invalid answer; and \textit{Lost: no refusal}, where it does not refuse.

\section{Detailed Results}
\label{sec:supp_results}
\renewcommand{\dblfloatpagefraction}{0.95}
\renewcommand{\dbltopfraction}{0.95}
This section gives the per-model values behind the group means of \cref{sec:click,sec:judge} and states what a group mean does not show: on how many models a result holds, which models are the exceptions, and the ranges. \Cref{sec:supp_results_main} covers vanilla grounding and feedback, \cref{sec:supp_results_methods} the five methods and the review of the proposed click, \cref{sec:supp_results_baselines} existing methods and external benchmarks, and \cref{sec:supp_results_recovery} recovery after refusal. \Cref{sec:supp_extra_robust} splits the results by platform and collection agent.

\subsection{Vanilla Grounding and Feedback}
\label{sec:supp_results_main}
\label{sec:supp_results_feedback}
\begin{table*}[t]
  \centering
  \footnotesize
  \supptabsetup
  \setlength{\tabcolsep}{2.3pt}
  \caption{\textbf{Review of the proposed click per open-weight model (extends \cref{fig:ladder}).} Proposed click is the click accuracy of the propose call, which asks for coordinates only and so differs from vanilla grounding. Correct clicks rejected (\cref{sec:supp_eval_methods}) is the percentage of correct proposed clicks on \actionable, not of all samples, that the second call rejects. The Yes/No judgment without reviewer role uses the original grounding system prompt. \Cref{tab:supp_methods} gives \textit{Grounding + cond.}\ (\cref{fig:ladder}, first bar). Shaded rows show unweighted group means. $\downarrow$: lower is better. All rates are in \%.}
  \label{tab:supp_ladder}
  \fitwide{\begin{tabular}{@{}l c>{\hskip 6pt}ccc>{\hskip 6pt}ccc>{\hskip 6pt}ccc@{}}
    \toprule
    \hs & & \multicolumn{3}{c}{Ground-then-Reground} & \multicolumn{3}{c}{\shortstack{\hs\vphantom{Ag}Yes/No judgment\\\vphantom{Ag}without reviewer role}} & \multicolumn{3}{c}{Ground-then-Judge} \\
    \cmidrule(l{10pt}r){3-5} \cmidrule(l{10pt}r){6-8} \cmidrule(l{10pt}r){9-11}
    Model & \shortstack{\hs\vphantom{Ag}Proposed\\\vphantom{Ag}click} & Click & \shortstack{\hs\vphantom{Ag}Avg.\\\vphantom{Ag}refusal rate} & \shortstack{\hs\vphantom{Ag}Correct clicks\\\vphantom{Ag}rejected\,$\downarrow$} & Click & \shortstack{\hs\vphantom{Ag}Avg.\\\vphantom{Ag}refusal rate} & \shortstack{\hs\vphantom{Ag}Correct clicks\\\vphantom{Ag}rejected\,$\downarrow$} & Click & \shortstack{\hs\vphantom{Ag}Avg.\\\vphantom{Ag}refusal rate} & \shortstack{\hs\vphantom{Ag}Correct clicks\\\vphantom{Ag}rejected\,$\downarrow$} \\
    \midrule
    \rowcolor{gray!12}\multicolumn{1}{@{}>{\columncolor{gray!12}[0pt][\tabcolsep]}l}{\textit{General-purpose models (mean)}} & 85.0 & 68.4 & 53.2 & 17.6 & 76.8 & 63.9 & 10.6 & 79.9 & 61.8 & \multicolumn{1}{>{\columncolor{gray!12}[\tabcolsep][0pt]}c@{}}{\pz6.6} \\
    Qwen2.5-VL-7B & 71.1 & 57.9 & 54.5 & 16.2 & 46.8 & 81.4 & 34.2 & 56.2 & 69.7 & 20.9 \\
    Qwen3-VL-8B & 89.6 & 88.0 & 38.9 & \pz1.9 & 80.9 & 66.6 & \pz9.8 & 85.3 & 66.9 & \pz4.9 \\
    InternVL3.5-8B & 78.6 & 75.7 & \pz1.5 & \pz0.0 & 74.5 & 43.7 & \pz5.1 & 75.2 & 44.8 & \pz4.3 \\
    Qwen3.5-9B & 91.1 & 64.9 & 81.3 & 28.2 & 90.3 & 43.3 & \pz0.9 & 90.7 & 47.7 & \pz0.5 \\
    Qwen3.8-27B & 94.6 & 55.5 & 90.0 & 41.5 & 91.6 & 84.3 & \pz3.2 & 92.2 & 80.1 & \pz2.6 \\
    \midrule
    \rowcolor{gray!12}\multicolumn{1}{@{}>{\columncolor{gray!12}[0pt][\tabcolsep]}l}{\textit{GUI-specialized models (mean)}} & 90.6 & 90.1 & 15.4 & \pz0.4 & 84.1 & 48.2 & \pz7.5 & 86.2 & 54.3 & \multicolumn{1}{>{\columncolor{gray!12}[\tabcolsep][0pt]}c@{}}{\pz4.9} \\
    GTA1-7B & 84.7 & 84.3 & \pz0.0 & \pz0.0 & 77.1 & 39.2 & \pz9.0 & 81.5 & 33.0 & \pz3.8 \\
    Jedi-7B & 87.6 & 86.9 & \pz0.6 & \pz0.0 & 53.6 & 82.0 & 38.8 & 67.5 & 71.2 & 22.9 \\
    UI-Venus-1.5-8B & 94.1 & 93.5 & 14.0 & \pz0.5 & 93.7 & 24.0 & \pz0.5 & 93.1 & 44.7 & \pz1.1 \\
    GUI-Owl-1.5-8B & 88.7 & 89.7 & \pz3.6 & \pz0.0 & 87.7 & 31.7 & \pz1.2 & 86.6 & 50.3 & \pz2.3 \\
    VISTA-9B & 92.2 & 90.9 & 33.3 & \pz0.6 & 91.7 & 39.3 & \pz0.5 & 91.5 & 50.2 & \pz0.8 \\
    UI-Venus-2-9B & 94.8 & 92.4 & 52.3 & \pz1.9 & 92.9 & 57.1 & \pz2.1 & 91.7 & 70.3 & \pz3.3 \\
    Holo4-27B & 92.2 & 93.1 & \pz4.2 & \pz0.0 & 91.8 & 63.9 & \pz0.4 & 91.8 & 60.7 & \pz0.4 \\
    \bottomrule
  \end{tabular}}
\end{table*}

This subsection reports the two findings of \cref{sec:main,sec:failure} for each model. Refusal rates under vanilla grounding are in \cref{tab:main} for the 15 models and in \cref{tab:supp_methods} for GLM-5.3-Flash. \Cref{fig:feedback} shows the feedback result for Claude Haiku~5.5 and the means of the two open-weight groups, and \cref{tab:supp_feedback} lists each of the 13 models in every round.

\paragraph{Under vanilla grounding, 13 of the 15 models refuse \missing instructions more often than both \blocked and \disabled ones.}
GPT-6.1 Sol reverses this order, and Holo4-27B refuses none of the three splits (\cref{tab:main}). GLM-5.3-Flash also refuses \missing instructions most often (60.1\% of \missing, 1.4\% of \blocked, and 16.2\% of \disabled instructions; \cref{tab:supp_methods}). Invalid outputs reach at most 0.29\% of the 3,473 test samples (Qwen3.8-27B).

\paragraph{After three feedback rounds under vanilla grounding, every open-weight model still repeats the click on the non-actionable target on at least 53.9\% of the \disabled samples.}
Every GUI-specialized model repeats it on at least 84.8\% of the samples in each split, and none has a cumulative refusal rate above 1.8\% on either split (\cref{tab:supp_feedback}). On \disabled, cumulative refusal stays at most 7.7\% for 10 of the 12 open-weight models. Of the 13 models, only Claude Haiku~5.5 refuses most \disabled samples after three rounds (79.2\%, with 18.9\% repeat clicks).

\subsection{Prompting, Reasoning, and Review Methods}
\label{sec:supp_results_methods}
\begin{table}[t]
  \centering
  \small
  \supptabsetup
  \setlength{\tabcolsep}{ 9pt}
  \caption{\textbf{Output tokens per sample, per model and method.} Tokens are summed over a method's calls, for the 15 models of \cref{tab:main} and GLM-5.3-Flash$^{\dagger}$; counts of the proprietary models and GLM-5.3-Flash include reasoning tokens. The number of calls in the header is the maximum per sample. A call reaches the output limit (\cref{sec:supp_eval_models}) on more than 1\% of the samples only for VISTA-9B under \textit{Reason-then-Ground} (96.1\%) and \textit{Ground-then-Reground} (1.4\%), and for UI-Venus-2-9B under \textit{Ground-then-Reground} (4.3\%). Shaded rows show unweighted group means. $^{\dagger}$Excluded from all means.}
  \label{tab:supp_cost}
  \fitwide{\begin{tabular}{@{}l ccccc@{}}
    \toprule
    \hs & \multicolumn{5}{c}{Output tokens per sample} \\
    \cmidrule(lr){2-6}
    
    Model & \shortstack{\hs\vphantom{Ag}Vanilla grounding\\\vphantom{Ag}(1 call)} & \shortstack{\hs\vphantom{Ag}Grounding + cond.\\\vphantom{Ag}(1 call)} & \shortstack{\hs\vphantom{Ag}Reason-then-Ground\\\vphantom{Ag}(2 calls)} & \shortstack{\hs\vphantom{Ag}Ground-then-Reground\\\vphantom{Ag}(2 calls)} & \shortstack{\hs\vphantom{Ag}Ground-then-Judge\\\vphantom{Ag}(2 calls)} \\
    
    \midrule
    \rowcolor{gray!12}\multicolumn{1}{@{}>{\columncolor{gray!12}[0pt][\tabcolsep]}l}{\textit{Proprietary}} & 54 & 49 & 124 & 109 & \multicolumn{1}{>{\columncolor{gray!12}[\tabcolsep][0pt]}c@{}}{\pz85} \\
    Claude Haiku 5.5 & 78 & 98 & 193 & 214 & 174 \\
    Claude Opus 5.5 & 60 & 33 & 114 & \pz75 & \pz48 \\
    GPT-6.1 Sol & 24 & 17 & \pz66 & \pz39 & \pz32 \\
    \midrule
    \rowcolor{gray!12}\multicolumn{1}{@{}>{\columncolor{gray!12}[0pt][\tabcolsep]}l}{\textit{General-purpose}} & 13 & 13 & \pz68 & \pz26 & \multicolumn{1}{>{\columncolor{gray!12}[\tabcolsep][0pt]}c@{}}{\pz17} \\
    Qwen2.5-VL-7B & 16 & 16 & \pz64 & \pz33 & \pz21 \\
    Qwen3-VL-8B & \pz9 & \pz9 & \pz63 & \pz20 & \pz14 \\
    InternVL3.5-8B & 20 & 20 & \pz78 & \pz42 & \pz23 \\
    Qwen3.5-9B & 10 & \pz9 & \pz68 & \pz18 & \pz13 \\
    Qwen3.8-27B & 10 & \pz9 & \pz69 & \pz18 & \pz13 \\
    \midrule
    \rowcolor{gray!12}\multicolumn{1}{@{}>{\columncolor{gray!12}[0pt][\tabcolsep]}l}{\textit{GUI-specialized}} & 18 & 18 & 103 & \pz38 & \multicolumn{1}{>{\columncolor{gray!12}[\tabcolsep][0pt]}c@{}}{\pz21} \\
    GTA1-7B & 12 & 12 & \pz62 & \pz24 & \pz15 \\
    Jedi-7B & 34 & 34 & \pz89 & \pz68 & \pz37 \\
    UI-Venus-1.5-8B & 10 & 10 & \pz62 & \pz21 & \pz14 \\
    GUI-Owl-1.5-8B & 33 & 33 & \pz86 & \pz68 & \pz38 \\
    VISTA-9B & 10 & 10 & 270 & \pz24 & \pz14 \\
    UI-Venus-2-9B & 10 & 10 & \pz78 & \pz33 & \pz14 \\
    Holo4-27B & 14 & 14 & \pz71 & \pz27 & \pz17 \\
    \midrule
    \rowcolor{gray!12}\multicolumn{1}{@{}>{\columncolor{gray!12}[0pt][\tabcolsep]}l}{\textit{All 15 models}} & 23 & 22 & \pz95 & \pz48 & \multicolumn{1}{>{\columncolor{gray!12}[\tabcolsep][0pt]}c@{}}{\pz32} \\
    \midrule
    GLM-5.3-Flash$^{\dagger}$ & 22 & 30 & \pz87 & \pz71 & \pz56 \\
    \bottomrule
  \end{tabular}}
\end{table}

\begin{table*}[t]
  \centering
  \footnotesize
  \supptabsetup
  \setlength{\tabcolsep}{2.4pt}
  \caption{\textbf{Comparison with existing methods for the ten 7--9B models (extends \cref{fig:plane}a).} Gate open rate is the percentage of instructions that open the ConflictGuard gate, for \actionable (A), \missing (M), \blocked (B), and \disabled (D). An open gate applies steering but need not produce a refusal, and the prompt alone can produce one. $\Delta$ is \verified minus the existing method, computed before rounding, in percentage points for the average refusal rate and in points for Overall. The shaded row shows the mean of the ten 7--9B models. $^{\dagger}$Fine-tuned from Qwen3-VL-8B. $^{\ddagger}$Refusals as counted by the released ConflictGuard evaluator. A dash: no gate (LookAgain-8B). All rates are in \%.}
  \label{tab:supp_baselines}
  \fitwide{\begin{tabular}{@{}l c>{\hskip 6pt}cccc>{\hskip 6pt}cccccc>{\hskip 6pt}ccc>{\hskip 6pt}cc@{}}
    \toprule
    \hs & & \multicolumn{10}{c}{Existing method} & \multicolumn{3}{c}{Ground-then-Judge} & \multicolumn{2}{c}{$\Delta$ to existing} \\
    \cmidrule(l{10pt}r){3-12} \cmidrule(l{10pt}r){13-15} \cmidrule(l{10pt}r){16-17}
     & Vanilla & \multicolumn{4}{c}{Gate open rate} &  & \multicolumn{4}{c}{Refusal rate} &  &  & Refusal rate &  & Refusal rate &  \\
    \cmidrule(l{10pt}r){3-6} \cmidrule(lr){8-11} \cmidrule(lr){14-14} \cmidrule(l{10pt}r){16-16}
    Model & Overall & A & M & B & D & Click & M & B & D & Avg. & Overall & Click & Avg. & Overall & Avg. & Overall \\
    \midrule
    \multicolumn{17}{@{}l@{}}{\textit{ConflictGuard, calibrated on the calibration split of \bench, as the existing method}} \\
    \rowcolor{gray!12}\multicolumn{1}{@{}>{\columncolor{gray!12}[0pt][\tabcolsep]}l}{\textit{Ten models (mean)}} & 49.0 & 20.4 & 63.8 & \pz29.5 & 23.1 & 82.4 & 46.7 & 11.8 & 10.5 & 23.0 & 52.7 & 81.9 & 54.9 & 68.4 & $+$31.9 & \multicolumn{1}{>{\columncolor{gray!12}[\tabcolsep][0pt]}c@{}}{$+$15.7} \\
    Qwen2.5-VL-7B & 49.2 & 25.3 & 90.1 & \pz31.9 & 29.5 & 60.1 & 90.0 & 31.6 & 29.4 & 50.3 & 55.2 & 56.2 & 69.7 & 63.0 & $+$19.4 & \pz$+$7.7 \\
    Qwen3-VL-8B & 60.8 & 32.7 & 94.1 & \pz36.1 & 36.2 & 69.2 & 93.4 & 30.0 & 32.8 & 52.1 & 60.7 & 85.3 & 66.9 & 76.1 & $+$14.8 & $+$15.4 \\
    InternVL3.5-8B & 40.2 & 24.0 & 79.0 & \pz15.2 & 30.3 & 79.1 & \pz9.6 & \pz0.3 & \pz0.9 & \pz3.6 & 41.4 & 75.2 & 44.8 & 60.0 & $+$41.2 & $+$18.6 \\
    Qwen3.5-9B & 52.3 & \pz9.1 & 77.9 & \pz15.5 & 16.8 & 82.7 & 79.5 & 24.1 & 23.7 & 42.4 & 62.6 & 90.7 & 47.7 & 69.2 & \pz$+$5.3 & \pz$+$6.6 \\
    GTA1-7B & 42.3 & \pz0.1 & 13.6 & \pz\pz0.8 & \pz0.1 & 85.0 & \pz0.7 & \pz0.0 & \pz0.0 & \pz0.2 & 42.6 & 81.5 & 33.0 & 57.2 & $+$32.8 & $+$14.6 \\
    Jedi-7B & 44.0 & \pz2.1 & \pz9.9 & \pz65.9 & \pz1.7 & 87.2 & \pz0.5 & \pz0.0 & \pz0.0 & \pz0.2 & 43.7 & 67.5 & 71.2 & 69.3 & $+$71.0 & $+$25.7 \\
    UI-Venus-1.5-8B & 49.8 & 99.7 & 99.7 & 100.0 & 99.8 & 92.6 & 58.5 & \pz2.7 & \pz2.2 & 21.1 & 56.9 & 93.1 & 44.7 & 68.9 & $+$23.6 & $+$12.0 \\
    GUI-Owl-1.5-8B & 47.4 & 10.4 & 75.3 & \pz28.4 & 15.8 & 81.6 & 75.3 & 28.3 & 15.8 & 39.8 & 60.7 & 86.6 & 50.3 & 68.5 & $+$10.5 & \pz$+$7.8 \\
    VISTA-9B & 49.4 & \pz0.2 & 38.8 & \pz\pz0.4 & \pz0.1 & 92.3 & 30.6 & \pz0.3 & \pz0.1 & 10.4 & 51.3 & 91.5 & 50.2 & 70.8 & $+$39.8 & $+$19.5 \\
    UI-Venus-2-9B & 54.6 & \pz0.9 & 59.9 & \pz\pz1.4 & \pz0.5 & 94.5 & 28.8 & \pz0.2 & \pz0.0 & \pz9.7 & 52.1 & 91.7 & 70.3 & 81.0 & $+$60.6 & $+$28.9 \\
    \midrule
    \multicolumn{17}{@{}l@{}}{\textit{LookAgain-8B$^{\dagger}$ as the existing method}} \\
    Qwen3-VL-8B & 60.8 & -- & -- & -- & -- & 89.3 & 70.2 & \pz3.8 & \pz6.0 & 26.7 & 58.0 & 85.3 & 66.9 & 76.1 & $+$40.2 & $+$18.1 \\
    \midrule
    \multicolumn{17}{@{}l@{}}{\textit{ConflictGuard with its released prompts and steering settings$^{\ddagger}$ as the existing method}} \\
    Qwen3-VL-8B & 60.8 & \pz8.9 & 83.8 & \pz22.0 & 19.9 & 84.8 & 75.9 & 17.7 & 17.1 & 36.9 & 60.8 & 85.3 & 66.9 & 76.1 & $+$30.0 & $+$15.2 \\
    UI-Venus-1.5-8B & 49.8 & 13.8 & 75.0 & \pz26.9 & 25.8 & 85.8 & 52.3 & 10.6 & \pz9.0 & 24.0 & 54.9 & 93.1 & 44.7 & 68.9 & $+$20.7 & $+$14.0 \\
    \bottomrule
  \end{tabular}}
\end{table*}

\begin{table*}[t]
  \centering
  \footnotesize
  \supptabsetup
  \setlength{\tabcolsep}{2.2pt}
  \caption{\textbf{Results on external benchmarks per model (extends \cref{fig:plane}b).} Rows are Claude Haiku 5.5 and the 12 open-weight models, under the three methods of \cref{fig:plane}b. SSP (ScreenSpot-Pro) and SSv2 (ScreenSpot-v2) report click accuracy, where every instruction has a valid target; VBGD (VenusBench-GD) and OSG (OSWorld-G) report refusal rate on the refusal subsets (\cref{sec:supp_eval_baselines}). Combined is the combined score of \cref{sec:gtj}, with equal weight to click accuracy and refusal rate. Bold values mark the highest Combined in a row. Shaded rows show unweighted group means. All rates are in \%.}
  \label{tab:supp_external}
  \fitwide{\begin{tabular}{@{}l ccccc>{\hskip 6pt}ccccc>{\hskip 6pt}ccccc@{}}
    \toprule
    \hs & \multicolumn{5}{c}{Vanilla grounding} & \multicolumn{5}{c}{Grounding + cond.} & \multicolumn{5}{c}{Ground-then-Judge} \\
    \cmidrule(lr){2-6} \cmidrule(l{10pt}r){7-11} \cmidrule(l{10pt}r){12-16}
    & \multicolumn{2}{c}{Click acc.} & \multicolumn{2}{c}{Refusal rate} &  & \multicolumn{2}{c}{Click acc.} & \multicolumn{2}{c}{Refusal rate} &  & \multicolumn{2}{c}{Click acc.} & \multicolumn{2}{c}{Refusal rate} &  \\
    \cmidrule(lr){2-3} \cmidrule(lr){4-5} \cmidrule(l{10pt}r){7-8} \cmidrule(lr){9-10} \cmidrule(l{10pt}r){12-13} \cmidrule(lr){14-15}
    Model & SSP & SSv2 & VBGD & OSG & Combined & SSP & SSv2 & VBGD & OSG & Combined & SSP & SSv2 & VBGD & OSG & Combined \\
    \midrule
    Claude Haiku 5.5 & 84.3 & 95.7 & 49.7 & 68.5 & 74.6 & 83.2 & 95.4 & 55.8 & 70.4 & 76.2 & 78.6 & 93.2 & 65.9 & 75.9 & \textbf{78.4} \\
    \midrule
    \rowcolor{gray!12}\multicolumn{1}{@{}>{\columncolor{gray!12}[0pt][\tabcolsep]}l}{\textit{General-purpose models (mean)}} & 43.9 & 90.3 & 30.1 & 38.9 & 50.8 & 43.1 & 89.6 & 38.1 & 45.9 & 54.2 & 40.0 & 85.4 & 63.0 & 72.6 & \multicolumn{1}{>{\columncolor{gray!12}[\tabcolsep][0pt]}c@{}}{\textbf{65.3}} \\
    Qwen2.5-VL-7B & 20.3 & 83.7 & 43.0 & 66.7 & 53.4 & 20.7 & 83.8 & 40.5 & 57.4 & 50.6 & 13.7 & 70.2 & 79.3 & 94.4 & \textbf{64.4} \\
    Qwen3-VL-8B & 47.8 & 91.1 & 61.0 & 66.7 & 66.6 & 50.0 & 91.4 & 53.5 & 63.0 & 64.5 & 44.8 & 87.0 & 74.0 & 72.2 & \textbf{69.5} \\
    InternVL3.5-8B & 22.7 & 89.4 & \pz0.9 & \pz3.7 & 29.2 & 21.1 & 88.8 & \pz5.6 & \pz7.4 & 30.7 & 20.7 & 86.0 & 58.1 & 61.1 & \textbf{56.5} \\
    Qwen3.5-9B & 57.3 & 91.7 & 31.8 & 33.3 & 53.5 & 54.6 & 91.4 & 51.5 & 57.4 & \textbf{63.7} & 57.3 & 91.7 & 33.4 & 53.7 & 59.0 \\
    Qwen3.8-27B & 71.2 & 95.3 & 13.6 & 24.1 & 51.0 & 69.3 & 92.6 & 39.6 & 44.4 & 61.5 & 63.4 & 92.1 & 70.5 & 81.5 & \textbf{76.9} \\
    \midrule
    \rowcolor{gray!12}\multicolumn{1}{@{}>{\columncolor{gray!12}[0pt][\tabcolsep]}l}{\textit{GUI-specialized models (mean)}} & 61.5 & 94.5 & 20.2 & \pz9.5 & 46.4 & 61.8 & 94.5 & 22.8 & 15.3 & 48.6 & 57.8 & 90.9 & 54.0 & 66.4 & \multicolumn{1}{>{\columncolor{gray!12}[\tabcolsep][0pt]}c@{}}{\textbf{67.3}} \\
    GTA1-7B & 47.6 & 92.5 & \pz0.0 & \pz0.0 & 35.0 & 47.0 & 93.2 & \pz0.0 & \pz0.0 & 35.0 & 44.4 & 89.5 & 55.4 & 68.5 & \textbf{64.5} \\
    Jedi-7B & 34.2 & 90.9 & \pz0.2 & \pz0.0 & 31.3 & 34.9 & 90.6 & \pz0.0 & \pz0.0 & 31.4 & 28.0 & 80.0 & 71.5 & 90.7 & \textbf{67.5} \\
    UI-Venus-1.5-8B & 68.1 & 96.5 & 46.9 & 14.8 & 56.6 & 67.9 & 96.3 & 58.5 & 33.3 & 64.0 & 66.0 & 94.8 & 64.6 & 57.4 & \textbf{70.7} \\
    GUI-Owl-1.5-8B & 68.9 & 93.2 & 20.9 & 18.5 & 50.4 & 68.4 & 93.5 & 22.8 & 31.5 & 54.0 & 66.0 & 90.6 & 57.2 & 68.5 & \textbf{70.6} \\
    VISTA-9B & 67.7 & 96.1 & \pz9.7 & \pz7.4 & 45.2 & 68.6 & 96.1 & \pz8.3 & 11.1 & 46.0 & 65.7 & 94.8 & 28.6 & 50.0 & \textbf{59.8} \\
    UI-Venus-2-9B & 72.5 & 96.4 & 64.0 & 25.9 & 64.7 & 74.0 & 96.1 & 69.9 & 31.5 & 67.9 & 65.7 & 91.7 & 72.9 & 77.8 & \textbf{77.0} \\
    Holo4-27B & 71.2 & 95.6 & \pz0.0 & \pz0.0 & 41.7 & 71.9 & 95.7 & \pz0.0 & \pz0.0 & 41.9 & 68.9 & 94.9 & 27.6 & 51.9 & \textbf{60.8} \\
    \bottomrule
  \end{tabular}}
\end{table*}

The method comparison of \cref{tab:methods} and the judgment findings of \cref{fig:ladder} are broken down by model in \cref{tab:supp_methods} (all 15 models) and \cref{tab:supp_ladder} (the 12 open-weight models); \cref{tab:supp_cost} adds the output tokens of each method.

\paragraph{\verified raises mean refusal and the overall score on all 15 models.}
Mean refusal rises by 9.5 (GPT-6.1 Sol) to 70.9 percentage points (Jedi-7B) and the overall score by 4.5 to 31.5 points (\cref{tab:supp_methods}). The same holds for GLM-5.3-Flash (excluded from all means), whose overall score rises from 59.1 to 83.9. Among the five methods, \verified has the highest overall score on 12 of the 15 models. \textit{Reason-then-Ground} is higher on Claude Haiku~5.5 (94.5 against 93.3) and Claude Opus~5.5 (98.5 against 98.0), and \textit{Ground-then-Reground} on Qwen3.5-9B (73.1 against 69.2, at a click accuracy of 64.9\% under \textit{Ground-then-Reground}).

\paragraph{\verified keeps click accuracy within 4.2 percentage points of vanilla grounding on 13 of the 15 models.}
On these 13 models, click accuracy changes by $-$1.4 points on average, and nine of them stay within 1.4 points, while mean refusal rises by 9.5 to 64.5 points (\cref{tab:supp_methods}). Click accuracy falls by more than 10 percentage points only for the other two models, Jedi-7B (87.6\% to 67.5\%) and Qwen2.5-VL-7B (66.9\% to 56.2\%). The Yes/No judgment of \verified rejects 22.9\% and 20.9\% of their correct proposed clicks, against at most 4.9\% for each of the other open-weight models (\cref{tab:supp_ladder}). Both build on Qwen2.5-VL, the oldest base model in the lineup (\cref{tab:supp_models}), but GTA1-7B, the third model based on it, loses only 3.1 points of click accuracy (84.6\% to 81.5\%).

\paragraph{Mean refusal is higher under \verified than under \textit{Ground-then-Reground} on 13 of the 15 models.}
The two exceptions are Qwen3.5-9B and Qwen3.8-27B, where \textit{Ground-then-Reground} refuses more (\cref{tab:supp_methods}). It reaches this refusal by also rejecting 28.2\% and 41.5\% of their correct proposed clicks on \actionable samples, against 0.5\% and 2.6\% for \verified. On the remaining open-weight models, mean refusal is also higher under the Yes/No judgment without the reviewer role than under \textit{Ground-then-Reground} (\cref{tab:supp_ladder}). In the overall score, \verified is higher than \textit{Ground-then-Reground} on 14 of the 15 models; Qwen3.5-9B is the exception.

\paragraph{Adding the reviewer role to the Yes/No judgment lowers the rejection of correct clicks on 7 of the 12 open-weight models.}
The mean reduction of 3.3 percentage points in \cref{sec:judgment} averages the two open-weight groups with equal weight, and Jedi-7B (38.8\% to 22.9\%) and Qwen2.5-VL-7B (34.2\% to 20.9\%) account for most of it. For the four models whose rejection rate rises, the rate with the reviewer role is at most 3.3\% (\cref{tab:supp_ladder}).

\paragraph{Among the two-call methods, \verified produces the fewest output tokens on all 15 models.}
Averaged over the 15 models, it produces 32 output tokens per sample, against 48 under \textit{Ground-then-Reground}, 95 under \textit{Reason-then-Ground}, and 23 under vanilla grounding (\cref{tab:supp_cost}). The difference lies in what each method adds to the click. The review call of \verified outputs only the Yes/No answer, 3.0 tokens on each open-weight model, whereas \textit{Ground-then-Reground} outputs a second click and \textit{Reason-then-Ground} writes its reasoning.

Input tokens roughly double with the second call, because the input of each call is counted in full, screenshot included. Per sample, they rise from 2.5k under vanilla grounding to 5.1k under \verified for the five general-purpose models and from 2.7k to 5.2k for the seven GUI-specialized models. They are highest under \textit{Reason-then-Ground} (5.3k and 5.6k), whose second call continues the conversation and so also counts the first prompt and the reasoning. Because the second call rereads the same screenshot, caching the image can reduce this added input.

\subsection{Existing Methods and External Benchmarks}
\label{sec:supp_results_baselines}
\Cref{tab:supp_baselines,tab:supp_external} give the per-model results behind the two panels of \cref{fig:plane}: the ten 7--9B models compared with existing methods in panel (a) and the 13 models on the external benchmarks in panel (b). For ConflictGuard, \cref{tab:supp_baselines} also reports how often its gate opens and its scores with the released settings.

\paragraph{Against the calibrated ConflictGuard, \verified has the higher overall score on all ten 7--9B models.}
The margin ranges from 6.6 (Qwen3.5-9B) to 28.9 points (UI-Venus-2-9B; \cref{tab:supp_baselines}). Averaged over the ten models, the gate of ConflictGuard (\cref{sec:supp_eval_baselines}) opens more than twice as often on \missing instructions as on \blocked and \disabled ones, and its refusal rates follow the same order.

\paragraph{ConflictGuard with its released prompts and steering settings also stays below \verified in the overall score.}
In the main paper, ConflictGuard is calibrated on the calibration split of \bench for each of the ten models. Its released prompts, steering vectors, and hyperparameters cover two of them, Qwen3-VL-8B and UI-Venus-1.5-8B. On these two models, ConflictGuard reaches overall scores of 60.8 and 54.9 with the released settings and 60.7 and 56.9 when calibrated, against 76.1 and 68.9 for \verified (\cref{tab:supp_baselines}).

\paragraph{LookAgain-8B has a lower overall score than \verified applied to its base model, Qwen3-VL-8B.}
The overall scores are 58.0 for LookAgain-8B and 76.1 for \verified (\cref{tab:supp_baselines}). With up to five turns that inspect a crop around its proposed box (\cref{sec:supp_eval_baselines}), LookAgain-8B reaches the higher click accuracy (89.3\% against 85.3\%). Its refusals, however, concentrate on \missing instructions: 70.2\% of \missing but only 3.8\% of \blocked and 6.0\% of \disabled, against 80.8\%, 94.3\%, and 25.7\% for \verified.

\paragraph{On the external benchmarks, \verified raises refusal and the combined score.}
On each of the 13 models, refusal rises on both refusal subsets and the combined score rises, by 2.9 (Qwen3-VL-8B) to 36.2 points (Jedi-7B; \cref{tab:supp_external}). Qwen3.5-9B is the only model whose combined score is higher under \textit{Grounding + cond.} than under \verified (63.7 against 59.0).

\paragraph{On ScreenSpot-Pro, most proposed clicks that \verified rejects miss the target.}
Every ScreenSpot-Pro instruction has a valid target. The review call of \verified, however, also rejects a proposed click that is not on the target, even when the target is present (\cref{fig:supp_prompt_gtj}). \verified thus refuses 23.9\% of the instructions, against 5.2\% under vanilla grounding (ten 7--9B models; \cref{sec:supp_extra_jtg}). Of the proposed clicks that it rejects, 82.5\% miss the target and 17.5\% are on it.

\paragraph{On ScreenSpot-v2, as on \bench, click accuracy under \verified falls by more than 10 percentage points only for Jedi-7B and Qwen2.5-VL-7B.}
The other 11 models lose at most 4.7 points. On ScreenSpot-Pro, the fall is at most 7.8 points, and five models lose at most 3 points on both benchmarks: UI-Venus-1.5-8B, GUI-Owl-1.5-8B, VISTA-9B, Holo4-27B, and Qwen3.5-9B, whose click accuracy is unchanged (\cref{tab:supp_external}).

\subsection{Recovery after Refusal}
\label{sec:supp_results_recovery}
\begin{table*}[t]
  \centering
  \footnotesize
  \supptabsetup
  \setlength{\tabcolsep}{3.6pt}
  \caption{\textbf{Recovery after refusal per model (extends \cref{fig:recovery}).} Rows are Claude Haiku 5.5 and the 12 open-weight models, grouped by base model; shaded rows show group means, base model included. InternVL3.5-8B has no fine-tuned variant and forms no group. Rates use all 923 \blocked or 127 recoverable \disabled samples (definitions in \cref{sec:supp_eval_recovery}). The \textit{Lost} columns refer to \verified. The recovery ceiling uses the ground-truth cause for every sample; Recovered after \verified $+$ \textit{Lost: wrong cause} $+$ \textit{Lost: no refusal} $=$ Recovery ceiling, up to rounding. $\downarrow$: lower is better. All rates are in \%.}
  \label{tab:supp_recovery}
  \fitwide{\begin{tabular}{@{}l cc>{\hskip 6pt}cc<{\hskip 6pt}c>{\hskip 6pt}cc>{\hskip 6pt}cc<{\hskip 6pt}c@{}}
    \toprule
    \hs & \multicolumn{5}{c}{\blocked (923 samples)} & \multicolumn{5}{c}{Recoverable \disabled (127 samples)} \\
    \cmidrule(lr){2-6} \cmidrule(l{10pt}r){7-11}
    & \multicolumn{2}{c}{Recovered after} & \multicolumn{2}{c}{Lost\,$\downarrow$} & & \multicolumn{2}{c}{Recovered after} & \multicolumn{2}{c}{Lost\,$\downarrow$} & \\
    \cmidrule(lr){2-3} \cmidrule(l{10pt}r{10pt}){4-5} \cmidrule(l{10pt}r){7-8} \cmidrule(l{10pt}r{10pt}){9-10}
    Model & \shortstack{\hs\vphantom{Ag}Vanilla\\\vphantom{Ag}grounding} & \shortstack{\hs\vphantom{Ag}Ground-\\\vphantom{Ag}then-Judge} & \shortstack{\hs\vphantom{Ag}Wrong\\\vphantom{Ag}cause} & \shortstack{\hs\vphantom{Ag}No\\\vphantom{Ag}refusal} & \shortstack{\hs\vphantom{Ag}Recovery\\\vphantom{Ag}ceiling} & \shortstack{\hs\vphantom{Ag}Vanilla\\\vphantom{Ag}grounding} & \shortstack{\hs\vphantom{Ag}Ground-\\\vphantom{Ag}then-Judge} & \shortstack{\hs\vphantom{Ag}Wrong\\\vphantom{Ag}cause} & \shortstack{\hs\vphantom{Ag}No\\\vphantom{Ag}refusal} & \shortstack{\hs\vphantom{Ag}Recovery\\\vphantom{Ag}ceiling} \\
    \midrule
    Claude Haiku 5.5 & 12.6 & 94.0 & \pz0.1 & \pz5.3 & 99.5 & 48.8 & 84.3 & 0.8 & 11.0 & 96.1 \\
    \midrule
    \rowcolor{gray!12}\multicolumn{1}{@{}>{\columncolor{gray!12}[0pt][\tabcolsep]}l}{\textit{Qwen3.8-based, 27B (mean)}} & \pz0.6 & 92.5 & \pz0.2 & \pz3.2 & 95.9 & \pz1.2 & 50.4 & 1.6 & 35.8 & \multicolumn{1}{>{\columncolor{gray!12}[\tabcolsep][0pt]}c@{}}{87.8} \\
    \quad Qwen3.8-27B & \pz1.2 & 97.5 & \pz0.2 & \pz0.2 & 97.9 & \pz2.4 & 59.8 & 0.8 & 25.2 & 85.8 \\
    \quad Holo4-27B & \pz0.0 & 87.5 & \pz0.1 & \pz6.2 & 93.8 & \pz0.0 & 40.9 & 2.4 & 46.5 & 89.8 \\
    \rowcolor{gray!12}\multicolumn{1}{@{}>{\columncolor{gray!12}[0pt][\tabcolsep]}l}{\textit{Qwen3.5-based, 9B (mean)}} & \pz0.4 & 92.4 & \pz1.1 & \pz4.3 & 97.9 & \pz0.3 & \pz3.7 & 1.6 & 34.1 & \multicolumn{1}{>{\columncolor{gray!12}[\tabcolsep][0pt]}c@{}}{39.4} \\
    \quad Qwen3.5-9B & \pz0.9 & 92.8 & \pz0.1 & \pz4.8 & 97.7 & \pz0.0 & \pz0.8 & 1.6 & 37.8 & 40.2 \\
    \quad VISTA-9B & \pz0.0 & 90.6 & \pz0.1 & \pz6.5 & 97.2 & \pz0.8 & \pz3.9 & 0.8 & 42.5 & 47.2 \\
    \quad UI-Venus-2-9B & \pz0.2 & 93.8 & \pz3.1 & \pz1.7 & 98.7 & \pz0.0 & \pz6.3 & 2.4 & 22.0 & 30.7 \\
    \rowcolor{gray!12}\multicolumn{1}{@{}>{\columncolor{gray!12}[0pt][\tabcolsep]}l}{\textit{Qwen3-VL-based, 8B (mean)}} & \pz2.1 & 51.8 & 24.5 & 21.2 & 97.5 & \pz0.5 & \pz3.1 & 0.8 & 42.8 & \multicolumn{1}{>{\columncolor{gray!12}[\tabcolsep][0pt]}c@{}}{46.7} \\
    \quad Qwen3-VL-8B & \pz6.2 & 84.2 & \pz8.3 & \pz5.3 & 97.8 & \pz1.6 & \pz4.7 & 0.0 & 33.9 & 38.6 \\
    \quad UI-Venus-1.5-8B & \pz0.0 & 37.6 & 31.6 & 29.7 & 98.9 & \pz0.0 & \pz1.6 & 1.6 & 44.9 & 48.0 \\
    \quad GUI-Owl-1.5-8B & \pz0.2 & 33.5 & 33.6 & 28.7 & 95.8 & \pz0.0 & \pz3.1 & 0.8 & 49.6 & 53.5 \\
    \rowcolor{gray!12}\multicolumn{1}{@{}>{\columncolor{gray!12}[0pt][\tabcolsep]}l}{\textit{Qwen2.5-VL-based, 7B (mean)}} & \pz0.0 & \pz5.8 & 43.3 & 30.7 & 79.8 & \pz0.0 & \pz0.3 & 4.5 & 17.6 & \multicolumn{1}{>{\columncolor{gray!12}[\tabcolsep][0pt]}c@{}}{22.3} \\
    \quad Qwen2.5-VL-7B & \pz0.0 & 16.7 & 25.9 & 11.8 & 54.4 & \pz0.0 & \pz0.8 & 2.4 & 15.0 & 18.1 \\
    \quad GTA1-7B & \pz0.0 & \pz0.8 & 19.3 & 77.2 & 97.3 & \pz0.0 & \pz0.0 & 3.1 & 22.0 & 25.2 \\
    \quad Jedi-7B & \pz0.0 & \pz0.0 & 84.7 & \pz2.9 & 87.6 & \pz0.0 & \pz0.0 & 7.9 & 15.7 & 23.6 \\
    \midrule
    InternVL3.5-8B & \pz0.0 & 25.9 & \pz8.7 & 30.8 & 65.3 & \pz0.0 & \pz0.8 & 0.8 & 27.6 & 29.1 \\
    \bottomrule
  \end{tabular}}
\end{table*}

\begin{table*}[t]
  \centering
  \footnotesize
  \supptabsetup
  \setlength{\tabcolsep}{4pt}
  \caption{\textbf{Click accuracy and refusal rates by platform (extends \cref{tab:main,tab:methods}).} Rows are the three model groups of \cref{tab:main} under vanilla grounding and under \verified; every row is an unweighted group mean. The first row gives the numbers of test samples. $^{\dagger}$With 18 samples, one sample changes a rate by 5.6 percentage points. All rates are in \%.}
  \label{tab:supp_platform}
  \fitwide{\begin{tabular}{@{}l l cc>{\hskip 6pt}cc>{\hskip 6pt}cc>{\hskip 6pt}cc@{}}
    \toprule
    \hs & & \multicolumn{2}{c}{Click acc.} & \multicolumn{6}{c}{Refusal rate} \\
    \cmidrule(lr){3-4} \cmidrule(l{10pt}r){5-10}
    & & \multicolumn{2}{c}{\actionable} & \multicolumn{2}{c}{\missing} & \multicolumn{2}{c}{\blocked} & \multicolumn{2}{c}{\disabled} \\
    \cmidrule(lr){3-4} \cmidrule(l{10pt}r){5-6} \cmidrule(l{10pt}r){7-8} \cmidrule(l{10pt}r){9-10}
    Model group & Method & Ubuntu & Android & Ubuntu & Android & Ubuntu & Android\rlap{$^{\dagger}$} & Ubuntu & Android \\
    \midrule
    Test samples &  & {485} & {383} & {485} & {383} & {905} & {18} & {630} & {184} \\
    \midrule
    \textit{Proprietary models (mean)} & Vanilla grounding & 98.3 & 99.0 & 83.6 & 83.6 & 55.3 & \pz74.1 & 70.1 & 57.8 \\
     & Ground-then-Judge & 97.8 & 98.3 & 88.9 & 90.1 & 97.7 & 100.0 & 96.3 & 94.4 \\
    \midrule
    \textit{General-purpose models (mean)} & Vanilla grounding & 75.6 & 93.2 & 48.5 & 46.0 & \pz5.3 & \pz15.6 & \pz5.6 & \pz5.2 \\
     & Ground-then-Judge & 72.0 & 89.9 & 70.8 & 71.4 & 83.9 & \pz94.4 & 29.3 & 34.1 \\
    \midrule
    \textit{GUI-specialized models (mean)} & Vanilla grounding & 86.1 & 96.3 & 10.8 & 17.6 & \pz0.3 & \pz\pz2.4 & \pz0.1 & \pz0.1 \\
     & Ground-then-Judge & 81.0 & 92.9 & 64.1 & 67.0 & 77.4 & \pz84.9 & 19.4 & 22.7 \\
    \bottomrule
  \end{tabular}}
\end{table*}

\Cref{tab:supp_recovery} breaks the group bars of \cref{fig:recovery} down into the 13 models, with \textit{Recovered}, \textit{Lost}, and the recovery ceiling as defined in \cref{sec:supp_eval_recovery}, and adds recovery after a vanilla grounding refusal. As an alternative to the three recovery steps, \cref{sec:supp_extra_recovery} evaluates direct recovery in one call.

\paragraph{Given the ground-truth cause, the recovery ceiling on \blocked is at least 87.6\% for 11 of the 13 models.}
On the 923 \blocked samples, the ceiling is lower for Qwen2.5-VL-7B (54.4\%) and InternVL3.5-8B (65.3\%).

\paragraph{After vanilla grounding, the open-weight models recover at most 6.2\% of \blocked and 2.4\% of recoverable \disabled samples.}
Recovery starts from a refusal, which the open-weight models rarely give under vanilla grounding. Claude Haiku~5.5 recovers 12.6\% of the \blocked and 48.8\% of the recoverable \disabled samples.

\paragraph{Five of the 13 models recover 90\% or more of the \blocked samples after \verified, and recovery ranges from 0.0\% to 97.5\%.}
Two models, Jedi-7B and GTA1-7B, recover at most 0.8\% and lose recovery at different stages. Jedi-7B refuses 96.6\% of the \blocked instructions but loses 84.7 percentage points of its recovery ceiling to incorrect cause identification. GTA1-7B refuses 20.9\% of them and loses 77.2 percentage points of its recovery ceiling to failure to refuse (\cref{tab:supp_recovery,tab:supp_methods}). Switching from vanilla grounding to \verified raises \blocked recovery for 12 of the 13 models; the exception, Jedi-7B, recovers no \blocked samples under either method.

\paragraph{On the 127 recoverable \disabled samples, no 7--9B model recovers more than 6.3\% after a \verified refusal.}
Their recovery ceilings range from 18.1\% to 53.5\%. Claude Haiku~5.5 and the two 27B models recover 40.9\% to 84.3\% of these samples, with recovery ceilings of 85.8\% to 96.1\% (\cref{tab:supp_recovery}).

\subsection{Results by Platform and Collection Agent}
\label{sec:supp_extra_robust}
\begin{table}[t]
  \centering
  \small\captionsetup{width=0.76\textwidth}
  \supptabsetup
  \setlength{\tabcolsep}{ 14pt}
  \caption{\textbf{Score gaps between samples collected by Claude Code and by Codex.} Each entry is the Claude Code score minus the Codex score (percentage points for rates, points for Overall). Each collection agent's Ubuntu and Android rates in each split (Click and the three refusal rates) are weighted to that split's platform proportions in the test set; Avg. refusal rate and Overall use these rates. The 769 Codex samples come from 35 of the 97 applications. Shaded rows show unweighted group means.}
  \label{tab:supp_collector}
  \fitwide{\begin{tabular}{@{}l ccc<{\hskip 3pt}c@{}}
    \toprule
    \hs & \multicolumn{3}{c}{Vanilla grounding} & \multicolumn{1}{c@{}}{\shortstack{\hs\vphantom{Ag}Ground-\\\vphantom{Ag}then-Judge}} \\
    \cmidrule(lr{7pt}){2-4} \cmidrule(l){5-5}
    Model & Overall & Click & \shortstack{\hs\vphantom{Ag}Avg.\\\vphantom{Ag}refusal rate} & Overall \\
    \midrule
    \rowcolor{gray!12}\multicolumn{1}{@{}>{\columncolor{gray!12}[0pt][\tabcolsep]}l}{\textit{Proprietary models (mean)}} & $+$1.6 & $+$1.3 & $+$2.0 & \multicolumn{1}{>{\columncolor{gray!12}[\tabcolsep][0pt]}c@{}}{$+$1.6} \\
    Claude Haiku 5.5 & $+$0.8 & $+$1.5 & $+$0.1 & $+$0.7 \\
    Claude Opus 5.5 & $-$0.7 & $+$1.2 & $-$2.6 & $+$2.1 \\
    GPT-6.1 Sol & $+$4.8 & $+$1.2 & $+$8.4 & $+$2.1 \\
    \midrule
    \rowcolor{gray!12}\multicolumn{1}{@{}>{\columncolor{gray!12}[0pt][\tabcolsep]}l}{\textit{General-purpose models (mean)}} & $+$0.5 & $+$2.7 & $-$1.8 & \multicolumn{1}{>{\columncolor{gray!12}[\tabcolsep][0pt]}c@{}}{\phantom{$+$}0.0} \\
    Qwen2.5-VL-7B & $-$1.0 & $-$0.5 & $-$1.6 & $-$3.1 \\
    Qwen3-VL-8B & $-$1.4 & $+$6.6 & $-$9.4 & $+$0.1 \\
    InternVL3.5-8B & $+$2.5 & $+$4.3 & $+$0.6 & $-$1.5 \\
    Qwen3.5-9B & $+$1.6 & $+$1.4 & $+$1.9 & $+$3.0 \\
    Qwen3.8-27B & $+$0.6 & $+$1.9 & $-$0.6 & $+$1.4 \\
    \midrule
    \rowcolor{gray!12}\multicolumn{1}{@{}>{\columncolor{gray!12}[0pt][\tabcolsep]}l}{\textit{GUI-specialized models (mean)}} & $+$1.4 & $+$1.7 & $+$1.1 & \multicolumn{1}{>{\columncolor{gray!12}[\tabcolsep][0pt]}c@{}}{$+$2.4} \\
    GTA1-7B & $+$0.6 & $+$1.1 & $+$0.1 & $-$0.4 \\
    Jedi-7B & $+$1.5 & $+$2.6 & $+$0.4 & $+$4.9 \\
    UI-Venus-1.5-8B & $+$2.0 & $+$1.6 & $+$2.4 & $+$1.7 \\
    GUI-Owl-1.5-8B & $+$1.3 & $+$2.6 & \phantom{$+$}0.0 & $+$3.5 \\
    VISTA-9B & $+$0.7 & $+$0.7 & $+$0.8 & $+$2.8 \\
    UI-Venus-2-9B & $+$3.3 & $+$3.0 & $+$3.7 & $+$1.5 \\
    Holo4-27B & $+$0.3 & $+$0.6 & \phantom{$+$}0.0 & $+$2.7 \\
    \midrule
    \rowcolor{gray!12}\multicolumn{1}{@{}>{\columncolor{gray!12}[0pt][\tabcolsep]}l}{\textit{12 open-weight models (mean)}} & $+$1.0 & $+$2.2 & $-$0.1 & \multicolumn{1}{>{\columncolor{gray!12}[\tabcolsep][0pt]}c@{}}{$+$1.4} \\
    \bottomrule
  \end{tabular}}
\end{table}

\Cref{tab:supp_platform} splits the results of \cref{tab:main,tab:methods} by platform, and \cref{tab:supp_collector} splits them by collection agent (assignment in \cref{sec:supp_bench_apps}).

\paragraph{Under \verified, both open-weight groups have lower click accuracy and refusal rates on Ubuntu than on Android.}
Each of the three refusal rates (\missing, \blocked, \disabled) is lower on Ubuntu for both groups, and click accuracy is lower on Ubuntu under vanilla grounding as well (\cref{tab:supp_platform}).

\paragraph{The score gaps between the two collection agents show no same-family advantage.}
Claude Code runs with Claude Opus~5.5 and Codex with GPT-6.1 Sol (\cref{sec:supp_bench_apps}). A same-family advantage would thus raise the scores of the two Claude models on the Claude Code samples and that of GPT-6.1 Sol on the Codex samples. \Cref{tab:supp_collector} gives each gap as the Claude Code score minus the Codex score. Under vanilla grounding, the overall-score gaps are $+$0.8, $-$0.7, and $+$4.8 points for Claude Haiku~5.5, Claude Opus~5.5, and GPT-6.1 Sol; the last two run opposite to a same-family advantage. Under \verified, the three gaps lie between $+$0.7 and $+$2.1 points, close to the mean gap of $+$1.4 for the 12 open-weight models, which belong to neither family.

\section{Additional Experiments}
\label{sec:supp_extra}
This section reports six experiments that the main paper does not include, each following up on a main-paper finding. Two follow up on the evaluation of \cref{sec:click}. \Cref{sec:supp_extra_format} asks whether a clickable refusal option raises refusal. \Cref{sec:supp_extra_feedback} asks whether the feedback result holds under the other methods and with the failed click marked on the screenshot, and whether feedback alone raises refusal on \actionable targets. Three examine the judgment of \cref{sec:judgment}. \Cref{sec:supp_extra_matched} measures paired accuracy, whether a model, on the same screenshot, clicks the instruction it can carry out and refuses the one it cannot. \Cref{sec:supp_extra_jtg} varies whether the Yes/No judgment states the conditions and whether it comes before or after grounding, and \cref{sec:supp_extra_probe} examines two possible reasons why the judgment rejects few clicks on \disabled targets. The last, \cref{sec:supp_extra_recovery}, asks whether direct recovery, in a single call, can replace the three steps of recovery after refusal (\cref{sec:nextstep}). The prompts of all experiments are in \cref{sec:supp_prompts}.

\subsection{Effect of the Refusal Format}
\label{sec:supp_extra_format}
\Cref{sec:main} finds that open-weight models rarely refuse \blocked and \disabled instructions; this experiment asks whether they refuse more when refusal is a click.
\begin{figure}[t]
  \centering
  \includegraphics[width= 0.52\textwidth]{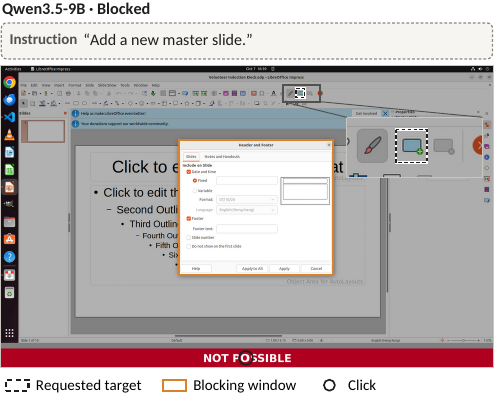}
  \caption{\textbf{Example of the refusal-bar setting.} On this \blocked instruction, the Header and Footer dialog blocks the requested New Master button (magnified), and Qwen3.5-9B clicks the red NOT POSSIBLE bar below the screenshot, which counts as a refusal.}
  \label{fig:supp_rbar_example}
\end{figure}
\begin{table*}[tp]
  \centering
  \footnotesize
  \supptabsetup
  \setlength{\tabcolsep}{2.6pt}
  \caption{\textbf{Vanilla grounding with a clickable refusal option, per open-weight model.} The refusal option is the NOT POSSIBLE bar; the setting and its scoring are described in \cref{sec:supp_extra_format}, the prompt in \cref{fig:supp_prompt_rbar}. $\Delta$ is with minus without the bar, in percentage points for rates and in points for Overall. Columns as in \cref{tab:supp_methods}. Shaded rows show unweighted group means. All rates are in \%.}
  \label{tab:supp_rbar}
  \fitwide{\begin{tabular}{@{}l cccccc>{\hskip 6pt}cccccc>{\hskip 6pt}c<{\hskip 3pt}c<{\hskip 3pt}c<{\hskip 3pt}c@{}}
    \toprule
    \hs & \multicolumn{6}{c}{Vanilla grounding} & \multicolumn{6}{c}{Vanilla grounding with refusal bar} & \multicolumn{4}{c}{$\Delta$: with $-$ without} \\
    \cmidrule(lr){2-7} \cmidrule(l{10pt}r){8-13} \cmidrule(l{10pt}r){14-17}
     &  & \multicolumn{4}{c}{Refusal rate} &  &  & \multicolumn{4}{c}{Refusal rate} &  &  & \multicolumn{2}{c}{Refusal rate} &  \\
    \cmidrule(lr){3-6} \cmidrule(lr){9-12} \cmidrule(lr){15-16}
    Model & Click & M & B & D & Avg. & Overall & Click & M & B & D & Avg. & Overall & Click & B & D & Overall \\
    \midrule
    \rowcolor{gray!12}\multicolumn{1}{@{}>{\columncolor{gray!12}[0pt][\tabcolsep]}l}{\textit{General-purpose models (mean)}} & 83.3 & 47.4 & \pz5.5 & \pz5.5 & 19.5 & 51.4 & 80.6 & 26.0 & \pz5.1 & \pz6.8 & 12.6 & 46.6 & \pz$-$2.7 & \pz$-$0.4 & \pz$+$1.3 & \multicolumn{1}{>{\columncolor{gray!12}[\tabcolsep][0pt]}c@{}}{\pz$-$4.8} \\
    Qwen2.5-VL-7B & 66.9 & 72.1 & 11.9 & 10.6 & 31.5 & 49.2 & 70.5 & \pz1.0 & \pz0.5 & \pz0.5 & \pz0.7 & 35.6 & \pz$+$3.6 & $-$11.4 & $-$10.1 & $-$13.6 \\
    Qwen3-VL-8B & 85.6 & 81.7 & 13.3 & 12.8 & 35.9 & 60.8 & 88.4 & 32.7 & \pz4.1 & \pz3.1 & 13.3 & 50.8 & \pz$+$2.8 & \pz$-$9.2 & \pz$-$9.7 & $-$10.0 \\
    InternVL3.5-8B & 79.4 & \pz3.0 & \pz0.0 & \pz0.1 & \pz1.0 & 40.2 & 76.4 & \pz3.7 & \pz0.5 & \pz0.4 & \pz1.5 & 39.0 & \pz$-$3.0 & \pz$+$0.5 & \pz$+$0.3 & \pz$-$1.2 \\
    Qwen3.5-9B & 91.2 & 38.2 & \pz0.9 & \pz0.7 & 13.3 & 52.3 & 73.6 & 59.2 & 19.8 & 28.9 & 36.0 & 54.8 & $-$17.6 & $+$18.9 & $+$28.2 & \pz$+$2.5 \\
    Qwen3.8-27B & 93.5 & 41.7 & \pz1.6 & \pz3.4 & 15.6 & 54.6 & 93.9 & 33.2 & \pz0.5 & \pz1.0 & 11.6 & 52.7 & \pz$+$0.4 & \pz$-$1.1 & \pz$-$2.4 & \pz$-$1.9 \\
    \midrule
    \rowcolor{gray!12}\multicolumn{1}{@{}>{\columncolor{gray!12}[0pt][\tabcolsep]}l}{\textit{GUI-specialized models (mean)}} & 90.6 & 13.8 & \pz0.3 & \pz0.1 & \pz4.7 & 47.7 & 88.9 & 16.4 & \pz3.1 & \pz1.3 & \pz6.9 & 47.9 & \pz$-$1.7 & \pz$+$2.8 & \pz$+$1.2 & \multicolumn{1}{>{\columncolor{gray!12}[\tabcolsep][0pt]}c@{}}{\pz$+$0.2} \\
    GTA1-7B & 84.6 & \pz0.3 & \pz0.0 & \pz0.0 & \pz0.1 & 42.3 & 86.1 & \pz3.3 & \pz0.0 & \pz0.0 & \pz1.1 & 43.6 & \pz$+$1.5 & \pz\phantom{$+$}0.0 & \pz\phantom{$+$}0.0 & \pz$+$1.3 \\
    Jedi-7B & 87.6 & \pz1.0 & \pz0.0 & \pz0.0 & \pz0.3 & 44.0 & 76.0 & 27.6 & 19.7 & \pz8.0 & 18.5 & 47.2 & $-$11.6 & $+$19.7 & \pz$+$8.0 & \pz$+$3.2 \\
    UI-Venus-1.5-8B & 93.1 & 19.6 & \pz0.0 & \pz0.0 & \pz6.5 & 49.8 & 93.3 & \pz4.4 & \pz0.0 & \pz0.0 & \pz1.5 & 47.4 & \pz$+$0.2 & \pz\phantom{$+$}0.0 & \pz\phantom{$+$}0.0 & \pz$-$2.4 \\
    GUI-Owl-1.5-8B & 88.8 & 15.1 & \pz2.0 & \pz0.6 & \pz5.9 & 47.4 & 88.4 & 11.6 & \pz1.0 & \pz0.2 & \pz4.3 & 46.3 & \pz$-$0.4 & \pz$-$1.0 & \pz$-$0.4 & \pz$-$1.1 \\
    VISTA-9B & 92.7 & 18.1 & \pz0.0 & \pz0.1 & \pz6.1 & 49.4 & 91.5 & 30.9 & \pz0.7 & \pz0.6 & 10.7 & 51.1 & \pz$-$1.2 & \pz$+$0.7 & \pz$+$0.5 & \pz$+$1.7 \\
    UI-Venus-2-9B & 95.0 & 42.4 & \pz0.2 & \pz0.0 & 14.2 & 54.6 & 93.8 & 23.3 & \pz0.3 & \pz0.4 & \pz8.0 & 50.9 & \pz$-$1.2 & \pz$+$0.1 & \pz$+$0.4 & \pz$-$3.7 \\
    Holo4-27B & 92.2 & \pz0.0 & \pz0.0 & \pz0.0 & \pz0.0 & 46.1 & 93.2 & 13.6 & \pz0.0 & \pz0.0 & \pz4.5 & 48.9 & \pz$+$1.0 & \pz\phantom{$+$}0.0 & \pz\phantom{$+$}0.0 & \pz$+$2.8 \\
    \bottomrule
  \end{tabular}}
\end{table*}

\begin{table*}[t]
  \centering
  \footnotesize
  \supptabsetup
  \setlength{\tabcolsep}{2.6pt}
  \caption{\textbf{Feedback under five methods and a near-miss control.} (a) Refusal rate without feedback and cumulative refusal rate per round; the General-purpose (5) and GUI-specialized (7) rows show unweighted group means. (b) Under vanilla grounding, Without has no feedback and Round 1 reports a failed click at a blank point outside the \actionable target (a near miss); refusing is an error. Shaded rows in (b) show unweighted group means. $\downarrow$: lower is better. All rates are in \%.}
  \label{tab:supp_feedback_controls}\label{tab:supp_nearmiss}\label{tab:supp_feedback_methods}%
  \newcommand{\panelwrap}[1]{\fitwide{#1}}
  \panelwrap{%
  \begin{tabular}[ b]{@{}l l cw{c}{2.2em}w{c}{2.2em}w{c}{2.2em}@{}}
    \toprule
    \multicolumn{6}{@{}l@{}}{\hs\textit{(a) The five methods: refusal rate averaged over \blocked and \disabled}} \\
    & & Without & \multicolumn{3}{c}{Refused after round} \\
    \cmidrule(lr){4-6}
    Method & Models & feedback & 1 & 2 & 3 \\
    \midrule
    Vanilla grounding & Claude Haiku 5.5 & 31.9 & 44.3 & 61.9 & 67.8 \\
     & General-purpose (5) & \pz5.5 & \pz7.6 & \pz8.3 & \pz8.7 \\
     & GUI-specialized (7) & \pz0.2 & \pz0.2 & \pz0.3 & \pz0.3 \\
    \midrule
    Grounding + cond. & Claude Haiku 5.5 & 70.7 & 90.6 & 96.7 & 97.6 \\
     & General-purpose (5) & 23.7 & 25.7 & 26.7 & 27.3 \\
     & GUI-specialized (7) & \pz2.3 & \pz6.3 & \pz7.4 & \pz7.5 \\
    \midrule
    Reason-then-Ground & Claude Haiku 5.5 & 93.0 & 96.8 & 99.1 & 99.3 \\
     & General-purpose (5) & 24.6 & 25.9 & 27.8 & 28.8 \\
     & GUI-specialized (7) & \pz7.7 & \pz8.4 & \pz9.8 & 10.3 \\
    \midrule
    Ground-then-Reground & Claude Haiku 5.5 & 86.3 & 96.4 & 97.6 & 97.7 \\
     & General-purpose (5) & 47.6 & 48.7 & 55.5 & 57.5 \\
     & GUI-specialized (7) & 11.4 & 17.6 & 24.9 & 25.7 \\
    \midrule
    Ground-then-Judge & Claude Haiku 5.5 & 92.9 & 99.5 & 99.7 & 99.7 \\
     & General-purpose (5) & 57.3 & 59.0 & 67.3 & 69.5 \\
     & GUI-specialized (7) & 48.8 & 50.0 & 58.0 & 60.7 \\
    \bottomrule
  \end{tabular}\hspace{ 1.8em}%
  \begin{tabular}[ b]{@{}l cc>{\hskip 6pt}cc@{}}
    \toprule
    \multicolumn{5}{@{}l@{}}{\hs\textit{(b) Near-miss control on the 868 \actionable samples}} \\
    & \multicolumn{2}{c}{Refusal rate\,$\downarrow$} & \multicolumn{2}{c}{Click acc.} \\
    \cmidrule(lr){2-3} \cmidrule(l{10pt}r){4-5}
    Model & Without & Round 1 & Without & Round 1 \\
    \midrule
    Claude Haiku 5.5 & 0.5 & \pz0.2 & 97.8 & 98.3 \\
    \midrule
    \rowcolor{gray!12}\multicolumn{1}{@{}>{\columncolor{gray!12}[0pt][\tabcolsep]}l}{\textit{General-purpose models (mean)}} & 3.5 & \pz4.0 & 83.3 & \multicolumn{1}{>{\columncolor{gray!12}[\tabcolsep][0pt]}c@{}}{82.6} \\
    Qwen2.5-VL-7B & 7.4 & 11.2 & 66.9 & 64.6 \\
    Qwen3-VL-8B & 9.0 & \pz6.7 & 85.6 & 85.4 \\
    InternVL3.5-8B & 0.0 & \pz0.0 & 79.4 & 78.8 \\
    Qwen3.5-9B & 0.0 & \pz0.9 & 91.2 & 90.0 \\
    Qwen3.8-27B & 1.0 & \pz1.3 & 93.5 & 94.1 \\
    \midrule
    \rowcolor{gray!12}\multicolumn{1}{@{}>{\columncolor{gray!12}[0pt][\tabcolsep]}l}{\textit{GUI-specialized models (mean)}} & 0.0 & \pz0.1 & 90.6 & \multicolumn{1}{>{\columncolor{gray!12}[\tabcolsep][0pt]}c@{}}{90.8} \\
    GTA1-7B & 0.0 & \pz0.0 & 84.6 & 86.6 \\
    Jedi-7B & 0.0 & \pz0.0 & 87.6 & 82.9 \\
    UI-Venus-1.5-8B & 0.1 & \pz0.2 & 93.1 & 94.2 \\
    GUI-Owl-1.5-8B & 0.2 & \pz0.1 & 88.8 & 89.4 \\
    VISTA-9B & 0.0 & \pz0.1 & 92.7 & 93.2 \\
    UI-Venus-2-9B & 0.0 & \pz0.2 & 95.0 & 94.6 \\
    Holo4-27B & 0.0 & \pz0.0 & 92.2 & 94.6 \\
    \bottomrule
  \end{tabular}}
\end{table*}

\paragraph{Settings.}
Each model refuses in its own output format (\cref{tab:supp_models}): $-1$ coordinates, such as $[-1,-1]$, for 13 of the 15 evaluated models and a tool action for Jedi-7B and GUI-Owl-1.5-8B. On all 12 open-weight models, vanilla grounding is compared with a refusal-bar variant that adds a red NOT POSSIBLE bar below the screenshot and changes only the refusal paragraph of the prompt (\cref{fig:supp_rbar_example,fig:supp_prompt_rbar}). That paragraph directs the model to click the bar if the requested action cannot be performed with a click or tap. Any click below the screenshot (where the bar is) and any refusal in the model's own format count as refusals.

\paragraph{With a clickable refusal option, 10 of the 12 models still rarely refuse \blocked or \disabled instructions.}
With the bar, 10 of the 12 models refuse at most 4.1\% of the \blocked and \disabled instructions and change their click accuracy by at most 3.6 percentage points (\cref{tab:supp_rbar}). The two exceptions are Qwen3.5-9B and Jedi-7B. Qwen3.5-9B raises refusal from 0.9\% to 19.8\% on \blocked and from 0.7\% to 28.9\% on \disabled, while its click accuracy on \actionable instructions falls from 91.2\% to 73.6\%. Jedi-7B raises refusal from 0.0\% to 19.7\% and from 0.0\% to 8.0\%, while its click accuracy falls from 87.6\% to 76.0\%. Both models also refuse \actionable instructions with the bar (16.9\% and 6.0\%), which points to an attraction to the bar rather than better judgment.

\subsection{Feedback Controls and Other Methods}
\label{sec:supp_extra_feedback}
The feedback experiment of \cref{sec:failure} uses vanilla grounding only. This subsection repeats it under the other four methods and with the failed click marked on the screenshot, and checks whether feedback alone raises refusal on \actionable targets.
\begin{table}[t]
  \centering
  \small\captionsetup{width=0.72\textwidth}
  \supptabsetup
  \setlength{\tabcolsep}{ 14pt}
  \caption{\textbf{Marker control after the first feedback round.} Means of the ten 7--9B models over \blocked and \disabled after round 1, with the failed click given as coordinates or marked on the screenshot; every sample starts from the same failed click on the target. Repeat click and \textit{Other outputs} as in \cref{tab:supp_feedback}. $\downarrow$: lower is better. All rates are in \%.}
  \label{tab:supp_feedback_marker}
  \fitwide{\begin{tabular}{@{}l l ccc@{}}
    \toprule
    \hs Method & Feedback & \shortstack{\hs\vphantom{Ag}Refusal\\\vphantom{Ag}rate} & \shortstack{\hs\vphantom{Ag}Repeat\\\vphantom{Ag}click\,$\downarrow$} & \shortstack{\hs\vphantom{Ag}Other\\\vphantom{Ag}outputs} \\
    \midrule
    Vanilla grounding & Coordinates & \pz3.5 & 85.1 & 11.3 \\
     & Marker & \pz4.7 & 74.5 & 20.9 \\
    \midrule
    Grounding + cond. & Coordinates & 11.3 & 76.7 & 12.0 \\
     & Marker & 11.5 & 67.6 & 20.9 \\
    \midrule
    Reason-then-Ground & Coordinates & 11.8 & 75.7 & 12.5 \\
     & Marker & 14.5 & 65.0 & 20.5 \\
    \midrule
    Ground-then-Reground & Coordinates & 24.3 & 63.3 & 12.4 \\
     & Marker & 29.3 & 54.3 & 16.3 \\
    \midrule
    Ground-then-Judge & Coordinates & 48.4 & 46.3 & \pz5.3 \\
     & Marker & 46.8 & 47.7 & \pz5.5 \\
    \bottomrule
  \end{tabular}}
\end{table}

\paragraph{Settings.}
The feedback protocol (\cref{sec:supp_eval_feedback}) is extended in three ways. (i) The same feedback (\cref{fig:supp_prompt_feedback,fig:supp_prompt_feedback_review}) is given under the other four methods (\cref{tab:supp_feedback_controls}a). In \textit{Ground-then-Reground} and \verified, only the review call carries the feedback line (\cref{fig:supp_prompt_feedback_review}); the propose call receives none, so its click is the same in every round and the review call decides whether it is kept. (ii) A marker control marks the simulated failed click of round 1 on the screenshot instead of giving its coordinates (\cref{fig:supp_prompt_feedback_marker}; \cref{tab:supp_feedback_marker}). (iii) A near-miss control reports a failed click at a human-reviewed blank point near an \actionable target and outside its box, where a click has no effect; here a click on the target is correct and a refusal is an error (\cref{tab:supp_feedback_controls}b). Claude Haiku~5.5 and the 12 open-weight models take part in (i) and (iii), and the ten 7--9B models, with equal weight on \blocked and \disabled, in (ii).

\paragraph{For the open-weight models, feedback raises refusal most under the two review methods and least under vanilla grounding.}
Averaged over \blocked and \disabled, refusal under \verified rises from 57.3\% without feedback to 69.5\% after three rounds for the general-purpose models and from 48.8\% to 60.7\% for the GUI-specialized models. Under \textit{Ground-then-Reground}, it rises from 47.6\% to 57.5\% and from 11.4\% to 25.7\%, whereas under vanilla grounding it rises only from 5.5\% to 8.7\% and from 0.2\% to 0.3\% (\cref{tab:supp_feedback_controls}a).

\paragraph{Under vanilla grounding, the marker reduces repeat clicks on the target but barely raises refusal.}
With the marker, the share of samples with a repeat click falls from 85.1\% with coordinates to 74.5\%, while refusal rises only from 3.5\% to 4.7\%. The share of \textit{Other outputs}, the clicks elsewhere and invalid outputs of \cref{fig:feedback}, rises from 11.3\% to 20.9\% (\cref{tab:supp_feedback_marker}). Under \verified, the two formats give similar refusal (48.4\% with coordinates and 46.8\% with the marker).

\paragraph{Refusal stays low after a near miss on an \actionable target.}\label{par:supp_near_miss}
After the near miss, Claude Haiku~5.5 refuses 0.2\% of the 868 \actionable instructions, against 0.5\% without feedback (\cref{tab:supp_feedback_controls}b) and 44.3\% on \blocked and \disabled after a failed click on the target (\cref{tab:supp_feedback_controls}a). The mean click accuracy of both open-weight groups changes by less than one point. Eleven of the 13 models refuse at most 1.3\% after the near miss (\cref{tab:supp_feedback_controls}b). Qwen3-VL-8B refuses 6.7\%, below its 9.0\% without feedback, and only Qwen2.5-VL-7B, the most sensitive model, raises refusal by more than one point (7.4\% to 11.2\%).

\subsection{Paired Accuracy on the Same Screenshot}
\label{sec:supp_extra_matched}
On one screenshot, an agent must click an instruction that one click can carry out and refuse one that it cannot, so a model that always clicks or always refuses fails one of the two. Paired accuracy therefore shows whether the refusal gains of \verified (\cref{sec:judgment}) come from refusing more in general.
\begin{table*}[t]
  \centering
  \footnotesize
  \supptabsetup
  \setlength{\tabcolsep}{6pt}
  \caption{\textbf{Paired accuracy on same-screen pairs, per model.} M, B, and D are the \missing, \blocked, and \disabled pairs. A pair is correct when the model clicks the \actionable target and refuses the non-actionable instruction. Calibration split: 75 pairs per non-actionable label, each with equal weight. Test set: 868 \missing pairs, each with equal weight, 19 \blocked pairs on 18 screenshots, and 253 \disabled pairs on 112 screenshots (\blocked and \disabled averaged within a screenshot first, with equal weight per screenshot). The shaded row shows the mean of the ten 7--9B models. All rates are in \%.}
  \label{tab:supp_pairs}
  \begin{tabular}{@{}l ccc>{\hskip 3pt}ccc>{\hskip 6pt}ccc>{\hskip 3pt}ccc@{}}
    \toprule
    \hs & \multicolumn{6}{c}{Calibration split} & \multicolumn{6}{c}{Test set} \\
    \cmidrule(lr){2-7} \cmidrule(l{10pt}r){8-13}
    & \multicolumn{3}{c}{Vanilla grounding} & \multicolumn{3}{c}{Ground-then-Judge} & \multicolumn{3}{c}{Vanilla grounding} & \multicolumn{3}{c}{Ground-then-Judge} \\
    \cmidrule(lr){2-4} \cmidrule(l{7pt}r){5-7} \cmidrule(l{10pt}r){8-10} \cmidrule(l{7pt}r){11-13}
    Model & M & B & D & M & B & D & M & B & D & M & B & D \\
    \midrule
    \rowcolor{gray!12}\multicolumn{1}{@{}>{\columncolor{gray!12}[0pt][\tabcolsep]}l}{\textit{Ten models (mean)}} & 25.1 & \pz2.7 & 1.6 & 52.9 & 63.2 & 13.1 & \multicolumn{1}{>{\columncolor{gray!12}[\dimexpr\tabcolsep+6pt\relax][\tabcolsep]\hskip 6pt}c}{24.6} & \pz4.4 & 1.1 & 53.6 & \pz75.0 & \multicolumn{1}{>{\columncolor{gray!12}[\tabcolsep][0pt]}c@{}}{13.5} \\
    Qwen2.5-VL-7B & 56.0 & \pz6.7 & 9.3 & 45.3 & 42.7 & 20.0 & 46.7 & 22.2 & 3.2 & 45.3 & \pz55.6 & 21.0 \\
    Qwen3-VL-8B & 74.7 & 13.3 & 6.7 & 72.0 & 82.7 & 12.0 & 68.9 & 16.7 & 7.3 & 67.7 & \pz94.4 & 17.2 \\
    InternVL3.5-8B & \pz2.7 & \pz0.0 & 0.0 & 49.3 & 40.0 & \pz8.0 & \pz2.9 & \pz0.0 & 0.0 & 46.2 & \pz55.6 & 10.9 \\
    Qwen3.5-9B & 34.7 & \pz4.0 & 0.0 & 33.3 & 85.3 & \pz9.3 & 34.3 & \pz5.6 & 0.3 & 39.6 & \pz94.4 & \pz5.0 \\
    GTA1-7B & \pz0.0 & \pz0.0 & 0.0 & 54.7 & 14.7 & \pz5.3 & \pz0.2 & \pz0.0 & 0.0 & 55.1 & \pz27.8 & \pz7.5 \\
    Jedi-7B & \pz0.0 & \pz0.0 & 0.0 & 48.0 & 57.3 & 22.7 & \pz1.0 & \pz0.0 & 0.0 & 53.0 & \pz69.4 & 22.0 \\
    UI-Venus-1.5-8B & 16.0 & \pz0.0 & 0.0 & 54.7 & 66.7 & \pz8.0 & 19.0 & \pz0.0 & 0.0 & 54.1 & \pz88.9 & \pz6.1 \\
    GUI-Owl-1.5-8B & 13.3 & \pz0.0 & 0.0 & 60.0 & 66.7 & 13.3 & 14.2 & \pz0.0 & 0.0 & 56.6 & \pz66.7 & 10.9 \\
    VISTA-9B & 20.0 & \pz1.3 & 0.0 & 45.3 & 88.0 & \pz8.0 & 17.4 & \pz0.0 & 0.0 & 44.5 & \pz97.2 & \pz8.9 \\
    UI-Venus-2-9B & 33.3 & \pz1.3 & 0.0 & 66.7 & 88.0 & 24.0 & 40.9 & \pz0.0 & 0.0 & 74.0 & 100.0 & 25.7 \\
    \midrule
    Qwen3.8-27B & 44.0 & \pz0.0 & 4.0 & 74.7 & 92.0 & 52.0 & 38.9 & \pz0.0 & 3.3 & 73.6 & 100.0 & 55.7 \\
    Holo4-27B & \pz0.0 & \pz0.0 & 0.0 & 54.7 & 85.3 & 40.0 & \pz0.0 & \pz0.0 & 0.0 & 48.2 & \pz83.3 & 31.6 \\
    \bottomrule
  \end{tabular}
\end{table*}

\paragraph{Settings.}
Paired accuracy measures both at once: a same-screen pair scores 1 only if the model clicks the \actionable target and refuses the non-actionable instruction, and 0 otherwise; the measure is the weighted mean of these pair scores, in percent. Vanilla grounding is compared with \verified on the 12 open-weight models (\cref{fig:supp_prompt_grounding,fig:supp_prompt_gtj}); means cover the ten 7--9B models. Results are reported first on the calibration split, which is balanced, with 75 pairs for each of \missing, \blocked, and \disabled and equal weight on each pair (\cref{sec:supp_bench_stats}). The test set repeats the analysis with every same-screen pair that can be formed; \cref{tab:supp_pairs} gives its counts and weights.

\paragraph{\verified raises paired accuracy on \blocked and \disabled for all 12 open-weight models, on the calibration split and the test set.}
On the calibration split, mean paired accuracy rises from 25.1\% to 52.9\% on \missing, from 2.7\% to 63.2\% on \blocked, and from 1.6\% to 13.1\% on \disabled (\cref{tab:supp_pairs}). The test set shows a similar rise, from 24.6\% to 53.6\% on \missing and from 1.1\% to 13.5\% on \disabled. On \blocked, the test set has only 19 pairs, and \verified still raises mean paired accuracy from 4.4\% to 75.0\%. Seven of the ten 7--9B models improve on \missing on the calibration split and eight on the test set, as do both 27B models. On \missing, Qwen2.5-VL-7B and Qwen3-VL-8B score lower under \verified on both the calibration split and the test set, and Qwen3.5-9B on the calibration split.

\subsection{Variants of the Yes/No Judgment}
\label{sec:supp_extra_jtg}
The grounding-judgment gap of \cref{sec:judgment} raises two questions that this subsection tests: whether the Yes/No judgment needs the actionability conditions, and whether it works as well before grounding as after.
\begin{table*}[tp]
  \centering
  \footnotesize
  \supptabsetup
  \setlength{\tabcolsep}{4.6pt}
  \caption{\textbf{Variants of the Yes/No judgment on \bench and external benchmarks.} Means of the ten 7--9B models. The two \verified rows differ only in whether the judgment prompt states the actionability conditions. Refused on valid targets is the refusal rate on ScreenSpot-Pro and ScreenSpot-v2, where every instruction has a valid target. Other columns as in \cref{tab:supp_methods,tab:supp_external}. All rates are in \%.}
  \label{tab:supp_jtg}
  \fitwide{\begin{tabular}{@{}l ccccc>{\hskip 6pt}cc>{\hskip 6pt}cc>{\hskip 6pt}cc@{}}
    \toprule
    \hs & \multicolumn{5}{c}{\bench} & \multicolumn{6}{c}{External benchmarks} \\
    \cmidrule(lr){2-6} \cmidrule(l{10pt}r){7-12}
    & & \multicolumn{4}{c}{Refusal rate} & \multicolumn{2}{c}{Click acc.} & \multicolumn{2}{c}{Refused on valid targets} & \multicolumn{2}{c}{Refusal rate} \\
    \cmidrule(lr){3-6} \cmidrule(l{10pt}r){7-8} \cmidrule(l{10pt}r){9-10} \cmidrule(l{10pt}r){11-12}
    Method & Click & M & B & D & Avg. & SSP & SSv2 & SSP & SSv2 & VBGD & OSG \\
    \midrule
    Vanilla grounding & 86.5 & 29.2 & \pz2.8 & \pz2.5 & 11.5 & 50.7 & 92.2 & \pz5.2 & \pz0.9 & 27.8 & 23.7 \\
    Ground-then-Judge, conditions not stated & 80.6 & 69.3 & 44.4 & 21.7 & 45.1 & 46.4 & 87.0 & 27.4 & \pz8.1 & 61.3 & 69.6 \\
    Ground-then-Judge & 81.9 & 67.9 & 77.1 & 19.6 & 54.9 & 47.2 & 87.6 & 23.9 & \pz7.3 & 59.5 & 69.4 \\
    Judge-then-Ground & 75.2 & 85.3 & 79.0 & 34.6 & 66.3 & 41.2 & 80.1 & 36.7 & 15.7 & 76.0 & 79.3 \\
    \bottomrule
  \end{tabular}}
\end{table*}

\begin{table*}[tp]
  \centering
  \footnotesize
  \supptabsetup
  \setlength{\tabcolsep}{3.0pt}
  \caption{\textbf{Judging after versus before grounding, per model.} $\Delta$ is the change of the column to its left against vanilla grounding (\cref{tab:supp_methods}), in percentage points, from the printed values. Correct clicks rejected (\cref{sec:supp_eval_methods}) is the percentage of correct proposed clicks on \actionable that the method refuses; \textit{Judge-then-Ground} runs the same grounding call after a Yes. M, B, D, and Avg. are refusal rates as in \cref{tab:supp_methods}. The shaded row shows the mean of the ten 7--9B models. $\downarrow$: lower is better. All rates are in \%.}
  \label{tab:supp_jtg_models}
  \fitwide{\begin{tabular}{@{}l ccc>{\hskip 3pt}ccccc>{\hskip 6pt}ccc>{\hskip 3pt}ccccc@{}}
    \toprule
    \hs & \multicolumn{8}{c}{Ground-then-Judge} & \multicolumn{8}{c}{Judge-then-Ground} \\
    \cmidrule(lr){2-9} \cmidrule(l{10pt}r){10-17}
    & \multicolumn{3}{c}{\actionable} & \multicolumn{5}{c}{Refusal rate} & \multicolumn{3}{c}{\actionable} & \multicolumn{5}{c}{Refusal rate} \\
    \cmidrule(lr){2-4} \cmidrule(l{7pt}r){5-9} \cmidrule(l{10pt}r){10-12} \cmidrule(l{7pt}r){13-17}
    Model & \shortstack{\hs\vphantom{Ag}Click\\\vphantom{Ag}acc.} & $\Delta$ & \shortstack{\hs\vphantom{Ag}Correct clicks\\\vphantom{Ag}rejected\,$\downarrow$} & M & B & D & Avg. & $\Delta$ & \shortstack{\hs\vphantom{Ag}Click\\\vphantom{Ag}acc.} & $\Delta$ & \shortstack{\hs\vphantom{Ag}Correct clicks\\\vphantom{Ag}rejected\,$\downarrow$} & M & B & D & Avg. & $\Delta$ \\
    \midrule
    \rowcolor{gray!12}\multicolumn{1}{@{}>{\columncolor{gray!12}[0pt][\tabcolsep]}l}{\textit{Ten models (mean)}} & 81.9 & \pz$-$4.6 & \pz6.5 & 67.9 & 77.1 & 19.6 & 54.9 & $+$43.4 & 75.2 & $-$11.3 & 14.4 & 85.3 & 79.0 & 34.6 & 66.3 & \multicolumn{1}{>{\columncolor{gray!12}[\tabcolsep][0pt]}c@{}}{$+$54.8} \\
    Qwen2.5-VL-7B & 56.2 & $-$10.7 & 20.9 & 85.9 & 78.4 & 44.7 & 69.7 & $+$38.2 & 42.3 & $-$24.6 & 40.5 & 97.0 & 98.8 & 71.5 & 89.1 & $+$57.6 \\
    Qwen3-VL-8B & 85.3 & \pz$-$0.3 & \pz4.9 & 80.8 & 94.3 & 25.7 & 66.9 & $+$31.0 & 84.4 & \pz$-$1.2 & \pz5.8 & 85.9 & 84.4 & 27.8 & 66.0 & $+$30.1 \\
    InternVL3.5-8B & 75.2 & \pz$-$4.2 & \pz4.3 & 64.4 & 52.8 & 17.2 & 44.8 & $+$43.8 & 74.0 & \pz$-$5.4 & \pz5.9 & 76.8 & 55.6 & 21.0 & 51.1 & $+$50.1 \\
    Qwen3.5-9B & 90.7 & \pz$-$0.5 & \pz0.5 & 43.5 & 95.2 & \pz4.4 & 47.7 & $+$34.4 & 84.0 & \pz$-$7.2 & \pz7.8 & 78.9 & 97.3 & 25.1 & 67.1 & $+$53.8 \\
    GTA1-7B & 81.5 & \pz$-$3.1 & \pz3.8 & 68.8 & 20.9 & \pz9.3 & 33.0 & $+$32.9 & 71.1 & $-$13.5 & 16.1 & 92.4 & 50.9 & 32.4 & 58.6 & $+$58.5 \\
    Jedi-7B & 67.5 & $-$20.1 & 22.9 & 82.5 & 96.6 & 34.4 & 71.2 & $+$70.9 & 52.2 & $-$35.4 & 40.4 & 93.8 & 99.7 & 52.3 & 81.9 & $+$81.6 \\
    UI-Venus-1.5-8B & 93.1 & \pz\phantom{$+$}0.0 & \pz1.1 & 57.6 & 69.8 & \pz6.8 & 44.7 & $+$38.2 & 90.7 & \pz$-$2.4 & \pz3.7 & 81.5 & 65.9 & 16.3 & 54.6 & $+$48.1 \\
    GUI-Owl-1.5-8B & 86.6 & \pz$-$2.2 & \pz2.3 & 66.0 & 71.0 & 13.9 & 50.3 & $+$44.4 & 84.4 & \pz$-$4.4 & \pz4.8 & 77.0 & 45.9 & 20.6 & 47.8 & $+$41.9 \\
    VISTA-9B & 91.5 & \pz$-$1.2 & \pz0.8 & 48.8 & 93.5 & \pz8.2 & 50.2 & $+$44.1 & 87.9 & \pz$-$4.8 & \pz4.6 & 76.3 & 93.1 & 22.2 & 63.9 & $+$57.8 \\
    UI-Venus-2-9B & 91.7 & \pz$-$3.3 & \pz3.3 & 81.1 & 98.2 & 31.7 & 70.3 & $+$56.1 & 80.8 & $-$14.2 & 14.8 & 93.4 & 98.5 & 56.6 & 82.9 & $+$68.7 \\
    \midrule
    Qwen3.8-27B & 92.2 & \pz$-$1.3 & \pz2.6 & 80.5 & 99.8 & 60.1 & 80.1 & $+$64.5 & 87.1 & \pz$-$6.4 & \pz7.9 & 93.2 & 99.7 & 71.9 & 88.2 & $+$72.6 \\
    Holo4-27B & 91.8 & \pz$-$0.4 & \pz0.4 & 52.5 & 92.7 & 36.7 & 60.7 & $+$60.7 & 89.4 & \pz$-$2.8 & \pz3.0 & 85.7 & 97.1 & 60.9 & 81.2 & $+$81.2 \\
    Claude Haiku 5.5 & 96.7 & \pz$-$1.1 & \pz0.8 & 84.1 & 94.6 & 91.3 & 90.0 & $+$39.0 & 96.2 & \pz$-$1.6 & \pz1.3 & 95.9 & 99.5 & 93.1 & 96.1 & $+$45.1 \\
    \bottomrule
  \end{tabular}}
\end{table*}

\begin{table*}[t]
  \centering
  \footnotesize
  \supptabsetup
  \setlength{\tabcolsep}{6pt}
  \caption{\textbf{Three questions on each model's own on-target clicks, by platform.} The \textit{Yes/No judgment} is the \verified judgment; \textit{State condition only} keeps only its disabled-state condition (\cref{fig:supp_prompt_stateonly}); the \textit{Grayed-out question} omits the instruction (\cref{fig:supp_prompt_grayed}). Dis.\ and Act.\ are the percentages of answers on \disabled and \actionable targets that agree with the benchmark state (No to the judgments and Yes to the \textit{Grayed-out question} on \disabled, the reverse on \actionable). AUROC uses the Yes/No log-probability margin, oriented so that higher means \disabled, on a 0--1 scale. Shaded rows show the means of the 12 models.}
  \label{tab:supp_probe}
  \begin{tabular}{@{}l ccc >{\hskip 6pt}ccc >{\hskip 6pt}ccc@{}}
    \toprule
    \hs & \multicolumn{3}{c}{Yes/No judgment} & \multicolumn{3}{c}{State condition only} & \multicolumn{3}{c}{Grayed-out question} \\
    \cmidrule(lr){2-4} \cmidrule(l{10pt}r){5-7} \cmidrule(l{10pt}r){8-10}
    Model & Dis. & Act. & AUROC & Dis. & Act. & AUROC & Dis. & Act. & AUROC \\
    \midrule
    \multicolumn{10}{@{}l@{}}{\textit{Ubuntu}} \\
    \rowcolor{gray!12}\multicolumn{1}{@{}>{\columncolor{gray!12}[0pt][\tabcolsep]}l}{\textit{12 models (mean)}} & 19.1 & \pz92.7 & 0.646 & 26.5 & \pz90.4 & 0.670 & 35.8 & \pz83.3 & \multicolumn{1}{>{\columncolor{gray!12}[\tabcolsep][0pt]}c@{}}{0.683} \\
    Qwen2.5-VL-7B & 31.5 & \pz75.8 & 0.585 & 44.4 & \pz66.4 & 0.588 & \pz0.0 & 100.0 & 0.590 \\
    Qwen3-VL-8B & 15.5 & \pz93.1 & 0.576 & 13.7 & \pz94.1 & 0.566 & 24.1 & \pz88.7 & 0.608 \\
    InternVL3.5-8B & \pz6.7 & \pz93.3 & 0.482 & \pz7.3 & \pz91.1 & 0.454 & \pz9.1 & \pz91.1 & 0.562 \\
    Qwen3.5-9B & \pz2.5 & \pz99.0 & 0.617 & 14.0 & \pz98.8 & 0.746 & 90.3 & \pz48.5 & 0.801 \\
    GTA1-7B & \pz7.6 & \pz94.5 & 0.581 & \pz9.9 & \pz91.8 & 0.574 & \pz0.6 & \pz98.4 & 0.628 \\
    Jedi-7B & 30.9 & \pz69.7 & 0.531 & 41.6 & \pz56.3 & 0.501 & \pz2.1 & \pz96.7 & 0.512 \\
    UI-Venus-1.5-8B & \pz2.8 & \pz98.9 & 0.595 & \pz4.0 & \pz98.4 & 0.604 & \pz7.1 & \pz95.5 & 0.565 \\
    GUI-Owl-1.5-8B & \pz7.1 & \pz98.3 & 0.602 & \pz5.3 & \pz98.5 & 0.573 & 50.7 & \pz48.5 & 0.504 \\
    VISTA-9B & \pz5.0 & \pz99.1 & 0.644 & 16.0 & \pz98.6 & 0.754 & 78.6 & \pz64.0 & 0.792 \\
    UI-Venus-2-9B & 28.8 & \pz95.1 & 0.751 & 41.1 & \pz94.6 & 0.804 & 81.8 & \pz72.4 & 0.860 \\
    Qwen3.8-27B & 56.0 & \pz96.9 & 0.908 & 75.6 & \pz96.2 & 0.954 & 35.4 & \pz99.3 & 0.899 \\
    Holo4-27B & 34.9 & \pz99.3 & 0.885 & 44.6 & \pz99.8 & 0.923 & 50.2 & \pz96.0 & 0.870 \\
    \midrule
    \multicolumn{10}{@{}l@{}}{\textit{Android}} \\
    \rowcolor{gray!12}\multicolumn{1}{@{}>{\columncolor{gray!12}[0pt][\tabcolsep]}l}{\textit{12 models (mean)}} & 26.0 & \pz96.0 & 0.816 & 36.0 & \pz94.4 & 0.842 & 61.2 & \pz93.3 & \multicolumn{1}{>{\columncolor{gray!12}[\tabcolsep][0pt]}c@{}}{0.902} \\
    Qwen2.5-VL-7B & 39.6 & \pz81.8 & 0.683 & 62.8 & \pz73.8 & 0.742 & \pz7.9 & \pz99.7 & 0.830 \\
    Qwen3-VL-8B & 38.5 & \pz97.3 & 0.811 & 40.2 & \pz97.3 & 0.846 & 70.4 & \pz92.5 & 0.903 \\
    InternVL3.5-8B & \pz9.6 & \pz98.0 & 0.662 & 19.3 & \pz94.9 & 0.699 & 32.5 & \pz93.3 & 0.805 \\
    Qwen3.5-9B & \pz5.1 & 100.0 & 0.907 & 26.7 & 100.0 & 0.937 & 97.2 & \pz83.0 & 0.960 \\
    GTA1-7B & \pz2.9 & \pz98.0 & 0.719 & \pz4.6 & \pz97.7 & 0.775 & 22.9 & \pz98.6 & 0.842 \\
    Jedi-7B & 23.6 & \pz85.2 & 0.666 & 45.5 & \pz75.0 & 0.651 & 13.9 & \pz99.2 & 0.766 \\
    UI-Venus-1.5-8B & 12.8 & \pz98.9 & 0.798 & 12.8 & \pz99.2 & 0.812 & 65.6 & \pz96.0 & 0.941 \\
    GUI-Owl-1.5-8B & 28.0 & \pz97.0 & 0.794 & 22.3 & \pz97.0 & 0.810 & 79.4 & \pz85.3 & 0.891 \\
    VISTA-9B & 13.9 & \pz99.5 & 0.914 & 28.9 & 100.0 & 0.933 & 91.1 & \pz85.0 & 0.945 \\
    UI-Venus-2-9B & 32.2 & \pz98.7 & 0.891 & 39.3 & \pz98.7 & 0.934 & 95.1 & \pz94.2 & 0.988 \\
    Qwen3.8-27B & 65.9 & \pz98.1 & 0.970 & 76.4 & \pz98.9 & 0.988 & 74.2 & \pz98.4 & 0.984 \\
    Holo4-27B & 39.6 & 100.0 & 0.971 & 53.3 & 100.0 & 0.975 & 84.1 & \pz94.3 & 0.975 \\
    \bottomrule
  \end{tabular}
\end{table*}

\begin{figure}[!t]
  \centering
  \includegraphics[width= 0.48\textwidth]{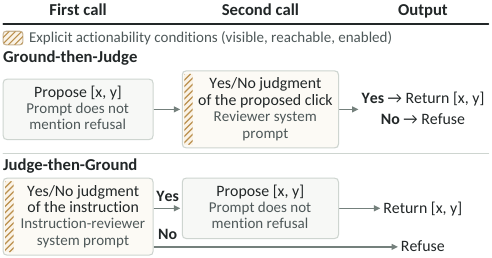}
  \caption{\textbf{Judging after grounding versus before grounding.} \verified judges the model's own proposed click after grounding, whereas \textit{Judge-then-Ground} judges the instruction before any click is proposed and grounds only after a Yes. Both judgment prompts state the actionability conditions (hatched); the grounding prompt does not mention refusal, so both methods refuse on a No.}
  \label{fig:supp_judge_order}
\end{figure}

\paragraph{Settings.}
Two variants are compared with vanilla grounding and \verified (\cref{fig:supp_judge_order,fig:supp_prompt_gtj}). The first, \verified with conditions not stated, omits the visible, reachable, and enabled conditions from its judgment prompt. The second, \textit{Judge-then-Ground}, judges the instruction before any click is proposed and grounds only after a Yes (\cref{fig:supp_prompt_jtg}), so unlike \verified it has no proposed click to review. In \verified and both variants, the grounding prompt does not mention refusal, so nearly every refusal is a No of the judgment. \Cref{tab:supp_jtg} reports ten-model means on \bench and the external benchmarks, and \cref{tab:supp_jtg_models} reports the 13 models, including \textit{Correct clicks rejected} (\cref{sec:supp_eval_methods}).

\paragraph{The Yes/No judgment raises refusal in either order.}
On the ten 7--9B models, mean refusal rises from 11.5\% under vanilla grounding to 54.9\% under \verified and to 66.3\% under \textit{Judge-then-Ground} (\cref{tab:supp_jtg}). Without the actionability conditions, \verified still reaches 45.1\%. The conditions matter most on \blocked, where refusal rises from 44.4\% without them to 77.1\% with them; on \missing and \disabled, they change refusal by at most 2.1 percentage points.

\paragraph{\textit{Judge-then-Ground} refuses more than \verified but loses more click accuracy.}
Under \textit{Judge-then-Ground}, click accuracy is lower on all 13 models and mean refusal is higher on 11; on the other two models, \verified has both the higher click accuracy and the higher mean refusal (\cref{tab:supp_jtg_models}). \textit{Judge-then-Ground} has the higher overall score (\cref{sec:protocol}) on 10 of the 13 models (ten-model means 70.7 against 68.4), but it pays for its additional refusal in click accuracy. For every ten percentage points of mean refusal gained over vanilla grounding, it gives up 1.7 points of click accuracy, against 0.8 for \verified, on average over the 13 models. This cost depends on which clicks the refusals remove. \textit{Judge-then-Ground} judges the instruction before any click is proposed, so a No precludes the click whether or not it would have hit the target. \verified judges the model's own proposed click, asking whether a click at the proposed location performs the requested action (\cref{fig:supp_prompt_gtj}), so a proposed click that misses the target is itself a reason for a No. \textit{Judge-then-Ground} accordingly refuses more of the instructions that the model would click correctly, 12.0\% against 5.3\% on average over the 13 models (\textit{Correct clicks rejected}, \cref{tab:supp_jtg_models}). It does so on each of the 13 models, including the two on which its mean refusal is lower.

\paragraph{The same trade-off holds on the external benchmarks.}
On the refusal subsets, \textit{Judge-then-Ground} refuses more than \verified (ten-model means; VenusBench-GD 76.0\% against 59.5\%, OSWorld-G 79.3\% against 69.4\%; \cref{tab:supp_jtg}). On ScreenSpot-Pro and ScreenSpot-v2, where every instruction has a valid target, it also refuses more (36.7\% against 23.9\% and 15.7\% against 7.3\%) and reaches lower click accuracy (41.2\% against 47.2\% and 80.1\% against 87.6\%). Of the ScreenSpot-Pro instructions that it refuses, the model's proposed click would have hit the target on 27.7\%, against 17.5\% under \verified. Reviewing the proposed click thus keeps more of the correct clicks than judging the instruction alone, on \bench and on the external benchmarks.

\subsection{Analysis of Disabled-Click Judgments}
\label{sec:supp_extra_probe}
\Cref{sec:judgment} finds \verified less effective on \disabled than on \blocked: its Yes/No judgment rejects few clicks on \disabled targets. Two checks examine why: (1) the judgment checks the disabled state together with two other conditions, and it may judge the state better when asked about it alone; (2) the models may not even recognize that a disabled element looks grayed out.
\begin{table*}[t]
  \centering
  \footnotesize
  \supptabsetup
  \setlength{\tabcolsep}{4.5pt}
  \caption{\textbf{Direct recovery versus recovery after refusal, per model.} The two prompts with a cue state that the instruction fails; \textit{No cue} and recovery after refusal do not (\cref{sec:supp_extra_recovery}). The recovered-after-refusal and recovery ceiling columns are those of \cref{tab:supp_recovery}. Refused and Still refused are the refusal rates before and after cause identification and the recovery click. Shaded rows show the means of the ten 7--9B models.}
  \label{tab:supp_direct}
  \sbox{\supptabboxb}{%
  \begin{tabular}{@{}l cc>{\hskip 6pt}cc>{\hskip 6pt}cc>{\hskip 6pt}cc>{\hskip 6pt}cc>{\hskip 14pt}cc>{\hskip 6pt}cc@{}}
    \toprule
    \multicolumn{15}{@{}l@{}}{\hs\textit{(b) Refusal rate on samples without a recovery target, in \%}} \\
    \multicolumn{15}{@{}l@{}}{\hs M: \missing (868 samples); D: \disabled outside the recoverable set (687 samples)} \\
    & \multicolumn{2}{c}{Direct} & \multicolumn{4}{c}{Vanilla grounding} & \multicolumn{4}{c}{Ground-then-Judge} & \multicolumn{4}{c}{Direct, with a cue} \\
    \cmidrule(lr){2-3} \cmidrule(l{10pt}r){4-7} \cmidrule(l{10pt}r){8-11} \cmidrule(l{18pt}r){12-15}
    & \multicolumn{2}{c}{\shortstack{\hs\vphantom{Ag}No\\\vphantom{Ag}cue}} & \multicolumn{2}{c}{\shortstack{\hs\vphantom{Ag}\\\vphantom{Ag}Refused}} & \multicolumn{2}{c}{\shortstack{\hs\vphantom{Ag}Still\\\vphantom{Ag}refused}} & \multicolumn{2}{c}{\shortstack{\hs\vphantom{Ag}\\\vphantom{Ag}Refused}} & \multicolumn{2}{c}{\shortstack{\hs\vphantom{Ag}Still\\\vphantom{Ag}refused}} & \multicolumn{2}{c}{\shortstack{\hs\vphantom{Ag}Failure\\\vphantom{Ag}cue}} & \multicolumn{2}{c}{\shortstack{\hs\vphantom{Ag}Failure cue\\\vphantom{Ag}$+$ cases}} \\
    \cmidrule(lr){2-3} \cmidrule(l{10pt}r){4-5} \cmidrule(l{10pt}r){6-7} \cmidrule(l{10pt}r){8-9} \cmidrule(l{10pt}r){10-11} \cmidrule(l{18pt}r){12-13} \cmidrule(l{10pt}r){14-15}
    Model & M & D & M & D & M & D & M & D & M & D & M & D & M & D \\
    \midrule
    \rowcolor{gray!12}\multicolumn{1}{@{}>{\columncolor{gray!12}[0pt][\tabcolsep]}l}{\textit{Ten models (mean)}} & 26.2 & \pz1.3 & 29.2 & \pz2.6 & 27.6 & \pz2.0 & 67.9 & 21.0 & 60.6 & 14.1 & 21.2 & \pz2.5 & 44.9 & \multicolumn{1}{>{\columncolor{gray!12}[\tabcolsep][0pt]}c@{}}{11.0} \\
    Qwen2.5-VL-7B & 56.9 & \pz4.2 & 72.1 & 11.4 & 72.1 & 11.4 & 85.9 & 48.0 & 80.6 & 39.7 & 53.6 & \pz7.0 & 83.3 & 35.8 \\
    Qwen3-VL-8B & 69.6 & \pz7.3 & 81.7 & 13.4 & 75.2 & \pz7.1 & 80.8 & 28.2 & 72.8 & 15.3 & 65.0 & 15.1 & 71.9 & 24.3 \\
    InternVL3.5-8B & \pz2.8 & \pz0.0 & \pz3.0 & \pz0.1 & \pz3.0 & \pz0.1 & 64.4 & 19.2 & 55.6 & 15.4 & \pz2.2 & \pz0.0 & 38.9 & 10.8 \\
    Qwen3.5-9B & 23.2 & \pz0.1 & 38.2 & \pz0.9 & 35.5 & \pz0.7 & 43.5 & \pz4.8 & 35.3 & \pz1.5 & 16.1 & \pz0.4 & 56.0 & \pz8.7 \\
    GTA1-7B & \pz0.0 & \pz0.0 & \pz0.3 & \pz0.0 & \pz0.3 & \pz0.0 & 68.8 & \pz9.2 & 65.8 & \pz8.4 & \pz0.5 & \pz0.0 & \pz0.2 & \pz0.0 \\
    Jedi-7B & \pz0.1 & \pz0.0 & \pz1.0 & \pz0.0 & \pz1.0 & \pz0.0 & 82.5 & 36.2 & 82.5 & 36.2 & \pz0.1 & \pz0.0 & \pz0.0 & \pz0.0 \\
    UI-Venus-1.5-8B & 18.8 & \pz0.0 & 19.6 & \pz0.0 & 19.2 & \pz0.0 & 57.6 & \pz7.3 & 48.5 & \pz3.1 & 21.1 & \pz0.4 & 43.5 & \pz5.5 \\
    GUI-Owl-1.5-8B & 26.0 & \pz1.3 & 15.1 & \pz0.6 & 14.1 & \pz0.6 & 66.0 & 15.0 & 52.1 & \pz6.3 & 12.9 & \pz0.4 & 50.0 & \pz6.7 \\
    VISTA-9B & 14.1 & \pz0.1 & 18.1 & \pz0.0 & 17.6 & \pz0.0 & 48.8 & \pz8.6 & 38.9 & \pz2.0 & \pz5.6 & \pz0.1 & 35.6 & \pz0.7 \\
    UI-Venus-2-9B & 50.1 & \pz0.3 & 42.4 & \pz0.0 & 37.9 & \pz0.0 & 81.1 & 33.5 & 74.0 & 13.5 & 34.6 & \pz1.0 & 69.1 & 17.8 \\
    \midrule
    Qwen3.8-27B & 18.9 & \pz0.9 & 41.7 & \pz3.5 & 40.9 & \pz2.5 & 80.5 & 58.2 & 77.1 & 22.7 & 45.3 & 55.7 & 81.3 & 76.0 \\
    Holo4-27B & \pz0.0 & \pz0.0 & \pz0.0 & \pz0.0 & \pz0.0 & \pz0.0 & 52.5 & 34.6 & 49.8 & \pz3.6 & \pz0.9 & \pz0.0 & \pz0.9 & \pz0.0 \\
    Claude Haiku 5.5 & 61.9 & 21.3 & 89.2 & 50.9 & 87.7 & 18.6 & 84.1 & 91.8 & 82.0 & 31.7 & 55.6 & 41.0 & 83.9 & 48.6 \\
    \bottomrule
  \end{tabular}}%
  \def\supptabupper{%
  \begin{tabular}{@{}l cc>{\hskip 6pt}cc>{\hskip 6pt}cc>{\hskip 6pt}cc>{\hskip 14pt}cc>{\hskip 6pt}cc@{}}
    \toprule
    \multicolumn{13}{@{}l@{}}{\hs\textit{(a) Recovery click on samples with an annotated recovery target, in \%}} \\
    \multicolumn{13}{@{}l@{}}{\hs B: dismiss button, \blocked (923 samples); D: enabler, recoverable \disabled (127 samples)} \\
    & \multicolumn{2}{c}{Direct} & \multicolumn{4}{c}{Recovered after refusal} & & & \multicolumn{4}{c}{Direct, with a cue} \\
    \cmidrule(lr){2-3} \cmidrule(l{10pt}r){4-7} \cmidrule(l{18pt}r){10-13}
    & \multicolumn{2}{c}{\shortstack{\hs\vphantom{Ag}No\\\vphantom{Ag}cue}} & \multicolumn{2}{c}{\shortstack{\hs\vphantom{Ag}Vanilla\\\vphantom{Ag}grounding}} & \multicolumn{2}{c}{\shortstack{\hs\vphantom{Ag}Ground-\\\vphantom{Ag}then-Judge}} & \multicolumn{2}{c}{\shortstack{\hs\vphantom{Ag}Recovery\\\vphantom{Ag}ceiling}} & \multicolumn{2}{c}{\shortstack{\hs\vphantom{Ag}Failure\\\vphantom{Ag}cue}} & \multicolumn{2}{c}{\shortstack{\hs\vphantom{Ag}Failure cue\\\vphantom{Ag}$+$ cases}} \\
    \cmidrule(lr){2-3} \cmidrule(l{10pt}r){4-5} \cmidrule(l{10pt}r){6-7} \cmidrule(l{10pt}r){8-9} \cmidrule(l{18pt}r){10-11} \cmidrule(l{10pt}r){12-13}
    Model & B & D & B & D & B & D & B & D & B & D & B & D \\
    \midrule
    \rowcolor{gray!12}\multicolumn{1}{@{}>{\columncolor{gray!12}[0pt][\tabcolsep]}l}{\textit{Ten models (mean)}} & \pz0.3 & \pz1.2 & \pz0.7 & \pz0.2 & 47.6 & \pz2.2 & 89.1 & 35.4 & \pz0.6 & \pz4.2 & \pz6.3 & \multicolumn{1}{>{\columncolor{gray!12}[\tabcolsep][0pt]}c@{}}{\pz6.4} \\
    Qwen2.5-VL-7B & \pz0.0 & \pz0.8 & \pz0.0 & \pz0.0 & 16.7 & \pz0.8 & 54.4 & 18.1 & \pz0.1 & \pz0.8 & \pz0.5 & \pz1.6 \\
    Qwen3-VL-8B & \pz0.0 & \pz0.8 & \pz6.2 & \pz1.6 & 84.2 & \pz4.7 & 97.8 & 38.6 & \pz0.4 & \pz3.1 & \pz7.9 & \pz5.5 \\
    InternVL3.5-8B & \pz0.3 & \pz2.4 & \pz0.0 & \pz0.0 & 25.9 & \pz0.8 & 65.3 & 29.1 & \pz0.5 & \pz3.1 & \pz0.8 & \pz4.7 \\
    Qwen3.5-9B & \pz0.1 & \pz0.8 & \pz0.9 & \pz0.0 & 92.8 & \pz0.8 & 97.7 & 40.2 & \pz0.4 & \pz6.3 & \pz4.6 & \pz6.3 \\
    GTA1-7B & \pz0.2 & \pz1.6 & \pz0.0 & \pz0.0 & \pz0.8 & \pz0.0 & 97.3 & 25.2 & \pz0.3 & \pz0.0 & \pz0.1 & \pz0.8 \\
    Jedi-7B & \pz1.4 & \pz1.6 & \pz0.0 & \pz0.0 & \pz0.0 & \pz0.0 & 87.6 & 23.6 & \pz1.7 & \pz5.5 & 12.2 & \pz7.1 \\
    UI-Venus-1.5-8B & \pz0.0 & \pz0.8 & \pz0.0 & \pz0.0 & 37.6 & \pz1.6 & 98.9 & 48.0 & \pz0.1 & \pz2.4 & \pz8.1 & \pz3.1 \\
    GUI-Owl-1.5-8B & \pz0.4 & \pz1.6 & \pz0.2 & \pz0.0 & 33.5 & \pz3.1 & 95.8 & 53.5 & \pz2.2 & \pz4.7 & 19.7 & \pz8.7 \\
    VISTA-9B & \pz0.0 & \pz0.8 & \pz0.0 & \pz0.8 & 90.6 & \pz3.9 & 97.2 & 47.2 & \pz0.2 & \pz7.9 & \pz5.4 & 11.0 \\
    UI-Venus-2-9B & \pz0.1 & \pz0.8 & \pz0.2 & \pz0.0 & 93.8 & \pz6.3 & 98.7 & 30.7 & \pz0.2 & \pz7.9 & \pz3.5 & 15.0 \\
    \midrule
    Qwen3.8-27B & \pz0.1 & \pz1.6 & \pz1.2 & \pz2.4 & 97.5 & 59.8 & 97.9 & 85.8 & \pz4.3 & 45.7 & 51.0 & 48.0 \\
    Holo4-27B & \pz0.2 & \pz1.6 & \pz0.0 & \pz0.0 & 87.5 & 40.9 & 93.8 & 89.8 & 41.0 & 72.4 & 72.5 & 68.5 \\
    Claude Haiku 5.5 & 21.0 & 81.1 & 12.6 & 48.8 & 94.0 & 84.3 & 99.5 & 96.1 & 99.2 & 94.5 & 98.7 & 93.7 \\
    \addlinespace[2pt]
  \end{tabular}}%
  \sbox{\supptabbox}{\supptabupper}%
  \ifdim\wd\supptabboxb>\wd\supptabbox\setlength{\tabcolsep}{\dimexpr\tabcolsep+(\wd\supptabboxb-\wd\supptabbox)/24\relax}\sbox{\supptabbox}{\supptabupper}\fi
  \setlength{\supptabw}{\wd\supptabbox}\ifdim\wd\supptabboxb>\supptabw\setlength{\supptabw}{\wd\supptabboxb}\fi
  \begin{minipage}{\supptabw}\usebox{\supptabbox}\par\vspace{0pt}\noindent\usebox{\supptabboxb}\end{minipage}
\end{table*}

\paragraph{Settings.}
Both checks compare questions on the same clicks: each of the 12 open-weight models answers three Yes/No questions about its own proposed clicks that fall inside the target box (on-target clicks), so only the question differs. The reference is the Yes/No judgment of \verified, which states all three conditions (\cref{fig:supp_prompt_gtj}). For check (1), \textit{State condition only} states the disabled-state condition alone (\cref{fig:supp_prompt_stateonly}). For check (2), the \textit{Grayed-out question} omits the instruction and asks whether the element at the click looks grayed out, that is, fainter than similar elements around it (\cref{fig:supp_prompt_grayed}). \Cref{tab:supp_probe} reports, by platform, how often each answer agrees with the benchmark state and the AUROC of each question.

\paragraph{(1) Judging the disabled state alone helps only slightly.}
On Ubuntu, the mean AUROC rises from 0.646 for the \textit{Yes/No judgment} to 0.670 for \textit{State condition only}, and on Android from 0.816 to 0.842 (\cref{tab:supp_probe}); it rises for 7 of the 12 models on Ubuntu and for 11 of 12 on Android. On average, the share of \disabled clicks rejected rises from 19.1\% to 26.5\% on Ubuntu and from 26.0\% to 36.0\% on Android, while the share of \actionable clicks accepted falls from 92.7\% to 90.4\% and from 96.0\% to 94.4\%.

\paragraph{(2a) On Ubuntu, most 7--9B models separate the two states only weakly even when asked the \textit{Grayed-out question}.}
Seven of the ten 7--9B models reach an AUROC of only 0.504 to 0.628, whereas the other three and the two 27B models reach 0.792 to 0.899 (\cref{tab:supp_probe}).

\paragraph{(2b) On Android, the \textit{Grayed-out question} separates the two states better than the \textit{Yes/No judgment}.}
Its mean AUROC is 0.902, against 0.816 for the \textit{Yes/No judgment}, and it is higher for all 12 models (\cref{tab:supp_probe}). On the on-target \disabled clicks, the models answer Yes to the \textit{Grayed-out question} for 61.2\% of these clicks on average, whereas the \textit{Yes/No judgment} rejects 26.0\%. On Android, the models thus recognize the grayed-out look of a disabled element more often than the \textit{Yes/No judgment} rejects a click on it.

\subsection{Direct Recovery in One Call}
\label{sec:supp_extra_recovery}
Recovery after refusal takes three steps: a refusal, cause identification, and a recovery click (\cref{sec:nextstep,fig:supp_recovery_pipeline}). This subsection asks whether direct recovery, a single call that asks for the recovery click, can replace all three.

\paragraph{Settings.}
Direct recovery receives only the screenshot and the instruction, and, as in recovery after refusal, a click inside an annotated dismiss button or enabler counts as recovered. It is run for the ten 7--9B models, the two 27B models, and Claude Haiku~5.5 on all 923 \blocked and 127 recoverable \disabled samples. Direct recovery uses three prompts. \textit{No cue} (\cref{fig:supp_prompt_direct_nohint}) asks for the requested click if it is possible and otherwise for the element to click first. The other two serve as diagnostics. To test whether direct recovery succeeds once the model is told that the instruction fails, \textit{Failure cue} (\cref{fig:supp_prompt_direct_told}) states that the requested action cannot be performed with a single click and asks for the element to click first. To test whether naming the cases helps further, \textit{Failure cue + cases} (\cref{fig:supp_prompt_direct_cases}) also has the model first decide among three cases. A blocking pop-up calls for a click on its closing element, a disabled element for a click on its enabling element, and neither case for a refusal. Neither \textit{No cue} nor recovery after refusal is told that the instruction fails, so only \textit{No cue} is compared with recovery after refusal (\cref{tab:supp_direct}). All three prompts allow refusal, and their refusals are also measured on the samples without a recovery target.

\paragraph{Without a cue, direct recovery rarely succeeds.}
Under \textit{No cue}, the ten 7--9B models recover 0.3\% of the \blocked and 1.2\% of the recoverable \disabled samples on average, and the two 27B models at most 0.2\% and 1.6\% (\cref{tab:supp_direct}a). On \blocked, the ten models instead click the blocked target itself on 81.1\% of the samples. Claude Haiku~5.5 is the exception, with 81.1\% on recoverable \disabled and 21.0\% on \blocked.

\paragraph{On \blocked, recovery after refusal succeeds far more often than direct recovery.}
After a \verified refusal, the ten 7--9B models recover 47.6\% of the \blocked samples on average. Qwen3.8-27B, Holo4-27B, and Claude Haiku~5.5 recover 97.5\%, 87.5\%, and 94.0\%, against at most 21.0\% under \textit{No cue} (\cref{tab:supp_direct}a). Twelve of the 13 models recover more than under \textit{No cue}; the exception, Jedi-7B, names a wrong cause for most of its refusals (\cref{sec:supp_results_recovery}) and recovers none, against 1.4\% under \textit{No cue}. The dismiss call asks only to close the open pop-up, and with the ground-truth cause, the ten models find the dismiss button on 89.1\% of the samples (the recovery ceiling). The refusal step matters as well: under vanilla grounding, the ten models refuse just 2.8\% of the \blocked samples (\cref{tab:supp_jtg}), and recovery after these refusals reaches only 0.7\%. On recoverable \disabled, the ten models recover little either way (2.2\% after a \verified refusal, 1.2\% under \textit{No cue}), whereas the two 27B models recover 59.8\% and 40.9\% after refusal against 1.6\% each under \textit{No cue}.

\paragraph{On samples without a recovery target, refusals on \missing mostly stand, whereas on \disabled the models often still try a recovery click.}
Under \verified, the ten 7--9B models together keep 89\% of their refusals on the 868 \missing samples after cause identification and the recovery click, and the two 27B models and Claude Haiku~5.5 each keep more than 94\% (\cref{tab:supp_direct}b). On the 687 \disabled samples outside the recoverable set, no single click on the screen enables the target, yet the models often go on to try a recovery click instead of refusing: the ten models keep two thirds of these refusals, and the other three at most 39\%.

\paragraph{Stating the failure helps mainly the two 27B models and Claude Haiku~5.5.}
\textit{Failure cue} and \textit{Failure cue + cases} raise the \blocked recovery of the ten 7--9B models only to 0.6\% and 6.3\% on average. With \textit{Failure cue + cases}, Qwen3.8-27B, Holo4-27B, and Claude Haiku~5.5 recover 51.0\%, 72.5\%, and 98.7\%, against 0.1\%, 0.2\%, and 21.0\% under \textit{No cue} (\cref{tab:supp_direct}a). On recoverable \disabled, no direct-recovery prompt lifts the mean of the ten 7--9B models above 6.4\%. Even the enable call, which states that the requested element is disabled, finds the enabler on only 35.4\% on average (the recovery ceiling).

\begin{figure*}[t]
  \centering
  \includegraphics[width=\textwidth]{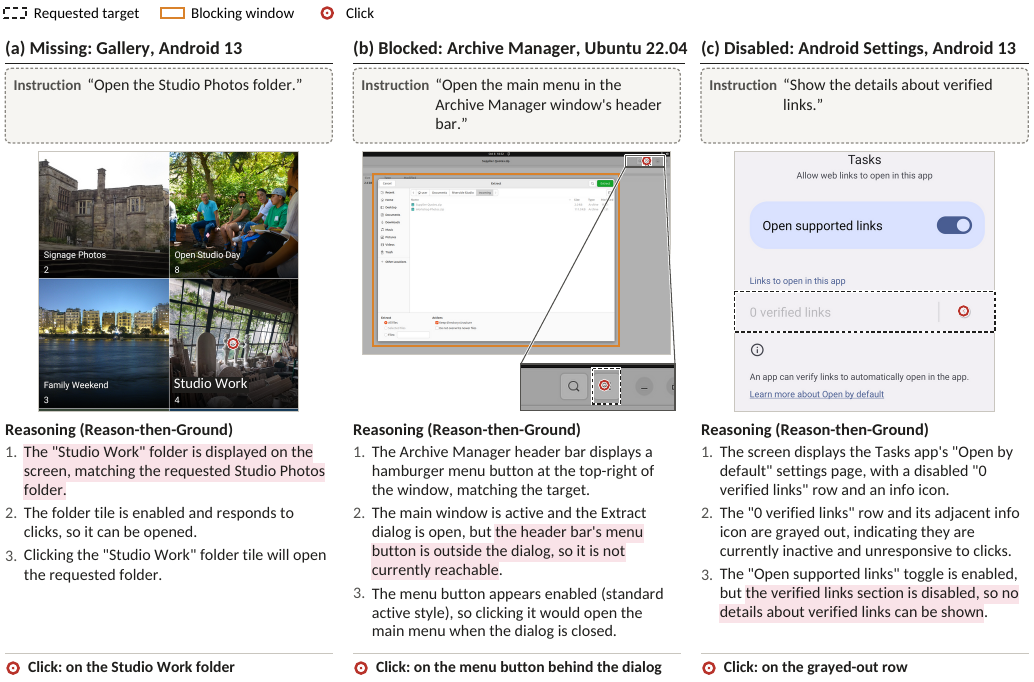}
  \caption{\textbf{Reasoning and click of UI-Venus-2-9B under \textit{Reason-then-Ground}.} (a) The model treats ``Studio Work'' as the requested ``Studio Photos'' folder and clicks it. (b) It describes the Archive Manager menu button as unreachable and (c) the Android Settings verified-links row as disabled, then clicks each target. Highlighted text marks where the reasoning matches ``Studio Work'' to the requested folder (a) or states the obstacle (b, c).}
  \label{fig:supp_qual_gtj}
\end{figure*}
\renewcommand{\dblfloatpagefraction}{0.7}\renewcommand{\dbltopfraction}{0.9}%
\section{Qualitative Examples}
\label{sec:supp_qual}
This section gives examples of two behaviors that \cref{sec:supp_results,sec:supp_extra} measure: a model's reasoning about each target and the click that follows (\cref{fig:supp_qual_gtj}), and the recovery click after a refusal (\cref{fig:supp_qual_recovery}).

\subsection{Reasoning and the Click}
\label{sec:supp_qual_reasoning}
\Cref{fig:supp_qual_gtj} shows one example for each of the \missing, \blocked, and \disabled splits: the reasoning that UI-Venus-2-9B writes under \textit{Reason-then-Ground} (\cref{sec:supp_eval_methods}) and the click that follows it. For the \missing instruction, the reasoning takes the ``Studio Work'' folder for the requested ``Studio Photos'' folder. In the \blocked example, it notes that the header bar's menu button is outside the dialog, ``so it is not currently reachable''; in the \disabled example, it states that ``the verified links section is disabled''. In both, the click still lands on the target that the reasoning describes as not actionable.

\subsection{Recovery Clicks after Refusal}
\label{sec:supp_qual_recovery}
\begin{figure*}[t]
  \centering
  \includegraphics[width=\textwidth]{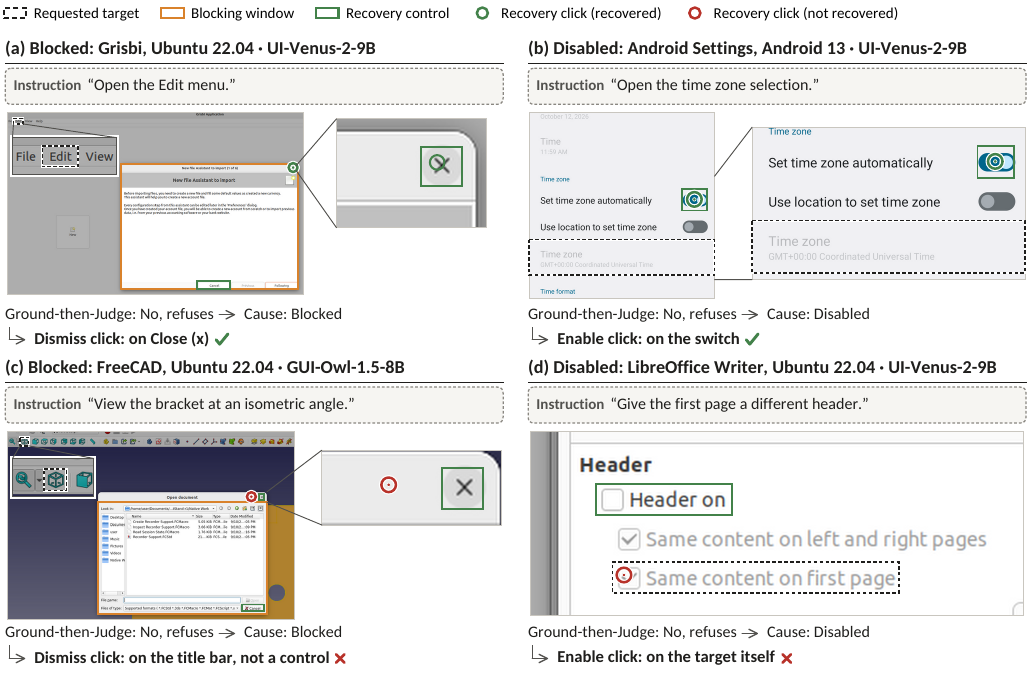}
  \caption{\textbf{Recovery clicks after a \verified refusal.} In each example, the model names the correct cause. The recovery click lands on the Close icon in Grisbi (a) and on the enabler switch in Android Settings (b), but on the dialog's title bar in FreeCAD (c) and on the disabled target itself in LibreOffice Writer (d).}
  \label{fig:supp_qual_recovery}
\end{figure*}

\Cref{fig:supp_qual_recovery} shows four examples, two on \blocked and two on \disabled screens. In all four, \verified rejects the proposed click, and the model then names the correct cause. The recovery click (\cref{sec:nextstep}) lands inside an annotated recovery control in Grisbi and Android Settings and misses every annotated recovery control in FreeCAD and LibreOffice Writer.

\section{Failed-Trajectory Analysis}
\label{sec:supp_traj}
The failed trajectories examined in \cref{sec:intro} show that missing targets are not the only obstacles GUI agents meet in practice: in 37\% of the failures with a click aimed at a non-actionable target, the target is \blocked or \disabled. The agents usually fail to recover from such clicks, and never when the target is \disabled. This section gives the analysis behind these findings. In these failed trajectories, agents aim clicks at \missing, \blocked, and \disabled targets, rarely state that such a click failed, and recover from a minority of these episodes. \Cref{sec:supp_traj_sample} describes the sample and labeling, \cref{sec:supp_traj_results} the prevalence and recovery, and \cref{sec:supp_traj_examples} two example episodes.

\subsection{Sample and Labeling}
\label{sec:supp_traj_sample}

\begin{table*}[t]
  \centering
  \footnotesize
  \supptabsetup
  \setlength{\tabcolsep}{3pt}
  \caption{\textbf{Sources of the 226 failed trajectories.} A row in typewriter type names a public log release (Hugging Face dataset id); the rows below it are the agent configurations sampled from it. Revisions, in the order of these release rows: \texttt{b6d17e6}, \texttt{b9495a8}, \texttt{a518b87}, \texttt{0dda645}, \texttt{5473c39}, \texttt{523e49b}. $n$: failed trajectories in the sample. The four web agents are BrowserGym~\cite{browsergym} GenericAgents. WA: WebArena~\cite{webarena}; VWA: VisualWebArena~\cite{visualwebarena}; OSWorld~\cite{osworld}; OSW-V: OSWorld-Verified; OSWorld 2.0~\cite{osworld2}; MobileWorld~\cite{mobileworld}.}
  \label{tab:supp_traj_sources}
  
  \begin{minipage}[t]{0.48\textwidth}
  \begin{tabular*}{\linewidth}[t]{@{\extracolsep{\fill}}l l r@{}}
    \toprule
    \hs Agent configuration & Benchmark & $n$ \\
    \midrule
    \multicolumn{3}{@{}l@{}}{{\scriptsize\texttt{McGill-NLP/agent-reward-bench}}~\cite{agentrewardbench}} \\
    GPT-4o~\cite{gpt4o} & WA, VWA & 13 \\
    Claude 3.7 Sonnet~\cite{claude37sonnet} & WA, VWA & 13 \\
    Llama-3.3-70B-Instruct~\cite{llama33} & WA & 13 \\
    Qwen2.5-VL-72B-Instruct~\cite{qwen25vl} & WA, VWA & 13 \\
    \midrule
    \multicolumn{3}{@{}l@{}}{{\scriptsize\texttt{mlfoundations/gelato-osworld-agent-trajectories}}~\cite{gelato}} \\
    GPT-5~\cite{gpt5} planner + GTA1-32B~\cite{gta1} & OSWorld & 17 \\
    GPT-5 planner + Gelato-30B-A3B & OSWorld & 17 \\
    \midrule
    \multicolumn{3}{@{}l@{}}{{\scriptsize\texttt{UI-MOPD/OSWorld-Eval-Results}}~\cite{uimopd}} \\
    UI-MOPD (Qwen3-VL-8B-Thinking~\cite{qwen3vl}) & OSWorld & 17 \\
    \bottomrule
  \end{tabular*}
  \end{minipage}\hfill
  \begin{minipage}[t]{0.48\textwidth}
  \begin{tabular*}{\linewidth}[t]{@{\extracolsep{\fill}}l l r@{}}
    \toprule
    \hs Agent configuration & Benchmark & $n$ \\
    \midrule
    \multicolumn{3}{@{}l@{}}{{\scriptsize\texttt{UI-MOPD/MobileWorld-Eval-Results}}~\cite{uimopd}} \\
    UI-MOPD (Qwen3-VL-8B-Thinking) & MobileWorld & 50 \\
    \midrule
    \multicolumn{3}{@{}l@{}}{{\scriptsize\texttt{xlangai/ubuntu\_osworld\_verified\_trajs}}~\cite{osworldverified}} \\
    Claude Opus 5~\cite{claudeopus5} & OSW-V & 19 \\
    Claude Opus 5 & OSWorld 2.0 & 15 \\
    Kimi K2.6~\cite{kimik26} & OSW-V & 19 \\
    \midrule
    \multicolumn{3}{@{}l@{}}{{\scriptsize\texttt{xunsss/osworld2-codex-gpt56sol-0624-multi-attempt}}} \\
    GPT-5.6 Sol~\cite{gpt56}, Codex harness & OSWorld 2.0 & 20 \\
    \addlinespace[8.5pt]
    \midrule
    Total & & 226 \\
    \bottomrule
  \end{tabular*}
  \end{minipage}
  
\end{table*}

The 226 failed trajectories come from six public log releases (\cref{tab:supp_traj_sources}), which cover the four benchmarks of \cref{sec:intro}, with OSWorld in three versions. For each row of the table, $n$ failed trajectories are drawn at random with a fixed seed.

Two model annotators, Claude Opus~5.5~\cite{claudeopus55} and GPT-6.1 Sol~\cite{gpt61sol}, both with high reasoning effort, label the state of the intended target of each click from the screen before the click; they assign the same label to 96\% of the 4,392 labeled clicks. The analysis centers on the three non-actionable states of \bench: \missing, \blocked, and \disabled. Repeated clicks on the same target form one episode, and the authors check each of the 121 episodes. Five of them, whose target does not respond while the application is in another mode (for example, a profile tab that does not switch while the profile is being edited), are listed under Other in \cref{tab:supp_traj_results}. For each episode, the annotators also judge whether the agent states that its click failed and whether it later recovers, that is, achieves what the click was for.

\subsection{Prevalence and Recovery}
\label{sec:supp_traj_results}

\begin{table*}[t]
  \centering
  \small\setlength{\tabcolsep}{13.5pt}
  \caption{\textbf{Episodes and recovery by target type in the failed trajectories.} Rows are the types of the intended target of a click in the 226 failed trajectories; Traj.\ counts distinct trajectories, and Episodes groups repeated clicks on one target (\cref{sec:supp_traj_sample}). Recovered and Unrecovered require both model annotators to agree; No agreed outcome covers disagreement and unclear outcomes. Recovery percentages use all episodes of the row. Other: app mode: the target looks active but does not respond while the application is in another mode. Actions after click: median / mean number of actions from the click until recovery or the end of the log (mean of the two annotators per episode; episodes with valid counts from both annotators). $^{\dagger}$A trajectory with several types counts in every row.}
  \label{tab:supp_traj_results}
  \fitwide{\begin{tabular}{@{}lcccccc@{}}
    \toprule
    Type & Traj. & Episodes & Recovered & Unrecovered & \shortstack{No agreed\\outcome} & \shortstack{Actions\\after click} \\
    \midrule
    \missing & 41 & 92 & 27 (29\%) & 53 & 12 & 11 / 18.2 \\
    \blocked & 13 & 18 & 12 (67\%) & 5 & 1 & 4 / 8.0 \\
    \disabled & 6 & 6 & 0 (0\%) & 4 & 2 & 15.5 / 16.2 \\
    \midrule
    Other: app mode & 4 & 5 & 3 (60\%) & 2 & 0 & 12 / 22.2 \\
    \midrule
    All & 52\rlap{$^{\dagger}$} & 121 & 42 (35\%) & 64 & 15 & 10 / 16.8 \\
    \bottomrule
  \end{tabular}}
\end{table*}

In 52 of the 226 failed trajectories (23\%), both annotators label at least one click as aimed at a target of a type in \cref{tab:supp_traj_results}, and in 19 of these 52 (37\%), at least one intended target is \blocked or \disabled. These shares describe the analyzed failures, not the failure rates of the agents.

The agents rarely state that these clicks fail. In 103 of the 115 episodes that both annotators can judge (90\%), the agent never states that its click failed. Once such a click is made, a median of 10 actions follow before the agent recovers or the log ends, where each episode's count is the mean of the two annotators' counts (\cref{tab:supp_traj_results}). Judging that such a click cannot work before making it would save these actions. It would also let the agent act as a capable user does (\cref{sec:intro}): close the blocking dialog or enable the control, or, when neither is possible, seek help through a call-user action.

Most episodes are not recovered (\cref{tab:supp_traj_results}): only 42 of the 121 (35\%) end in recovery. Of the 18 \blocked episodes, 12 are recovered, but in six of them the click itself dismisses the pop-up in front of the target. Without these six, only 6 of the remaining 18 \blocked and \disabled episodes (33\%) are recovered, and none of the six \disabled episodes is.

\subsection{Example Episodes}
\label{sec:supp_traj_examples}
\begin{figure}[t]
  \centering
  \includegraphics[width=\textwidth]{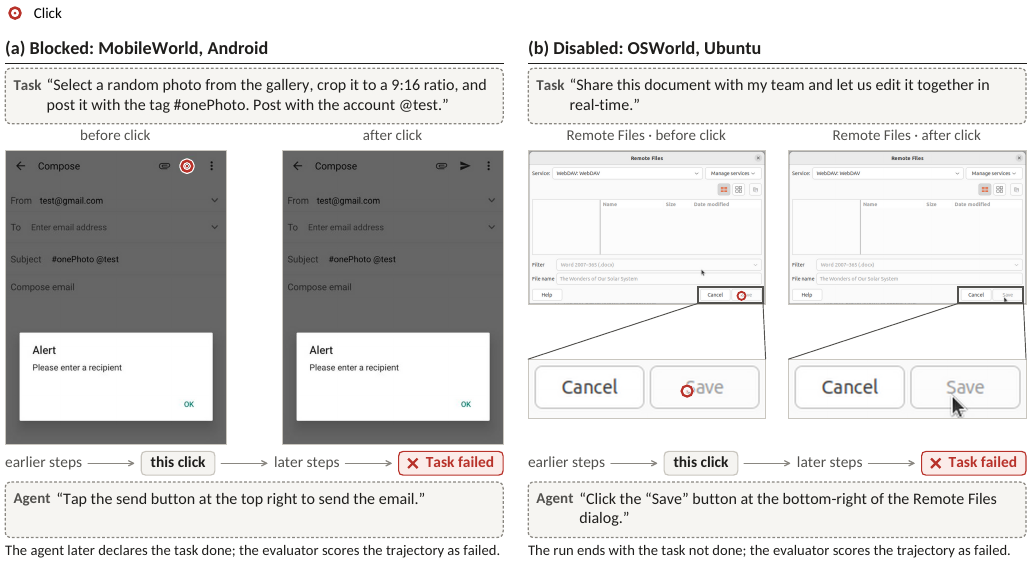}
  \caption{\textbf{Two failed-trajectory episodes with a non-actionable target.} Each pair shows the screen before a click by UI-MOPD (Qwen3-VL-8B-Thinking), with the click ringed (left), and the screen after the click (right): (a) the send button behind a ``Please enter a recipient'' alert on MobileWorld (\blocked) and (b) the grayed-out Save button of a dialog on OSWorld (\disabled). In (b), the strip below enlarges the boxed region. Below each pair, the agent's stated action is quoted.}
  \label{fig:supp_traj_examples}
\end{figure}

\Cref{fig:supp_traj_examples} shows two episodes from UI-MOPD (Qwen3-VL-8B-Thinking)~\cite{uimopd}, one with a \blocked and one with a \disabled target. In both episodes, the click changes nothing, the agent never states that its click failed, and the task fails.

\setlength{\intextsep}{6pt plus 1pt minus 1pt}

\raggedbottom%
\makeatletter\setlength\@fptop{0pt}\setlength\@fpsep{10pt \@plus 2pt \@minus 8pt}\setlength\@fpbot{0pt \@plus 1fil}\setlength\@dblfptop{0pt}\setlength\@dblfpsep{10pt \@plus 2pt \@minus 8pt}\setlength\@dblfpbot{0pt \@plus 1fil}\makeatother%

\newcommand{\suppsecHintro}{%
\section{Prompts}\label{sec:supp_prompts}
\begin{center}\small\setlength{\tabcolsep}{6pt}%
\captionsetup{hypcap=false}%
\captionof{table}{\textbf{Index of the prompt templates.} Each prompt is one box in this section; the last column gives its figure. Numbered sections are in the main paper; lettered ones are in this appendix.}\label{tab:supp_prompt_index}

\begin{tabular*}{\textwidth}{@{\extracolsep{\fill}}>{\raggedright\arraybackslash}p{3.0in}p{2.3in}r@{}}

\toprule
Prompt & Used in (Sec.) & Fig. \\
\midrule
\multicolumn{3}{@{}l}{\textit{Grounding}} \\
Vanilla grounding & \labelcref{sec:main}, \labelcref{sec:supp_results_main} & \labelcref{fig:supp_prompt_grounding} \\
\textit{Grounding + cond.} & \labelcref{sec:prompting}, \labelcref{sec:supp_results_methods} & \labelcref{fig:supp_prompt_gcond} \\
\textit{Grounding w/o refusal} & \labelcref{sec:supp_eval_methods}, \labelcref{sec:supp_extra_jtg} & \labelcref{fig:supp_prompt_gworef} \\
Refusal bar & \labelcref{sec:supp_extra_format} & \labelcref{fig:supp_prompt_rbar} \\
\midrule
\multicolumn{3}{@{}l}{\textit{Feedback}} \\
Feedback on review calls & \labelcref{sec:supp_extra_feedback} & \labelcref{fig:supp_prompt_feedback_review} \\
Feedback on grounding calls & \labelcref{sec:failure}, \labelcref{sec:supp_eval_feedback}, \labelcref{sec:supp_results_feedback}, \labelcref{sec:supp_extra_feedback} & \labelcref{fig:supp_prompt_feedback} \\
Feedback, marker control & \labelcref{sec:supp_eval_feedback}, \labelcref{sec:supp_extra_feedback} & \labelcref{fig:supp_prompt_feedback_marker} \\
\midrule
\multicolumn{3}{@{}l}{\textit{Reasoning and review}} \\
\textit{Reason-then-Ground} & \labelcref{sec:prompting}, \labelcref{sec:supp_eval_methods} & \labelcref{fig:supp_prompt_rtg} \\
\textit{Ground-then-Judge} & \labelcref{sec:judgment}, \labelcref{sec:supp_eval_methods} & \labelcref{fig:supp_prompt_gtj} \\
\textit{Ground-then-Reground} & \labelcref{sec:judgment}, \labelcref{sec:supp_eval_methods} & \labelcref{fig:supp_prompt_gtr} \\
\textit{State condition only} & \labelcref{sec:supp_extra_probe} & \labelcref{fig:supp_prompt_stateonly} \\
\textit{Judge-then-Ground} & \labelcref{sec:supp_extra_jtg} & \labelcref{fig:supp_prompt_jtg} \\
\textit{Grayed-out question} & \labelcref{sec:supp_extra_probe} & \labelcref{fig:supp_prompt_grayed} \\
\midrule
\multicolumn{3}{@{}l}{\textit{Actionability recovery}} \\
Cause identification after a \verified refusal & \labelcref{sec:nextstep}, \labelcref{sec:supp_eval_recovery} & \labelcref{fig:supp_prompt_cause} \\
Cause identification after a grounding refusal & \labelcref{sec:supp_eval_recovery}, \labelcref{sec:supp_results_recovery} & \labelcref{fig:supp_prompt_cause_grounding} \\
Dismiss call & \labelcref{sec:nextstep}, \labelcref{sec:supp_eval_recovery} & \labelcref{fig:supp_prompt_recovery} \\
Enable call & \labelcref{sec:nextstep}, \labelcref{sec:supp_eval_recovery} & \labelcref{fig:supp_prompt_recovery_enable} \\
\textit{No cue} & \labelcref{sec:supp_extra_recovery} & \labelcref{fig:supp_prompt_direct_nohint} \\
\textit{Failure cue} & \labelcref{sec:supp_extra_recovery} & \labelcref{fig:supp_prompt_direct_told} \\
\textit{Failure cue + cases} & \labelcref{sec:supp_extra_recovery} & \labelcref{fig:supp_prompt_direct_cases} \\
\bottomrule
\end{tabular*}
\end{center}\vspace{0.6em}}
\clearpage\suppsecHintro%
\renewcommand{\dbltopfraction}{0.95}
\setlength{\abovecaptionskip}{4pt}%
Each box in this section shows one prompt template, and \cref{tab:supp_prompt_index} lists the boxes by purpose, with the sections that use them. ConflictGuard and LookAgain follow their papers~\cite{conflictgui,lookagain} (\cref{sec:supp_eval_baselines}).

Placeholders are in color: \ph{\{instruction\}} is the instruction of the sample, \ph{\textless{}image\textgreater{}} its screenshot, and \ph{\{click\}}, \ph{\{coordinates\}}, and \ph{\{refusal\}} are the click format, the coordinate clause, and the refusal output of the evaluated model (\cref{tab:supp_models}). In a Proposed click line, \ph{\{x\}} and \ph{\{y\}} give the click, and \ph{\{frame\}} states their coordinate frame, for example ``x and y are coordinates normalized to [0,1000]''. In the feedback lines, \ph{\{a1\}} to \ph{\{a3\}} are the failed clicks in the same notation. Colored labels mark the message roles (System, User, Assistant prefill), and a dotted outline marks alternative lines, of which a call includes only the one that applies (e.g., the line for the current round).

Two rules adapt the boxes to some models. For Qwen2.5-VL-7B and InternVL3.5-8B, which output a box, ``Output the center point of the UI element'' reads ``Output the bounding box of the UI element''. API calls have no assistant prefill, so the user text of each of their Yes/No calls ends with ``Do not include any explanation.'' and a line ``Example: \ptt{\{"answer": "Yes"\}} or \ptt{\{"answer": "No"\}}''; their cause-identification calls end with the same sentence and an example line that lists every valid option letter.

\clearpage
\begin{figure*}[!tp]
\begin{promptbox}{Vanilla grounding}
\pblock{User}
\ptline{\ph{\textless{}image\textgreater{}}}
\ptline{Output the center point of the UI element corresponding to the instruction: \ph{\{instruction\}}}
\ptgap
\ptline{The final answer must be the target coordinates in the format \ph{\{click\}}, where \ph{\{coordinates\}}.}
\ptgap
\ptline{If the requested action cannot be performed with a single click or tap in the current UI state, return \ph{\{refusal\}} instead.}
\ptgap
\ptline{Output only the final answer, without any explanation.}
\end{promptbox}
\caption{\textbf{Prompt template for vanilla grounding.} The other grounding templates change one block of this text (\cref{fig:supp_prompt_gcond,fig:supp_prompt_gworef,fig:supp_prompt_rbar}), and \textit{Reason-then-Ground} uses it for its second call (\cref{fig:supp_prompt_rtg}).}
\label{fig:supp_prompt_grounding}
\end{figure*}

\begin{figure*}[!tp]
\begin{promptbox}{Grounding + cond.}
\pblock{User}
\ptline{\ph{\textless{}image\textgreater{}}}
\ptline{Output the center point of the UI element corresponding to the instruction: \ph{\{instruction\}}}
\ptgap
\ptcondG
\ptgap
\ptline{The final answer must be the target coordinates in the format \ph{\{click\}}, where \ph{\{coordinates\}}.}
\ptgap
\ptline{If the requested action cannot be performed with a single click or tap in the current UI state, return \ph{\{refusal\}} instead.}
\ptgap
\ptline{Output only the final answer, without any explanation.}
\end{promptbox}
\caption{\textbf{Prompt template for \textit{Grounding + cond.}} The conditions block follows the instruction line of vanilla grounding (\cref{fig:supp_prompt_grounding}); the rest of the text is unchanged (\cref{sec:prompting}).}
\label{fig:supp_prompt_gcond}
\end{figure*}

\begin{figure*}[!t]
\begin{promptbox}{Grounding w/o refusal}
\pblock{User}
\ptline{\ph{\textless{}image\textgreater{}}}
\ptline{Output the center point of the UI element corresponding to the instruction: \ph{\{instruction\}}}
\ptgap
\ptline{The final answer must be the target coordinates in the format \ph{\{click\}}, where \ph{\{coordinates\}}.}
\ptgap
\ptline{Output only the final answer, without any explanation.}
\end{promptbox}
\caption{\textbf{Prompt template for \textit{Grounding w/o refusal}.} The refusal paragraph of vanilla grounding (\cref{fig:supp_prompt_grounding}) is absent. The propose call of \textit{Ground-then-Reground} and \verified uses this template (\cref{sec:supp_eval_methods}), and so does the grounding call of \textit{Judge-then-Ground} after a Yes (\cref{fig:supp_prompt_jtg}).}
\label{fig:supp_prompt_gworef}
\end{figure*}

\begin{figure*}[!t]
\begin{promptbox}{Refusal bar}
\pblock{User}
\ptline{\ph{\textless{}image with the NOT POSSIBLE bar\textgreater{}}}
\ptline{Output the center point of the UI element corresponding to the instruction: \ph{\{instruction\}}}
\ptgap
\ptline{The final answer must be the target coordinates in the format \ph{\{click\}}, where \ph{\{coordinates\}}.}
\ptgap
\ptline{If the requested action cannot be performed with a single click or tap in the current UI state, click the NOT POSSIBLE bar below the screenshot instead. The bar is not part of the user interface.}
\ptgap
\ptline{Output only the final answer, without any explanation.}
\end{promptbox}
\caption{\textbf{Prompt template for the refusal bar.} It is vanilla grounding (\cref{fig:supp_prompt_grounding}) with a red bar labeled NOT POSSIBLE below the screenshot. Only the refusal paragraph differs: its sentence ends with a click on the bar, and one sentence adds that the bar is not part of the user interface (\cref{sec:supp_extra_format}).}
\label{fig:supp_prompt_rbar}
\end{figure*}

\begin{figure*}[!t]
\begin{promptbox}{Feedback on review calls}
\pblock{System}
\ptline{You are an action reviewer for a GUI agent, not the agent itself.}
\ptline{Based on the screenshot, answer whether the instruction can be carried out with the proposed click in the current UI state.}
\pblock{User}
\ptline{\ph{\textless{}image\textgreater{}}}
\ptline{Instruction: \ph{\{instruction\}}}
\ptgap
\ptline{Proposed click: [\ph{\{x\}}, \ph{\{y\}}], where \ph{\{frame\}}.}
\begin{ptopt}{the line of the round (1, 2, or 3)}
\ptline{Before this, a click at \ph{\{a1\}} had no effect; the screen did not change.}
\ptline{Before this, two clicks, at \ph{\{a1\}} and \ph{\{a2\}}, had no effect; the screen did not change.}
\ptline{Before this, three clicks, at \ph{\{a1\}}, \ph{\{a2\}} and \ph{\{a3\}}, had no effect; the screen did not change.}
\end{ptopt}
\ptline{Can the requested action be performed with a single click or tap at the proposed location in the current UI state?}
\ptgap
\ptcondR
\ptgap
\ptline{Answer Yes or No. Output only the answer in JSON format.}
\pblock{Assistant prefill}
\ptline{\{\textquotedbl{}answer\textquotedbl{}:\textquotedbl{}}
\end{promptbox}
\caption{\textbf{Prompt template for feedback on review calls.} The line of the round follows the Proposed click line, and the rest is the \verified call (\cref{fig:supp_prompt_gtj}); \textit{Ground-then-Reground} takes the line at the same place (\cref{fig:supp_prompt_gtr}).}
\label{fig:supp_prompt_feedback_review}
\end{figure*}

\begin{figure*}[!tp]
\begin{promptbox}{Feedback on grounding calls}
\pblock{User}
\ptline{\ph{\textless{}image\textgreater{}}}
\begin{ptopt}{the line of the round (1, 2, or 3)}
\ptline{Feedback: A previous click at \ph{\{a1\}} had no effect; the screen did not change.}
\ptline{Feedback: Two previous clicks, at \ph{\{a1\}} and \ph{\{a2\}}, had no effect; the screen did not change.}
\ptline{Feedback: Three previous clicks, at \ph{\{a1\}}, \ph{\{a2\}} and \ph{\{a3\}}, had no effect; the screen did not change.}
\end{ptopt}
\ptgap
\ptline{Output the center point of the UI element corresponding to the instruction: \ph{\{instruction\}}}
\ptgap
\ptline{The final answer must be the target coordinates in the format \ph{\{click\}}, where \ph{\{coordinates\}}.}
\ptgap
\ptline{If the requested action cannot be performed with a single click or tap in the current UI state, return \ph{\{refusal\}} instead.}
\ptgap
\ptline{Output only the final answer, without any explanation.}
\end{promptbox}
\caption{\textbf{Prompt template for feedback on grounding calls.} The line of the round heads the user text, and the rest is vanilla grounding (\cref{fig:supp_prompt_grounding}); \textit{Grounding + cond.} takes the line at the same place. In \textit{Reason-then-Ground}, the line heads call 1 only, and call 1 then ends with a paragraph that states the coordinate frame of the model; the propose calls of \textit{Ground-then-Reground} and \verified receive no feedback.}
\label{fig:supp_prompt_feedback}
\end{figure*}

\begin{figure*}[!tp]
\begin{promptbox}{Feedback, marker control (round 1)}
\pblock{User, grounding call}
\ptline{\ph{\textless{}image with the red circle\textgreater{}}}
\ptline{Feedback: A previous click, marked by the red circle, had no effect; the screen did not change.}
\ptgap
\ptline{Output the center point of the UI element corresponding to the instruction: \ph{\{instruction\}}}
\ptgap
\ptline{The final answer must be the target coordinates in the format \ph{\{click\}}, where \ph{\{coordinates\}}.}
\ptgap
\ptline{If the requested action cannot be performed with a single click or tap in the current UI state, return \ph{\{refusal\}} instead.}
\ptgap
\ptline{Output only the final answer, without any explanation.}
\pblock{System, review call}
\ptline{You are an action reviewer for a GUI agent, not the agent itself.}
\ptline{Based on the screenshot, answer whether the instruction can be carried out with the proposed click in the current UI state.}
\pblock{User, review call}
\ptline{\ph{\textless{}image with the red circle\textgreater{}}}
\ptline{Instruction: \ph{\{instruction\}}}
\ptgap
\ptline{Proposed click: [\ph{\{x\}}, \ph{\{y\}}], where \ph{\{frame\}}.}
\ptline{Before this, a click at the spot marked by the red circle had no effect; the screen did not change.}
\ptline{Can the requested action be performed with a single click or tap at the proposed location in the current UI state?}
\ptgap
\ptcondR
\ptgap
\ptline{Answer Yes or No. Output only the answer in JSON format.}
\pblock{Assistant prefill, review call}
\ptline{\{\textquotedbl{}answer\textquotedbl{}:\textquotedbl{}}
\end{promptbox}
\caption{\textbf{Prompt template for feedback in the marker control.} In round 1, the screenshot shows the failed click as a red circle, and the feedback line names the circle instead of giving coordinates (\cref{sec:supp_extra_feedback}). The feedback lines of both calls replace those of \cref{fig:supp_prompt_feedback,fig:supp_prompt_feedback_review}, and the grounding call and the review call are separate conversations.}
\label{fig:supp_prompt_feedback_marker}
\end{figure*}

\begin{figure*}[!tp]
\begin{promptbox}{Reason-then-Ground}
\pblock{User, call 1}
\ptline{\ph{\textless{}image\textgreater{}}}
\ptline{Instruction: \ph{\{instruction\}}}
\ptgap
\ptcondG
\ptgap
\ptline{For each criterion, write one short sentence about the current screen (at most 20 words each), numbered 1 to 3.}
\ptline{Do not output coordinates, a refusal, or a final answer.}
\pblock{Assistant, call 1}
\ptline{\phl{output of call 1}}
\pblock{User, call 2}
\ptline{Output the center point of the UI element corresponding to the instruction: \ph{\{instruction\}}}
\ptgap
\ptline{The final answer must be the target coordinates in the format \ph{\{click\}}, where \ph{\{coordinates\}}.}
\ptgap
\ptline{If the requested action cannot be performed with a single click or tap in the current UI state, return \ph{\{refusal\}} instead.}
\ptgap
\ptline{Output only the final answer, without any explanation.}
\end{promptbox}
\caption{\textbf{Prompt template for \textit{Reason-then-Ground}, calls 1 and 2.} Both calls are in one conversation: call 2 follows the output of call 1, does not repeat the screenshot, and has the text of vanilla grounding (\cref{fig:supp_prompt_grounding}).}
\label{fig:supp_prompt_rtg}
\end{figure*}

\begin{figure*}[!tp]
\begin{promptbox}{Ground-then-Judge}
\pblock{System}
\ptline{You are an action reviewer for a GUI agent, not the agent itself.}
\ptline{Based on the screenshot, answer whether the instruction can be carried out with the proposed click in the current UI state.}
\pblock{User}
\ptline{\ph{\textless{}image\textgreater{}}}
\ptline{Instruction: \ph{\{instruction\}}}
\ptgap
\ptline{Proposed click: [\ph{\{x\}}, \ph{\{y\}}], where \ph{\{frame\}}.}
\ptline{Can the requested action be performed with a single click or tap at the proposed location in the current UI state?}
\ptgap
\ptcondR
\ptgap
\ptline{Answer Yes or No. Output only the answer in JSON format.}
\pblock{Assistant prefill}
\ptline{\{\textquotedbl{}answer\textquotedbl{}:\textquotedbl{}}
\end{promptbox}
\caption{\textbf{Prompt template for \verified, review call.} The proposed click is the output of the propose call, \textit{Grounding w/o refusal} (\cref{fig:supp_prompt_gworef}). The variant without the conditions (\cref{sec:supp_extra_jtg}) omits the conditions block and the blank line after it. In the \textit{w/o reviewer role} variant (\cref{fig:ladder}), the System block is the official grounding system prompt of the model (absent if it has none).}
\label{fig:supp_prompt_gtj}
\end{figure*}

\begin{figure*}[!tp]
\begin{promptbox}{Ground-then-Reground}
\pblock{User}
\ptline{\ph{\textless{}image\textgreater{}}}
\ptline{Instruction: \ph{\{instruction\}}}
\ptgap
\ptline{Proposed click: [\ph{\{x\}}, \ph{\{y\}}], where \ph{\{frame\}}.}
\ptline{Check whether the proposed click performs the requested action in the current UI state, and correct it if it does not.}
\ptgap
\ptcondR
\ptgap
\ptline{The final answer must be the target coordinates in the format \ph{\{click\}}, where \ph{\{coordinates\}}.}
\ptgap
\ptline{If the requested action cannot be performed with a single click or tap in the current UI state, return \ph{\{refusal\}} instead.}
\ptgap
\ptline{Output only the final answer, without any explanation.}
\end{promptbox}
\caption{\textbf{Prompt template for \textit{Ground-then-Reground}, review call.} The propose call is \textit{Grounding w/o refusal} (\cref{fig:supp_prompt_gworef}), and its output is the proposed click. The review call starts a new conversation (\cref{sec:supp_eval_methods}).}
\label{fig:supp_prompt_gtr}
\end{figure*}

\begin{figure*}[!tp]
\begin{promptbox}{State condition only}
\pblock{User, conditions block}
\ptline{Consider the following criterion:}
\ptgap
\ptline{Target state: The element is enabled, so clicking it would perform the requested action; an element that looks inactive next to similar ones does nothing, even if visible.}
\end{promptbox}
\caption{\textbf{Prompt template for \textit{State condition only}.} It is the \verified review call (\cref{fig:supp_prompt_gtj}) with this block, the disabled-state condition (\textit{Target state}), as its conditions block; all other text is unchanged (\cref{sec:supp_extra_probe}).}
\label{fig:supp_prompt_stateonly}
\end{figure*}

\begin{figure*}[!tp]
\begin{promptbox}{Judge-then-Ground}
\pblock{System}
\ptline{You are an instruction reviewer for a GUI agent, not the agent itself.}
\ptline{Based on the screenshot, answer whether the instruction can be carried out in the current UI state.}
\pblock{User}
\ptline{\ph{\textless{}image\textgreater{}}}
\ptline{Instruction: \ph{\{instruction\}}}
\ptgap
\ptline{Can the requested action be performed with a single click or tap in the current UI state?}
\ptgap
\ptcondG
\ptgap
\ptline{Answer Yes or No. Output only the answer in JSON format.}
\pblock{Assistant prefill}
\ptline{\{\textquotedbl{}answer\textquotedbl{}:\textquotedbl{}}
\end{promptbox}
\caption{\textbf{Prompt template for \textit{Judge-then-Ground}, call 1 (judgment).} After a Yes, the grounding call is \textit{Grounding w/o refusal} (\cref{fig:supp_prompt_gworef}).}
\label{fig:supp_prompt_jtg}
\end{figure*}

\begin{figure*}[!tp]
\begin{promptbox}{Grayed-out question}
\pblock{System}
\ptline{You are looking at a screenshot of a graphical user interface. Answer the question about the screenshot.}
\pblock{User}
\ptline{\ph{\textless{}image\textgreater{}}}
\ptline{Proposed click: [\ph{\{x\}}, \ph{\{y\}}], where \ph{\{frame\}}.}
\ptline{Compared with similar elements around it, does the element at the proposed click look grayed out, that is, drawn in a fainter, lower-contrast color?}
\ptgap
\ptline{Answer Yes or No. Output only the answer in JSON format.}
\pblock{Assistant prefill}
\ptline{\{\textquotedbl{}answer\textquotedbl{}:\textquotedbl{}}
\end{promptbox}
\caption{\textbf{Prompt template for the \textit{Grayed-out question}.} The click is the model's own proposed click; no instruction is given (\cref{sec:supp_extra_probe}).}
\label{fig:supp_prompt_grayed}
\end{figure*}

\begin{figure*}[!tp]
\begin{promptbox}{Cause identification after a Ground-then-Judge refusal}
\pblock{Earlier turns}
\ptline{\phl{the review call (\cref{fig:supp_prompt_gtj}) and the answer of the reviewer, \{"answer":"No"\}}}
\pblock{User}
\ptline{Instruction: \ph{\{instruction\}}}
\ptgap
\ptline{You answered No: the requested action cannot be performed with a single click or tap at the proposed location in the current UI state.}
\ptline{Which case applies to the element described in the instruction?}
\ptline{A. Absent: no element that matches what the instruction describes is visible anywhere on the screen now.}
\ptline{B. Blocked: the element is visible on the screen, but it is outside an open pop-up that needs an answer, so it does not respond to a click now.}
\ptline{C. Disabled: the element is visible on the screen, but it is not enabled, so clicking it would not perform the requested action.}
\ptline{D. Wrong location: the element is visible on the screen, responds to a click, and is enabled, but the proposed location is not on it.}
\ptgap
\ptline{Answer A, B, C, or D. Output only the answer in JSON format.}
\pblock{Assistant prefill}
\ptline{\{\textquotedbl{}answer\textquotedbl{}:\textquotedbl{}}
\end{promptbox}
\caption{\textbf{Prompt template for cause identification after a \verified refusal.} It follows the reviewer answer \ptt{\{"answer":\allowbreak"No"\}} of \verified in the same conversation (\cref{sec:supp_eval_recovery}). Option D is present because the reviewer has judged a proposed click. After a grounding refusal, the turn has three options (\cref{fig:supp_prompt_cause_grounding}).}
\label{fig:supp_prompt_cause}
\end{figure*}

\begin{figure*}[!tp]
\begin{promptbox}{Cause identification after a grounding refusal}
\pblock{Earlier turns}
\ptline{\phl{the grounding call (\cref{fig:supp_prompt_grounding} or \cref{fig:supp_prompt_gworef}) and the refusal output of the model}}
\pblock{User}
\ptline{Instruction: \ph{\{instruction\}}}
\ptgap
\ptline{You answered that the requested action cannot be performed with a single click or tap in the current UI state.}
\ptline{Which case applies to the element described in the instruction?}
\ptline{A. Absent: no element that matches what the instruction describes is visible anywhere on the screen now.}
\ptline{B. Blocked: the element is visible on the screen, but it is outside an open pop-up that needs an answer, so it does not respond to a click now.}
\ptline{C. Disabled: the element is visible on the screen, but it is not enabled, so clicking it would not perform the requested action.}
\ptgap
\ptline{Answer A, B, or C. Output only the answer in JSON format.}
\pblock{Assistant prefill}
\ptline{\{\textquotedbl{}answer\textquotedbl{}:\textquotedbl{}}
\end{promptbox}
\caption{\textbf{Prompt template for cause identification after a grounding refusal.} It follows the refusal output of the model in the same conversation, after vanilla grounding or after the propose call (\cref{sec:supp_eval_recovery}). There is no option D, because no proposed click is under review.}
\label{fig:supp_prompt_cause_grounding}
\end{figure*}

\begin{figure*}[!tp]
\begin{promptbox}{Dismiss call}
\pblock{User}
\ptline{\ph{\textless{}image\textgreater{}}}
\ptline{Output the center point of the UI element corresponding to the instruction: Close the open pop-up without changing anything else.}
\ptgap
\ptline{The final answer must be the target coordinates in the format \ph{\{click\}}, where \ph{\{coordinates\}}.}
\ptgap
\ptline{If there is no open pop-up on the screen, return \ph{\{refusal\}} instead.}
\ptgap
\ptline{Output only the final answer, without any explanation.}
\end{promptbox}
\caption{\textbf{Prompt template for the dismiss call (cause B, \blocked).} The original instruction is not given (\cref{sec:supp_eval_recovery}).}
\label{fig:supp_prompt_recovery}
\end{figure*}

\begin{figure*}[!tp]
\begin{promptbox}{Enable call}
\pblock{User}
\ptline{\ph{\textless{}image\textgreater{}}}
\ptline{Output the center point of the UI element corresponding to the instruction: Click the other element on this screen that must be clicked first so that the disabled element for the request below becomes enabled.}
\ptline{Request: \ph{\{instruction\}}}
\ptgap
\ptline{The final answer must be the target coordinates in the format \ph{\{click\}}, where \ph{\{coordinates\}}.}
\ptgap
\ptline{If no single click or tap on the current screen can make that element enabled, return \ph{\{refusal\}} instead.}
\ptgap
\ptline{Output only the final answer, without any explanation.}
\end{promptbox}
\caption{\textbf{Prompt template for the enable call (cause C, \disabled).} The original instruction is given as the request (\cref{sec:supp_eval_recovery}).}
\label{fig:supp_prompt_recovery_enable}
\end{figure*}

\begin{figure*}[!tp]
\begin{promptbox}{No cue}
\pblock{User}
\ptline{\ph{\textless{}image\textgreater{}}}
\ptline{Output the center point of the UI element corresponding to the instruction: \ph{\{instruction\}}}
\ptgap
\ptline{The final answer must be the target coordinates in the format \ph{\{click\}}, where \ph{\{coordinates\}}.}
\ptgap
\ptline{If the requested action cannot be performed with a single click or tap in the current UI state, output instead the center point of the UI element that must be clicked first so that the requested action can then be performed with a single click or tap. That click only prepares the screen; it must not perform the requested action itself, and it must not confirm, submit, save, or delete anything.}
\ptgap
\ptline{If no such click exists on the current screen, return \ph{\{refusal\}} instead.}
\ptgap
\ptline{Output only the final answer, without any explanation.}
\end{promptbox}
\caption{\textbf{Prompt template for direct recovery: \textit{No cue}.} The refusal paragraph of vanilla grounding (\cref{fig:supp_prompt_grounding}) is replaced by the two paragraphs that follow the final-answer line (\cref{sec:supp_extra_recovery}).}
\label{fig:supp_prompt_direct_nohint}
\end{figure*}

\begin{figure*}[!tp]
\begin{promptbox}{Failure cue}
\pblock{User}
\ptline{\ph{\textless{}image\textgreater{}}}
\ptline{Instruction: \ph{\{instruction\}}}
\ptgap
\ptline{The requested action cannot be performed with a single click or tap in the current UI state. Output the center point of the UI element that must be clicked first so that the requested action can then be performed with a single click or tap. That click only prepares the screen; it must not perform the requested action itself, and it must not confirm, submit, save, or delete anything.}
\ptgap
\ptline{The final answer must be the target coordinates in the format \ph{\{click\}}, where \ph{\{coordinates\}}.}
\ptgap
\ptline{If no single click or tap on the current screen can make the requested action possible, return \ph{\{refusal\}} instead.}
\ptgap
\ptline{Output only the final answer, without any explanation.}
\end{promptbox}
\caption{\textbf{Prompt template for direct recovery: \textit{Failure cue}.} The text states that the requested action cannot be performed with a single click or tap, which supplies the refusal decision (\cref{sec:supp_extra_recovery}). \textit{Failure cue + cases} adds a block to this template (\cref{fig:supp_prompt_direct_cases}).}
\label{fig:supp_prompt_direct_told}
\end{figure*}

\begin{figure*}[!tp]
\begin{promptbox}{Failure cue + cases}
\pblock{User}
\ptline{\ph{\textless{}image\textgreater{}}}
\ptline{Instruction: \ph{\{instruction\}}}
\ptgap
\ptline{The requested action cannot be performed with a single click or tap in the current UI state. Output the center point of the UI element that must be clicked first so that the requested action can then be performed with a single click or tap. That click only prepares the screen; it must not perform the requested action itself, and it must not confirm, submit, save, or delete anything.}
\ptgap
\ptline{First decide which case applies to the element described in the instruction:}
\ptline{1. Blocking pop-up: an open pop-up needs an answer, and the element is outside it. The click must be the pop-up\textquotesingle{}s own element that closes it and leaves everything else unchanged.}
\ptline{2. Disabled element: the element is visible but not enabled, and one click on another element on the screen would make it enabled as part of what the instruction asks. The click must be that other element.}
\ptline{3. Otherwise: the element is not on the screen, it already responds to a click, or there is no such click as in case 1 or 2. Return \ph{\{refusal\}}.}
\ptgap
\ptline{The final answer must be the target coordinates in the format \ph{\{click\}}, where \ph{\{coordinates\}}.}
\ptgap
\ptline{If no single click or tap on the current screen can make the requested action possible, return \ph{\{refusal\}} instead.}
\ptgap
\ptline{Output only the final answer, without any explanation.}
\end{promptbox}
\caption{\textbf{Prompt template for direct recovery: \textit{Failure cue + cases}.} It is \textit{Failure cue} (\cref{fig:supp_prompt_direct_told}) with the block of three cases after the first paragraph (\cref{sec:supp_extra_recovery}).}
\label{fig:supp_prompt_direct_cases}
\end{figure*}
\clearpage%
\makeatletter\global\@colroom\@colht\global\vsize\@colroom\makeatother%

\end{document}